\pdfoutput=1

\documentclass{article}

\PassOptionsToPackage{numbers, compress}{natbib}

\usepackage{microtype}
\usepackage{graphicx}
\usepackage{subcaption}
\usepackage{booktabs} %
\usepackage{hyperref}

\usepackage[final]{neurips_2026_cr}

\usepackage{amsmath}
\usepackage{amssymb}
\usepackage{mathtools}
\usepackage{amsthm}

\usepackage[capitalize,noabbrev]{cleveref}

\usepackage{url}
\usepackage{array}
\usepackage[table]{xcolor}
\usepackage{multirow}
\usepackage{longtable}
\usepackage{wrapfig}

\graphicspath{{assets/}}

\theoremstyle{plain}

\theoremstyle{definition}

\theoremstyle{remark}

\newcolumntype{C}[1]{>{\centering\arraybackslash}p{#1}}
\newcolumntype{L}[1]{>{\hangindent=1.5em\hangafter=1\arraybackslash}p{#1}}

\title{Expanding Language Models: \\ An Alternative Path for Test-Time Scaling}

\author{
  Siddhartha Datta\textsuperscript{1,2,3} \quad
  Ashton Anderson\textsuperscript{2,3} \quad
  Richard Zemel\textsuperscript{1,2,3} \\[0.5em]
  \textsuperscript{1}Columbia University \quad
  \textsuperscript{2}University of Toronto \quad
  \textsuperscript{3}Vector Institute
}

\makeatletter
\renewcommand{\paragraph}{%
  \@startsection{paragraph}{4}{0pt}%
    {0.5ex \@plus 0.2ex \@minus 0.2ex}%
    {-0.5em}%
    {\normalfont\normalsize\bfseries}%
}
\makeatother

\begin{document}

\maketitle

\begin{abstract}
While test-time scaling (TTS) has proven itself to be a scalable paradigm to solve tasks of increasing complexity, 
current TTS architectures are over-reliant on looping through model layers in an unstructured and uncontrolled manner.
We repurpose recurrence for looping through a \textbf{self-expansion layer} that generates layers per token, such that the model adaptively increases depth with respect to its input. 
This \textbf{Expanding Language Model (ELM)} architecture\footnote{Code: \url{https://github.com/dattasiddhartha/elm}}
is the first TTS architecture that introduces intermediate (latent) computation between layers in a model, 
and yields strong TTS performance on mathematical reasoning tasks.
With a Router ELM, we further demonstrate compute optimality, where the correct amount of compute is allocated per token to achieve better gains from TTS.
This alternative paradigm unlocks different possibilities for efficient and reliable TTS. 
\end{abstract}

\section{Introduction}
\label{sec:introduction}

Just as no two reasoning problems are alike, 
test-time scaling allows no two forward passes to be alike.
Test-time scaling (TTS) establishes a paradigm of trading compute in exchange for reasoning quality/depth \citep{snell2025scaling}.
This is underpinned by a mechanism of looping or recurrence, 
for example at a token-level (chain of thought revisions \citep{snell2025scaling}) or latent-level \citep{geiping2025scalingtesttimecomputelatent}.
An insight from TTS is to slow down computation during a forward pass, that adding additional layers can be more computationally useful than consolidating layers, and we build upon this.
But current TTS faces certain challenges.

Existing TTS is too unstructured. 
It is unclear what is the optimal number of loops, and 
over/under-computation leads to worsened output.
Moreover, we are using the same layer for the 1st and Nth loop without modification or context.
Looped transformers \citep{yang2024loopedtransformersbetterlearning} train each layer to store task-specific parameters for the 1st and Nth loop (which also reduces model capacity).
This is akin to replacing a 24-layer model with a 1-layer model looped 24 times. 
Each layer should perform a different computational function. 
This is also reflective of the limited design choices over increasing computation.
To reduce computation, we use halting mechanisms \citep{dehghani2018universal} to skip layers.
To increase computation, the only mechanism to increase the number of layers is looping over the same layer.

TTS is successful because it reconsiders the order of hidden states computation.
CoT revision models and looped transformers represent \textbf{model-wise recurrence} (long-range thinking), where you have a chain of computations applied to the hidden states (1st loop), and then intervene with a subsequent chain of computations (2nd loop). 
This helps to correct decoding errors, and use reasoning tokens for planning.
\textbf{Layer-wise recurrence} (short-range thinking) intervenes by adding intermediate computations upon a hidden state (e.g. looping a layer). 
This helps to fix hidden state under-computation, and selectively apply computation to each token at the right layer.
While looping intermediate layers is possible, it is not currently useful, as these layers need to be used in succession.
In addition to introducing useful intermediate computation, 
ELMs hope to combine both model-wise and layer-wise recurrence.

\begin{wrapfigure}{r}{0.65\textwidth}
\centering
\vspace*{-0.4cm}
\includegraphics[width=\linewidth]{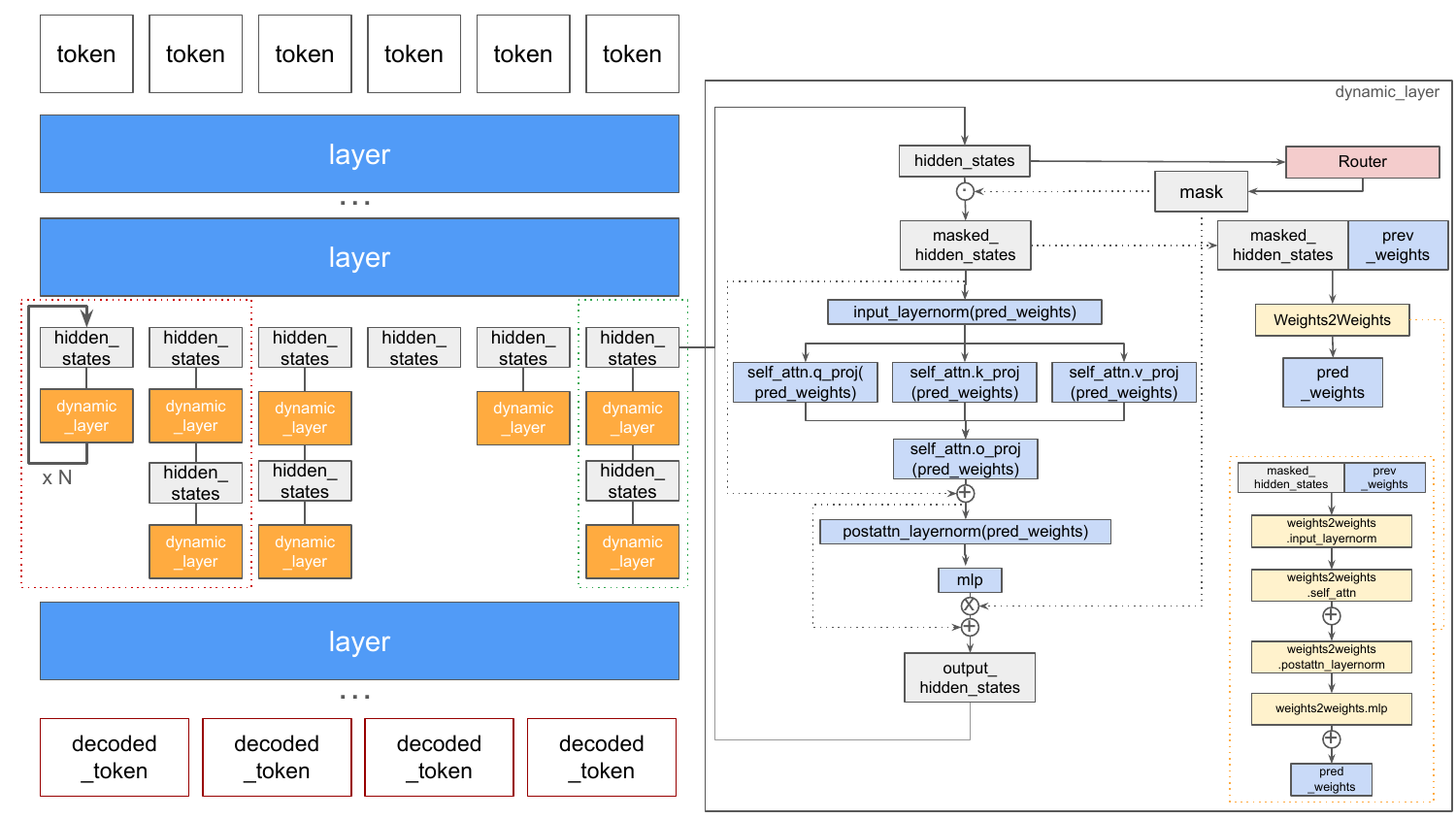}
\caption{ELM architecture: per base layer, a router selects token positions whose hidden states are passed through a w2w module that generates per-token layer weights; this can repeat.}
\end{wrapfigure}

\noindent\textbf{Contributions.}
We are the first TTS architecture that introduces intermediate (latent) computation between existing layer endpoints.
Instead of reusing existing layers that may or may not help in refining the embeddings for a given problem, we generate the right layers and as many layers needed to refine the embeddings. 
i.e. optimal computation (not under/over-computation).
Each model layer dynamically self-expands, adding the right number of optimal layers per token.
We do not need to retrain the base model for recurrent properties, and instead can retrofit recurrence on a frozen/unchanged base model in a plug-and-play manner, and recurrence can be switched on/off if not needed.
We achieve this by performing recurrence on a meta/mesa floating layer, which generates the weights to be used in TTS computation. 
For this simple scalable implementation and training procedure, we release code, dataset, and implementation details.

\section{Related Work}
\label{sec:relatedwork}

\noindent\textbf{Test-time scaling.}
Test-Time Scaling (TTS) uses recurrence (or looping) over layers as a mechanism (to simulate an increase in layer depth), and thus spend additional compute to yield better response quality. 
This was demonstrated by looping through the model in token space, e.g. with revisioning or self-critique \citep{snell2025scaling}.
Latent space recurrence (e.g. Looped/Recursive Transformers) allows for the model to be trained specifically for TTS purposes, where the hidden states from the last layer can be passed to the first layer, and this can be repeated multiple times \citep{yang2024loopedtransformersbetterlearning, geiping2025scalingtesttimecomputelatent, hao2024traininglargelanguagemodels, bae2025relaxed}.
TTS has proven to be particularly strong in reasoning problems, including math and code generation \citep{saunshi2025reasoning}.

\noindent\textbf{Adaptive-depth architectures.}
While TTS architectures exerts more computation per token, adaptive depth architectures constrain computation per token.
Early work in layer skipping and early exit find that not all tokens need to be processed through all layers \citep{zeng2023learningskiplanguagemodeling}.
Later work found that dynamically allocating computation on a per-token basis may even improve response quality \citep{raposo2024mixtureofdepthsdynamicallyallocatingcompute, camlschuster}, including reasoning problems \citep{yang2025dynamicearlyexitreasoning, luo2025adaptivelayerskippingpretrainedllms}.
Adaptive depth is also incorporated in TTS recursive architectures, where different sequences/tokens are assigned varying levels of TTS computation \citep{bae2025mixtureofrecursionslearningdynamicrecursive, wang2025hierarchicalreasoningmodel}.

\noindent\textbf{Self-adaptation.}
TTS and adaptive depth are two examples of self-adaptation, where models modify themselves based on  input.
One approach is through dynamic layers that self-adapt during a forward pass, 
such as Test-Time Training layers \citep{sun2025learninglearntesttime} and
MesaNet layers \citep{vonoswald2025mesanetsequencemodelinglocally}.
Weights can be modified during the forward pass to encode prompt context \citep{zhmoginov2025contextuallyguidedtransformerslowrank}.
Variations include models providing their own prompts (self-instruction) \citep{datta-etal-2024-prompt, grand2025selfsteering}, or synthesizing their own training data (self-fine-tune) \citep{zweiger2025selfadaptinglanguagemodels}.

\section{Expanding Language Model (ELM)}
\label{sec:elm}

\subsection{Self-expansion task}

The self-expansion task (for TTS) 
is that given embedding $X$, 
an initial layer/weights endpoint $W_{l-1}$,
and a subsequent layer/weights endpoint $W_{l}$,
we generate an intermediate layer/weights $W_{\widehat{l-1, l}}$,
and this intermediate layer/weights can be generated $N$ times for each of $L$ base model layers.
In simple terms, 
we extend the number of computational steps between 2 immediate layers, and continue to process the hidden states, 

Each layer module has weights $W$ that form the set $\mathbf{W}$.
${\textnormal{Router}(X)}$ returns 0 or 1 to set the expansion condition.
The weights-to-weights model is represented as function $\textnormal{w2w}(X, W)$.
Suppose each base transformer layer's module performs computation $W(X)$.
The recursive operation of each transformer layer is:
$$
X =
\begin{cases}
W_{l}(X) & \textnormal{if Router}(X)=0 \\
W_{l+1}(W_{l}(X)) & \textnormal{if Router}(X)=1, \\& \textnormal{where } W_{l+1} = \textnormal{w2w}(X, W_{l})
\end{cases}
$$

\subsection{Self-expanding layer}

The self-expanding layer
is a layer that iteratively generates layers $\widehat{\ell-1, \ell}$ between a previous layer $\ell-1$ and a subsequent layer $\ell$.
After hidden states exit a base model layer, it is passed to the floating layer (e.g. after being routed there by a router).
Inside the floating layer, there is a weights-to-weights (w2w) module that generates weights for all the modules inside the floating layer (self-attention, normalization, feedforward). 
Given the previous layer's weights and the current hidden states, the weights for the floating layer are generated, and the updated hidden states are then computed with respect to the generated weights.
For a given base layer position $\ell-1$,
the hidden states may be routed through the floating layer multiple times (in a recurrent/recursive fashion), and thus the hidden states are passed through multiple generated layers (i.e. self-expanded depth). 

\noindent\textbf{"Floating" self-expanding layer. }
Given a base model (with fixed-point layers), we randomly initialize a new "floating" layer. This layer has no fixed position in the model, and itself does not carry any useful weights for computation. 
Each module (self-attention, mlp, norms) is constructed such that it receives both hidden states and weights as input.
The floating layer also has a routing module and w2w module.
The base model is frozen to preserve base capabilities.

\noindent\textbf{Weights-to-Weights.}
Our w2w module is trained to recursively perturb weights, where we provide the previous layer's weights (be it base layer or generated layer) (size $d_{W}$) and hidden states for context (size $d_{emb}$), and return the predicted weights (size $d_{W}$).

The w2w module is a decoder-only transformer, with input layernorm, causal self-attention, post-attention layernorm, and feedforward mlp.
The w2w module has 4 transformer blocks/layers and 2 attention heads (resulting in 137M-sized w2w module, 142M-sized if we also include the uninitialized floating layer's modules).
The 
input head takes inputs of size $d_{emb}+d_{W}$, and
down-projects the weights input to embedding size 1024. 
The output head returns the new layer's weights, and is the same shape as the previous layer's weights $d_{W}$.

\noindent\textbf{Chunking.}
The problem with all module weights concatenated into 1 sequence and recurrent weights is the input/output sequences are very long.
Chunking with recurrent weights means we first split the module's weights into chunks of length $L$=100k (pad so all chunks are equal length), 
prepend each weights chunk with the embeddings, 
and predict an output weights chunk (size $L$), then concatenate all the chunks together and load the concatenated chunked weights into the layer.

\noindent\textbf{Weights tying.}
We use a shared floating layer (not separately initialized modules for every layer).
We use a shared router for all routing tasks, unlike other MoEs that use a different router for each layer.
We use a single shared w2w module for all modules in a base layer, and use one shared input/output head for all modules.

\noindent\textbf{Computation.}
To illustrate this, we breakdown the steps of computation in a self-expanding layer below.

Let \( X = [x_1, x_2, \ldots, x_T] \in \mathbb{R}^{T \times d_{\text{model}}} \) denote the input hidden states of the current layer, where \( T \) is the sequence length and \( d_{\text{model}} \) is the hidden/embedding dimension. 

\noindent\textbf{1. Computing routing mask}
The router computes their corresponding gating scores \( G = [g_1, g_2, \ldots, g_T] \in \mathbb{R}^{T} \) as follows, where \(\sigma\) is the sigmoid function to ensure \( g_i \in (0,1) \):
\begin{equation}
G = \sigma(\text{Router}(X))
\label{eq:gatingscores}
\end{equation}

\noindent\textbf{(if Compute-optimal router) Masking out with router}
The gating scores $G$ are mapped to a binary mask $\mathbf{m}_{\text{router}} \in \{0, 1\}^{d_{\text{model}}}$, if gating probabilities exceed threshold $\tau$.
\begin{equation}
m_i = 
\begin{cases}
1 & \text{if } g_i \geq \tau \quad \text{  for } i = 1, 2, \dots, d_{\text{model}},\\
0 & \text{otherwise} \quad \text{s.t. } x_i' = m_i \odot x
\end{cases}
\label{eq:masking}
\end{equation}
This applies the router mask to the hidden states $X = \mathbf{m}_{\text{router}} \odot X$.

\noindent\textbf{2. Masking hidden states (token budget)}
We mask out using the token budget.
We define a binary mask $\mathbf{m}_{\text{tb}} \in \{0, 1\}^{d_{\text{model}}}$ such that each element is either (i) sampled randomly,
or (ii) computed using a Router.
The masked hidden states $X = \mathbf{m}_{\text{tb}} \odot X$ is computed by element-wise multiplication.

\noindent\textbf{3. Predict model weights}
Given module-wise weights from the previous layer
${\tiny \mathbf{W} = \{ W_{\textnormal{q\_proj, k\_proj, v\_proj, o\_proj, mlp, ln}}\}}$, 
we first split each weights into chunks (of fixed length $L$, padded if needed).
We concatenate each hidden state and weights chunk to form a single input.
We pass this through the w2w module that returns predicted weights 
$\text{w2w}: \mathbb{R}^{d_{\text{model}} + L} \rightarrow \mathbb{R}^L$
\[
W_{\textnormal{module}} = \text{w2w}([X; W_{\textnormal{module}}]) \quad \text{for } W_{\textnormal{module}} \in \mathbf{W}
\]

\noindent\textbf{4. Computing wrt generated weights in-place}
The generated weights are modified in-place in $\mathbf{W}$ and loaded into each layer module. For $h$ attention heads:
\begin{align*}
X_{\text{norm}} &= \text{LayerNorm}_1(X; W_{\textnormal{ln1}}) \quad {\tiny \text{(pre-attn layernorm)}} \\
Q_h &= X_{\text{norm}} W_{\textnormal{q\_proj}, h} \quad {\tiny \text{(q\_proj)}} \quad {\tiny \text{(multi-head self-attn, per head $h \in [1, H]$)}} \\
K_h &= X_{\text{norm}} W_{\textnormal{k\_proj}, h} \quad {\tiny \text{(k\_proj)}} \\
V_h &= X_{\text{norm}} W_{\textnormal{v\_proj}, h} \quad {\tiny \text{(v\_proj)}} \\
O_h &= \text{softmax}\left( Q_h K_h^\top \right) V_h \\
O &= \text{Concat}(O_1, \dots, O_H) W_{\textnormal{o\_proj}} \quad {\tiny \text{(o\_proj)}} \\
X_{\text{res1}} &= X + O \\
X_{\text{norm2}} &= \text{LayerNorm}_2(X_{\text{res1}}; W_{\textnormal{ln2}}) \quad {\tiny \text{(post-attn layernorm)}} \\
X &= X_{\text{res1}} + \text{MLP}(X_{\text{norm2}}; W_{\textnormal{mlp}}) \quad {\tiny \text{(mlp)}}
\end{align*}

\noindent\textbf{5. (if Routing-optimal router) Masking out with router}
This intervenes at the (mlp) step if the routing-optimal router is used. 
To mask with \( g_i \) after layer computations, we mix the original hidden states (processed with MLP) with masked hidden states (processed with \( \text{MLP}_{\text{mask}} \)).
\begin{equation}
x_i = \begin{cases}
g_i \cdot \text{MLP}(x_i) \\
(1 - g_i) \cdot \text{MLP}_{\text{mask}}(x_i)
\end{cases}
\label{eq:ffnskip}
\end{equation}

\section{Per-Token Generation}
\label{sec:tokenlayerassignments}

\subsection{Token-Layer Assignments: Masking out tokens}

Determining how to assign layers to generate to each token (token-layer assignment)
also relates to how a user runs inference.
We can use one token-layer assignment scheme during training, and a different one during inference.
While our train-time masking consideration is how to fit into memory, 
our test-time masking consideration is how to achieve the best TTS gains.

\noindent\textbf{Override and set fixed number of layers to generate.}
The user can determine how many layers to generate and for how many base layers, and override router predictions. 
To gradually increase depth, they can first increase number of layers generated, and then number of base layers.

\noindent\textbf{--- ALL-N:} For every token, we assign N layers to generate. 

\noindent\textbf{
Random sampling.
}
The user can randomly sample a token-layer assignment mask. 
By sampling different masks, 
users can explore better answers by leveraging sampling-based decoding schemes, such as best-of-n decoding, verifier-based decoding, etc.

\noindent\textbf{--- RANDOMTOKENSAMPLING:} For each token, we randomly sample the number of layers to generate. We generate a random layer mask of the same shape as the token sequence.

\noindent\textbf{Heuristic-based token selection.}
We can use heuristics to pick a subset of tokens from the whole sequence at a specific layer, and only those tokens will hold token-layer assignments. For example, a router can determine the optimal token-layer assignments.

\noindent\textbf{--- OPTIMALTOKENROUTING:} A router computes the layer mask, where each token position is assigned a predicted number of layers to generate.

\subsection{Sequence/Order of computation}

\noindent\textbf{Token budget.}
The \textbf{token budget} refers to the maximum number of layers that can be generated in total.
For the model as a whole, we have a fixed token budget. 
To conserve memory, we may override a token-layer assignment and drop tokens from generating layers.

\noindent\textbf{Number of layers.}
We randomize the number of generated layers (from 1 to N) per train step.
During training, we cannot use all base layers for layer generation, and only a subset of base layers can be used at a time. 
We randomly sample the subset of base layers throughout the whole model.
We skew token budget per base layer towards {\scalebox{0.9}[1]{ALL-N}} (layer budget N$\times$T, where N is number of generated layers, T is sequence length).

\noindent\textbf{Order of generated layers.}
First, we consider what is the order of assigning generated layers to embeddings. 
Layer generation for each token does not need to happen consecutively, i.e. each token can wait for other tokens to be processed before it generates its own layer, so it can be computed wrt other tokens at the right time.
At a specific base layer, if a sequence contains a token that will generate N layers, any tokens that generate $<$N layers can do so at any point in the layer generation trajectory. 

\noindent\textbf{Order of base layers.}
In standard layergen, we do not skip the base layer (commonly referred to as layer skipping).
Layer skipping allows the base layer to be skippable, where the router is trained to determine if a token embedding should pass through or skip the base layer.
In ELM+Revision, 
this allows connecting the baselayer=L and baselayer=L+2 directly with layers generated.

\noindent\textbf{Partial gradient computation.}
Using the router and token budget prevents the full sequence of hidden states from participating in attention computation.
To execute partial gradient computation,
we perform part of the layer generation with gradient tracking enabled (forward+backward), and part of it with no gradient tracking (forward-only).
We have a token budget for tracked gradient computation, and a separate token budget for untracked gradient computation.
During token budget assignment, we can assign a layer to perform untracked gradient computation (i.e. forward pass only, so we can carry accurate hidden states).

\section{Router Expanding Language Model (RELM)}
\label{sec:relm}

We refine our design requirements to
train 2 mechanisms: (i) w2w that predicts layers; (ii) router that predicts how many layers is optimal per token.
During usage, the user can rely on the router to predict the optimal routing path through the model (e.g. to improve performance per compute spent).

We have two different routers.
The first is a \textbf{Compute-optimal router}.
This router is focused on attaining a specific compute budget.
It begins with a random initialization, and is trained separately from the w2w module. We first pretrain the w2w module with {\scalebox{0.9}[1]{RANDOMTOKENSAMPLING}}, then jointly train the router and w2w module. 
Jointly training from random initialization does not work, and the w2w module needs to learn diverse non-router-biased routing pathways before training with the router.
Each $\tau$ requires its own separate router. We mask out hidden states before passing through layer to avoid redundant computation.

The second is a \textbf{Routing-optimal router}.
This router is focused on discovering optimal routing pathways.
The goal is not
reducing compute, but to attain better performance by using the optimal amount of compute.
It avoids under-computation, an issue that the compute-optimal router may encounter.
It also avoids over-computation, by discarding/pruning computations that introduce errors.
This router is jointly trained the w2w module. In addition to setting $\tau=1.0$, we skew the initialization such that router predictions tend towards {\scalebox{0.9}[1]{ALL-N}}. 
The w2w module learns diverse routing (token-layer) combinations that are similar to {\scalebox{0.9}[1]{RANDOMTOKENSAMPLING}}, and the router learns optimal pathways that minimize next-token-prediction loss.
The skewed initialization involves
modifying the bias terms so it always predicts to mask (1.0),
and gradient updates alter this to unskew away from 1.0.
We also mask out hidden states after passing through layer.

\subsection{Router architecture}

We first pass the hidden states to the router MLP to return router logits. 
Applying sigmoid to this output returns the router probabilities (gating scores $G$) (Equation \ref{eq:gatingscores}).

\noindent\textbf{Masking by router \& token budget.}
Without the router, we mask out hidden states ({\scalebox{0.9}[1]{RANDOMTOKENSAMPLING}}) to fit the token budget.
Else, we use the compute-optimal router to mask out hidden states ({\scalebox{0.9}[1]{OPTIMALTOKENROUTING}}).
However, the token-layer assignment may exceed the token budget, thus we may need to use {\scalebox{0.9}[1]{RANDOMTOKENSAMPLING}} upon the masked hidden states to remain within token budget (which overrides some router predictions).

\noindent\textbf{Masking before/after layer computations.}
For both routers, we mask the hidden states to fit token budget before layer computation.
For compute-optimal routing, 
we first mask the hidden states with router masks (where gating scores below a threshold $g_i<\tau$), then compute with the masked hidden states (Equation \ref{eq:masking}).
For routing-optimal routing, we first perform layer computation on hidden states, then mask the hidden states with router masks.

\subsection{Routing loss}

For each layer $l$,
suppose we have a binary router mask $\mathbf{m}_{\text{router}}^l=\{m_t\}^T$, and the mean router mask value for the layer is $\bar{m}^l=\frac{1}{T}\Sigma_t^T m_t$.
We compute the ratio of each layer's routing masks wrt the total mean routing masks for the model. 
Given a target masking threshold (e.g. $\tau=1.0$), we compute the difference between each layerwise router mask and $\tau$. The more layers that are close to $\tau$, the lower the router loss. 
For example, for $\tau=0.5$, layers with mean routing masks more or less than 0.5 are penalized accordingly.
We want to maximize token-layer assignment per layer, rather than balancing token-layer assignment across layers.
For example, 3 layers with $\bar{m}^l=1.0$ (21 with $\bar{m}^l=0.0$) is preferred over 24 layers with $\bar{m}^l=0.125$.

\vspace{-12pt}
\begin{equation}
\mathcal{L}_{router} = \sum_{l=1}^{L} \left( \frac{\bar{m}^l}{\sum_{l=1}^{L} \bar{m}^l}(\tau - \bar{m}^l) \right)^2
\label{eq:routerloss}
\end{equation}

\[
\mathcal{L} = \mathcal{L}_{\text{lm}} + \beta \cdot \mathcal{L}_{\text{router}}
\]

\vspace*{-0.4cm}
\section{Methodology}
\label{sec:methodology}

\noindent\textbf{Training mixture.}
The training mixture contains:
GSM8K \citep{cobbe2021trainingverifierssolvemath}, OpenMathInstruct-2 \citep{toshniwal2024openmath2}, Orca-Math \citep{mitra2024orcamath}, MathQA-numeric \citep{jie-lu-2023-leveraging}, SVAMP \citep{patel-etal-2021-nlp}
(Table \ref{tab:mixture}).
We construct a synthetic dataset of reasoning traces for this training mixture\footnote{Dataset: \url{https://huggingface.co/datasets/dattasiddhartha/elm-training}}.
We SFT on the base model's own reasoning traces of sequence length $<=$250 tokens.

\noindent\textbf{Evaluation datasets.}
After training on large training mixture, we evaluate on a broad range of math datasets, 
including
GSM8K, %
MathQA-numeric, %
SVAMP, %
AIME25,
AIME24,
AMC23,
Minerva \citep{10.5555/3600270.3600548},
OlympiadBench \citep{he-etal-2024-olympiadbench},
and GPQA \citep{rein2024gpqa}.
We evaluate with no few-shot examples (0-shot) and pass@1.
We evaluate correct answers with the Math-Verify library.
MathQA-numeric, a harder variation of MathQA \citep{amini-etal-2019-mathqa}, is formatted to return numerical answers. 
We evaluate the OlympiadBench subset of Competition difficulty, Text-only, Math, in English, and Open-ended question type.
Unless otherwise specified, we evaluate with {\scalebox{0.9}[1]{OPTIMALTOKENROUTING}} (routing-optimal router).

\section{Experiments}
\label{sec:experiments}

\begin{figure*}[!t]
\centering
\begin{subfigure}[b]{0.19\textwidth}
\centering
\includegraphics[width=\textwidth]{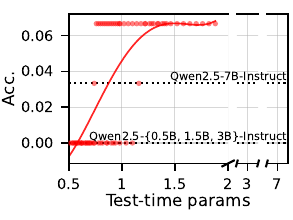}
\caption{AIME25}
\end{subfigure}%
\begin{subfigure}[b]{0.19\textwidth}
\centering
\includegraphics[width=\textwidth]{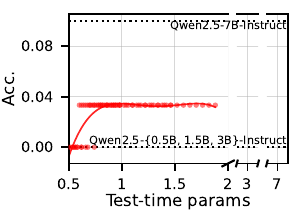}
\caption{AIME24}
\end{subfigure}%
\begin{subfigure}[b]{0.19\textwidth}
\centering
\includegraphics[width=\textwidth]{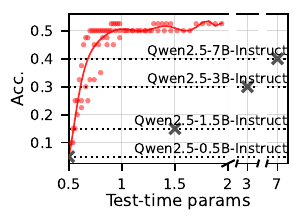}
\caption{AMC23}
\end{subfigure}%
\begin{subfigure}[b]{0.19\textwidth}
\centering
\includegraphics[width=\textwidth]{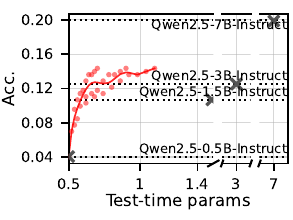}
\caption{MinervaMath}
\end{subfigure}%
\begin{subfigure}[b]{0.19\textwidth}
\centering
\includegraphics[width=\textwidth]{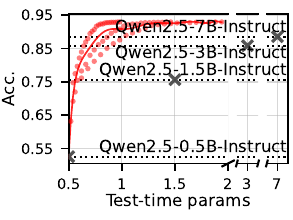}
\caption{SVAMP}
\end{subfigure}
\caption{Test-time parameter scaling improves math reasoning.}
\label{fig:differentdatasets}

\medskip

\begin{subfigure}[b]{0.19\textwidth}
\centering
\includegraphics[width=\textwidth]{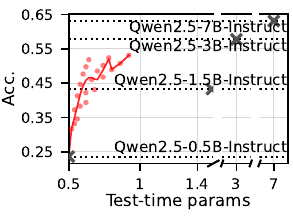}
\caption{MathQA-numeric}
\end{subfigure}%
\begin{subfigure}[b]{0.19\textwidth}
\centering
\includegraphics[width=\textwidth]{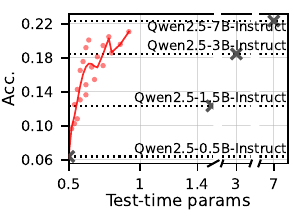}
\caption{OlympiadBench}
\end{subfigure}%
\begin{subfigure}[b]{0.19\textwidth}
\centering
\includegraphics[width=\textwidth]{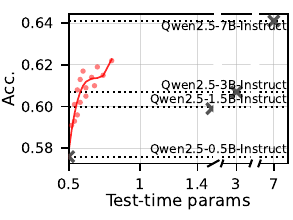}
\caption{Squad-v2}
\end{subfigure}%
\begin{subfigure}[b]{0.19\textwidth}
\centering
\includegraphics[width=\textwidth]{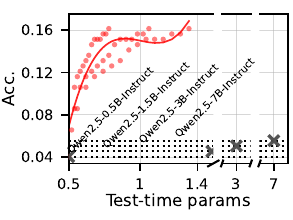}
\caption{GPQA}
\end{subfigure}
\caption{Test-time parameter scaling generalizes to competition math, passage QA, and science.}
\label{fig:otherdatasets}
\end{figure*}

\subsection{Test-time scaling: Can we increase compute to achieve better performance?}

\begin{wrapfigure}{r}{0.55\textwidth}
\centering
\vspace*{-0.5cm}
\hspace*{-1.2cm}
\includegraphics[width=1.17\linewidth]{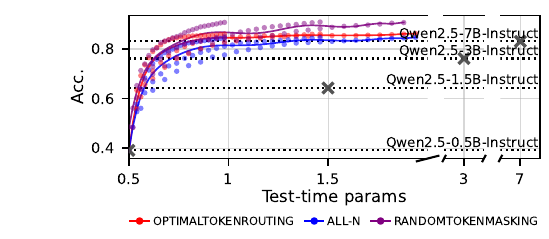}
\caption{
Under GSM8K, we compare different token-assignment schemes: {\scalebox{0.9}[1]{ALL-N}}, {\scalebox{0.9}[1]{OPTIMALTOKENROUTING}} (routing-optimal router), \scalebox{0.9}[1]{RANDOMTOKENSAMPLING} (BoN=16).}
\label{fig:alln_optimaltokenrouting_gsm8k}
\end{wrapfigure}

First, we evaluate TTS by evaluating the relationship between compute (number of generated test-time parameters) and reasoning performance (Figure \ref{fig:alln_optimaltokenrouting_gsm8k}).
We generated layers on all the tokens in the layer ({\scalebox{0.9}[1]{ALL-N}}, no router), and iteratively increase the test-time parameters (increasing the number of base layers to generate upon, and number of generated layers per base layer).
Using the routing-optimal router ({\scalebox{0.9}[1]{OPTIMALTOKENROUTING}}) tends to outperform {\scalebox{0.9}[1]{ALL-N}}.

ELM matches or exceeds frozen Qwen2.5 baselines at a fraction of the parameter count: ELM 0.58B outperforms the frozen 1.5B and ELM 0.7B approaches the frozen 3B, plateauing near 0.8 accuracy.
The pattern holds across challenging math benchmarks (Figure \ref{fig:differentdatasets}, Table \ref{tab:datasets}), answer formats (Figure \ref{fig:olympiadbench_answertype}), and subject categories (Figures \ref{fig:mathnumeric_category}, \ref{fig:olympiadbench_subfield}); scaling is stepwise rather than smooth---simple problems (GSM8K, SVAMP) improve continually, while competition-level problems (AIME) need many extra test-time parameters per gain---indicating selective routing by task complexity.
Per-category, ELM matches frozen 1.5B on geometry/number-theory, 3B on algebra, and 7B on combinatorics, and achieves $>$0\% on OlympiadBench-interval problems where every frozen Qwen up to 7B scores 0\%.

\subsection{From layer-wise to model-wise recurrence}

Building on the model-wise vs.\ layer-wise distinction from \S\ref{sec:introduction}, ELMs add \textit{useful} layer-wise intermediate computation that composes with model-wise recurrence (revision models, looped transformers); we evaluate this combination next.

\noindent\textbf{ELM+Revisions.}
While we could increase the number of generated layers per base layer,
another approach to scale the number of generated test-time parameters is to loop through the model multiple times (i.e. revisioning). 
Here we use layer skipping (where we can skip the base layer).
This means we only reuse the optimal layers during revision loops (unlike standard revision models, which reuse all layers for every loop).
This also allows a generated layer to replace a base layer.
Revisioning helps to refine responses, and ELM+Revision builds upon this (Table \ref{tab:revision_bon}).
We perform 2 revision loops, and the sequence lengths get longer, demonstrating that ELMs work with longer context sequences (despite only trained on $<=$250 token length).

\subsection{Scaling laws: number of base/generated layers}

The number of generated test-time parameters can be tweaked with the (i) number of base layers to generate upon and (ii) number of generated layers per base layer.
In Table \ref{tab:datasets}, the same number of test-time parameters can be achieved by different combinations of base layers and generated layers.
A high number of base layers (upon which to generate layers) is more helpful than a high number of generated layers (per base layer).
In Figure \ref{fig:scalinglaw},
we compare the gains from base layers against generated layers.
N=1 achieves 0.8 accuracy much faster than N=2-3 with much fewer parameters generated, because it is scaling along number of base layers to generate upon.
N=1, N=2, N=3 can all achieve similar terminal accuracy, but with very different sets of generated model parameters. 
Though the terminal accuracy for N=3 is higher than N=1-2, it may be more computationally efficient to generate N=1 and scale along the number of base layers.
As such, during training, increasing the number of layers generated helps to a certain point, after which increasing the number of base layers we generated layers upon  is the limiting factor. 
We evaluate by selecting the last N base layers of the model, though this is only a heuristic we use. The model performance improves as we sample more layers from the bottom. We do not have a specific mechanism for selecting a subset of base layers, though the router can perform this function (e.g. a router can choose to skip a base layer by assigning no layers to any tokens).

Training with more generated layers transferrably help with generating fewer layers.
In Figure \ref{fig:pretrain}, smaller numbers of generated layers achieve lower loss.
Moreover, training upto N generated layers generalizes to $>$N generated layers during inference (Figure \ref{fig:gen46}).
Though the model was trained to generate upto N=3 layers, it behaves "serendipitously" when generating N=4-6 layers.
For questions that no ELM configuration upto \{ [23, ..., 0], N=1-3 \} can solve, generating N=4-6 is able to solve some of these unsolved problems (Figure \ref{fig:gen46}(b)), at the expense of incorrectly answering some previously-correct questions (Figure \ref{fig:gen46}(a)).

\subsection{Router: Using the optimal amount of compute}

TTS alleviates under-computation, but suffers from over-computation.
We would like to exercise just-in-time computation, where we intervene on embeddings computation in the middle of a forward pass.
Revisioning catches generation errors after decoding the token, but we may prefer to fix generation errors as soon as the embedding is processed.
Layer skipping helps models avoid over-computation that may degrade the embeddings, or counter under-computation by letting the embeddings pass to the next layer.

\noindent\textbf{Token-layer assignment schemes.}
We compare different inference methods (and their underlying token-layer assignments schemes) to illustrate their different tradeoffs.

{\scalebox{0.9}[1]{OPTIMALTOKENROUTING}} uses less tokens than {\scalebox{0.9}[1]{ALL-N}} (Table \ref{tab:maskthreshold}). For a fixed token budget, {\scalebox{0.9}[1]{OPTIMALTOKENROUTING}} does better. 
For a fixed number of base layers, {\scalebox{0.9}[1]{ALL-N}} does better.
While {\scalebox{0.9}[1]{ALL-N}} and {\scalebox{0.9}[1]{OPTIMALTOKENROUTING}} are somewhat deterministic, {\scalebox{0.9}[1]{RANDOMTOKENSAMPLING}} allows sampling different token-layer assignments (e.g. with Best-of-N (BoN) decoding). We find {\scalebox{0.9}[1]{OPTIMALTOKENROUTING}} performing comparably with {\scalebox{0.9}[1]{RANDOMTOKENSAMPLING}} BoN=16 (Figure \ref{fig:alln_optimaltokenrouting_gsm8k}, Table \ref{tab:datasets}).
For smaller number of test-time parameters generated, BoN=16 performs comparably with {\scalebox{0.9}[1]{OPTIMALTOKENROUTING}}, sometimes {\scalebox{0.9}[1]{OPTIMALTOKENROUTING}} performs slightly better, sometimes slightly worse.
But for larger number of test-time parameters generated, BoN=16 consistently outperforms {\scalebox{0.9}[1]{OPTIMALTOKENROUTING}}, and we do not see plateauing like with {\scalebox{0.9}[1]{OPTIMALTOKENROUTING}}.
Though {\scalebox{0.9}[1]{RANDOMTOKENSAMPLING}} cannot leverage heuristics (like a router), it benefits from scaling its sampling count N.
This shows that the router helps uncover the optimal pathways to solving problems that would have taken multiple random mask sampling.

\noindent\textbf{Compute budget.}
We control compute budget with token-layer assignment, for which masking threshold and token budgets are levers.
The router outperforms on a “relative” scale, where we compare based on the number of test-time parameters generated (Table \ref{tab:maskthreshold}).
For example, a router with masking threshold $\tau$=0.5 is masking about 0.5 tokens per layer, or generating 0.5 the number of generated layers.
If we compare ([23], N=3) with {\scalebox{0.9}[1]{ALL-N}} (0.56B params) against ([23], N=3) with $\tau$=0.5 (0.53B params), then {\scalebox{0.9}[1]{ALL-N}} easily outperforms. But if we compare based on the same number of test-time parameters generated, then ([23, 22], N=2) with $\tau$=0.5 (0.56B params) outperforms ([23], N=3) with {\scalebox{0.9}[1]{ALL-N}}.
This shows a tradeoff: we can introduce compute-optimality for a (base layers, generated layers) combination, but this compute-optimality will be worse than generating layers for every token ({\scalebox{0.9}[1]{ALL-N}}).
This also shows the router is able to learn and find the optimal routing pathways.

The compute budget can be adaptive. Each separate router is trained with a fixed masking threshold $\tau$. 
As $\tau$ decreases (from 0.7 to 0.3), the performance decreases.
There is a minimum masking threshold $\tau$: if $\tau$ is too low (0.3), then there is not enough token-layer assignments to generate layers.
If a user is compute-constrained, they could use {\scalebox{0.9}[1]{OPTIMALTOKENROUTING}} (compute-optimal router).
Else, {\scalebox{0.9}[1]{ALL-N}} (for pass@1) or {\scalebox{0.9}[1]{RANDOMTOKENSAMPLING}} (for pass@N).
{\scalebox{0.9}[1]{ALL-N}} does not strictly underperform {\scalebox{0.9}[1]{OPTIMALTOKENROUTING}}, outperforming for a small number of base layers (e.g. $<$5), but plateauing (and underperforming) for larger number of base layers (e.g. $>$5).
For larger number of base layers, over-computation can be a problem with {\scalebox{0.9}[1]{ALL-N}}, which can worsen performance.
Other than compute-optimality, {\scalebox{0.9}[1]{OPTIMALTOKENROUTING}} avoids over-computation in such cases.

\noindent\textbf{Interpreting routing patterns.}
Averaged over dataset inputs, we observe non-zero variance in the average number of generated layers per base layer (Table \ref{tab:avgpertoken}-\ref{tab:perbaselayer}).
Both show which token positions engage in layer generation, and we learn the router is making input-dependent routing decisions (not just predicting {\scalebox{0.9}[1]{ALL-N}}).
Qualitatively, the decoding patterns for the first 20 decoded tokens (Figure \ref{fig:qualexamples}) highlights the number of generated layers per token position varies.

\subsection{Parameter-efficient Fine-tuning (PEFT)}

ELM is similar to meta tokens (e.g. prompt tuning, pause tokens) in that 
we efficiently resurface base model capabilities with no/minimal base model parameter changes.
The w2w module is learning to map weights to weights (with embeddings as context), but does not explicitly learn the downstream task (math).
Hence, ELM is a good PEFT alternative. Unlike other looping architectures, ELM can be retrofitted to existing base models. Though it adds more parameters than LoRA or adapter layers, it is a good in-between solution between small PEFT modules and full full-tuning. 
While we demonstrate a well-scaled setup, smaller variations can work. 
A smaller w2w module can have fewer transformer blocks,
generate LoRA weights for a layer instead of the full layer weights, 
set smaller chunk sizes, etc.

ELM adapts to a broader range of datasets outside of math, including science (GPQA) (Figure \ref{fig:gpqa}, Figure \ref{fig:otherdatasets}(d)) and passage reading comprehension (SQuAD-v2) (Figure \ref{fig:otherdatasets}(c)).
Notably, we find that pre-training the model on math-only tasks still introduces TTS for other non-math question-answering datasets.
While our training mixture is composed of math-focused datasets and does not intentionally target science domains, it is possible some science content is incidental (e.g. physics word problems framed as math exercises).

\subsection{Theorem proving}

\begin{wrapfigure}{r}{0.28\textwidth}
\centering
\vspace*{-0.5cm}
\includegraphics[width=\linewidth]{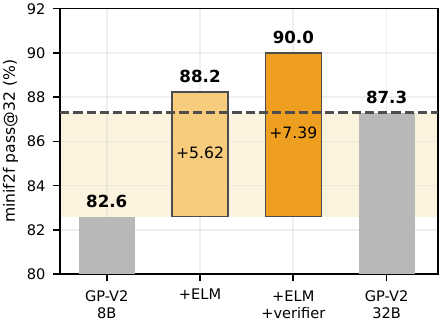}
\caption{Theorem proving on minif2f.}
\label{fig:theoremproving}
\end{wrapfigure}

We reproduce our training recipe on theorem proving.
We generate the training dataset by sampling learn proofs (though the original labels are highly-consistent lean proof formatting).
Random mask sampling can scale with lean-verifier-based sampling.
We add to post-training with self-expansion on Goedel-Prover-V2 \citep{lin2025goedelproverv2scalingformaltheorem}, which fine-tunes upon Qwen3.
We reimplement our Qwen2.5-ELM model class for Qwen3, so that we can load GoedelProver-v2 8B and 32B weights, and design a custom sharding scheme (Appendix \ref{sec:sharding}).
This lets us generate many layers, despite lean's long token sequence proofs.
We trained on DeepSeek-Prover-V1 \citep{xin2024deepseekproveradvancingtheoremproving}, lean-workbook \citep{ying2025leanworkbooklargescalelean}, and minif2f \citep{zheng2021minif2f}, and evaluate on minif2f.
We continue to observe gains from self-expansion, more from sampling 10 random masks per pass@32 with the lean verifier (Figure \ref{fig:theoremproving}).

\section{Conclusion}

Expanding Language Models introduces a new paradigm for test-time scaling, where we perform recurrence/looping on 1 layer that generates additional layers (and their weights).
We evaluate this on a range of competitive mathematical reasoning tasks, and demonstrate a frozen 0.5B model can self-expand to perform competitively or outperform much larger models. 
Without any specific training for other domains, we also demonstrate improvements in science domains and passage question-answering as well, suggesting that ELMs can be an alternative PEFT module for reasoning and other multi-task learning problems.
We hope this will pave the way for more alternative paths to test-time scaling beyond model-level recurrence.

\clearpage

\bibliography{references}
\bibliographystyle{plainnat}

\newpage
\appendix
\begingroup
\renewcommand{\contentsname}{Appendix}
\setcounter{tocdepth}{2}
\small
\setlength{\parskip}{1pt}
\makeatletter
\renewcommand*\l@section[2]{%
  \ifnum \c@tocdepth >\z@
    \addpenalty\@secpenalty
    \addvspace{3pt \@plus\p@}%
    \setlength\@tempdima{1.5em}%
    \begingroup
      \parindent \z@ \rightskip \@pnumwidth
      \parfillskip -\@pnumwidth
      \leavevmode \bfseries
      \advance\leftskip\@tempdima
      \hskip -\leftskip
      #1\nobreak\hfil \nobreak\hb@xt@\@pnumwidth{\hss #2}\par
    \endgroup
  \fi}
\makeatother
\tableofcontents
\endgroup
\newpage

\section{Training curves}

\paragraph{Loss function.}
We train the self-expanding layer with supervised fine-tuning (SFT) on next-token prediction loss.
With the router, we add the router loss to the next-token prediction loss.
We can train ELM 
with other training algorithms (SFT, DPO, GRPO, etc).
We train with Adam, with a learning rate of 1e-6 (linear scheduler), and a batch size of 4.

We tested our training across 3 types of GPUs (A40, L40, H100). 
1 GPU has sufficient memory to load the model and data for training and inference.
For distributed multi-GPU training, we can do distributed dataloading, where we can train on much larger batch sizes across multiple GPUs (with an instantiation of a model on each GPU).

\paragraph{Weights-to-Weights module architecture.}
There is previous work in generating weights as output, such as hypernetworks \citep{ha2017hypernetworks}, diffusion models \citep{soro2024diffusionbasedneuralnetworkweights}, etc.
There is also previous work in passing weights as inputs, such as learned optimizers \citep{metz2022velotrainingversatilelearned}, neural functional networks \citep{nft}, graph metanetworks \citep{lim2023graphmetanetworksprocessingdiverse}.
Weights-to-Weights  takes an input weight $W$ and returns output weight $W$ in a recurrent fashion, using embeddings as context.

First we implemented w2w with an \textbf{MLP}.
Small MLPs (3-6 layers) worked well, 
but to encode positionality with attention and support scale-up, we needed to implement w2w as a transformer.
Thus, we implement w2w as a \textbf{decoder-only transformer}. 
It directly receives embeddings and previous layer weights as an input, 
and returns model weights as output. 
Transformer-based w2w training was highly unstable, with issues such as exploding logits, high loss, wide loss fluctuations, etc.
To resolve these issues,
we set the weights initialization
to randomly initialize with mean 0.0 and standard deviation 2e-4. 

To ablate recurrent weights, we compared training 
Embeddings-to-Weights against (Embeddings+Weights)-to-Weights, i.e. do we need to pass weights as input.
Empirically, 
learning to perturb weights performs much better than only using embeddings for weights information. 
Not using recurrent weights works comparably well when we use a different w2w model for each base layer (i.e. not a shared w2w model).
However, using weights information becomes more important when we reuse the w2w model for multiple base layers. 

\begin{figure*}[ht]
\centering
\begin{subfigure}[t]{0.32\textwidth}
\centering
\includegraphics[width=\textwidth]{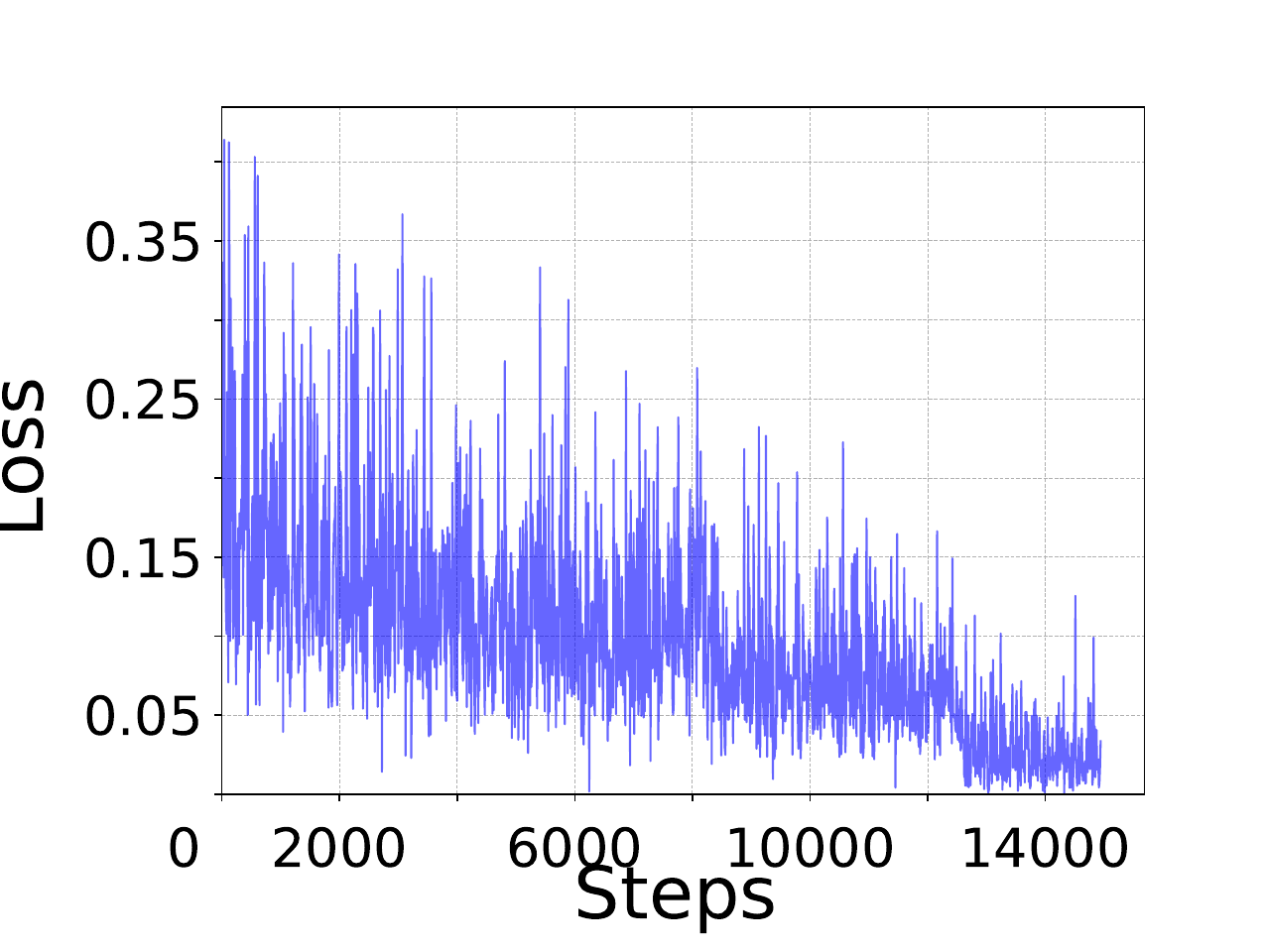}
\caption{Loss (ELM + router)}
\end{subfigure}
\begin{subfigure}[t]{0.32\textwidth}
\centering
\includegraphics[width=\textwidth]{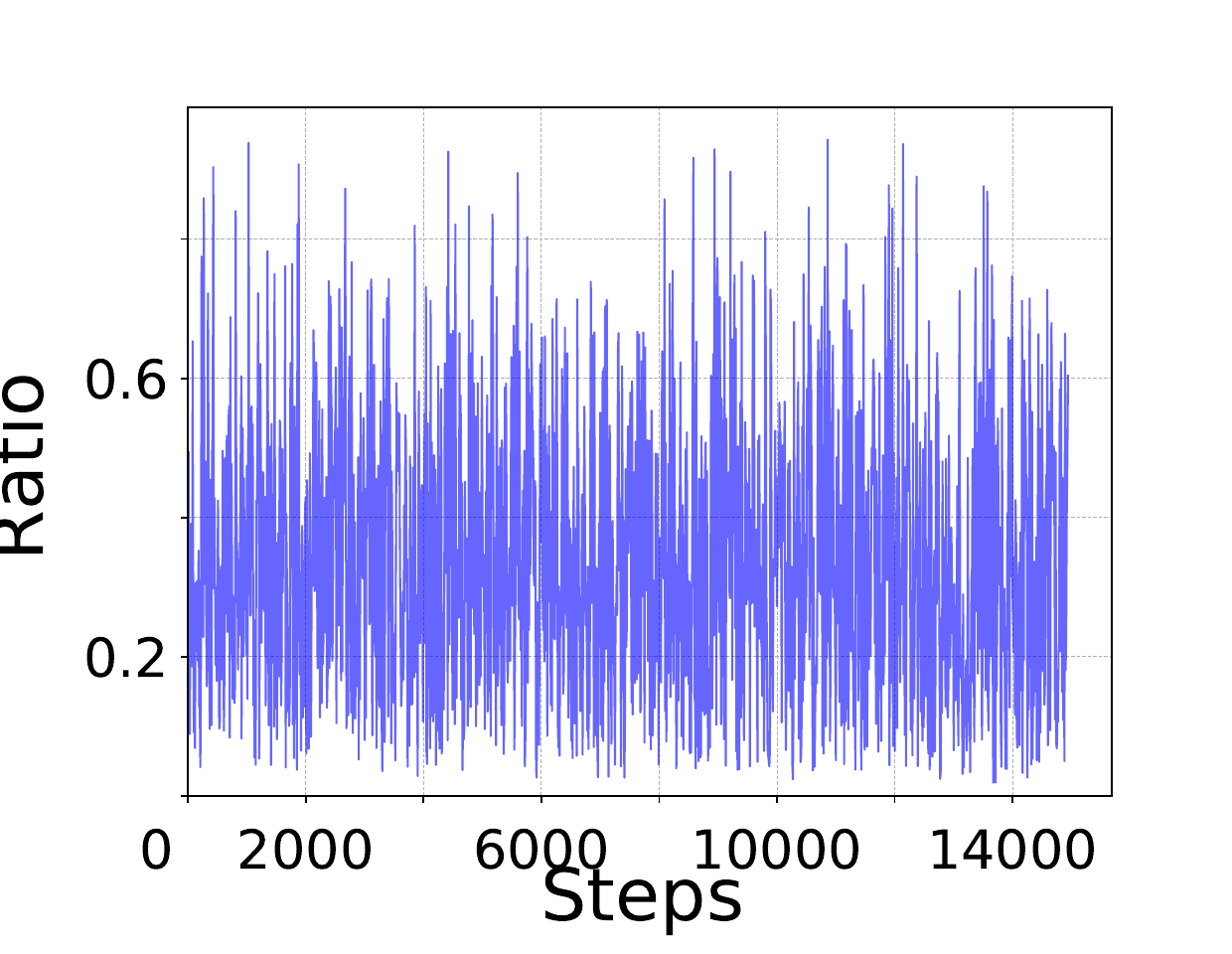}
\caption{Masking ratio (Token-Layer Assignment)}
\end{subfigure}
\begin{subfigure}[t]{0.32\textwidth}
\centering
\includegraphics[width=\textwidth]{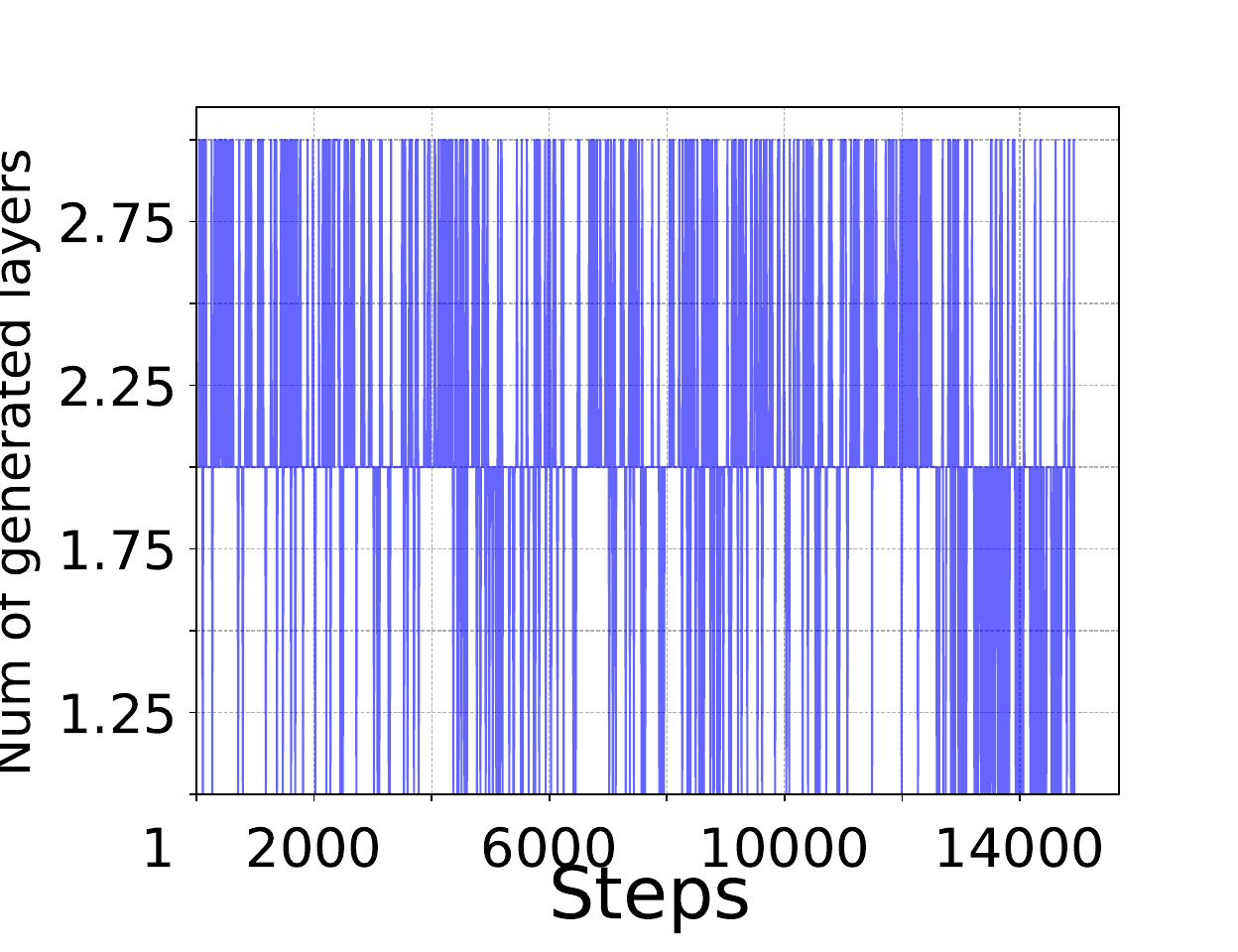}
\caption{Num of generated layers}
\end{subfigure}
\begin{subfigure}[t]{0.32\textwidth}
\centering
\includegraphics[width=\textwidth]{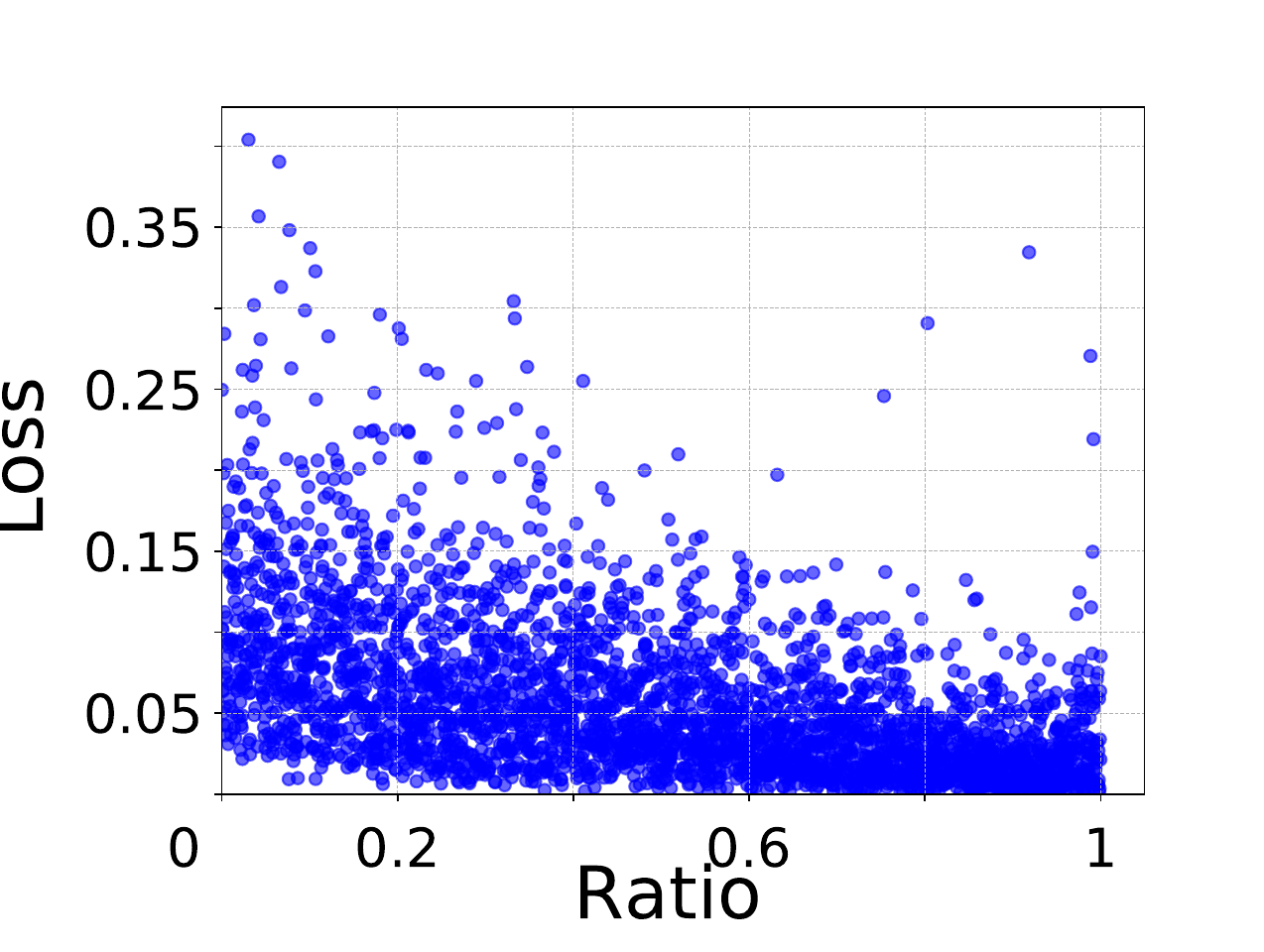}
\caption{Loss vs Masking ratio}
\end{subfigure}
\begin{subfigure}[t]{0.32\textwidth}
\centering
\includegraphics[width=\textwidth]{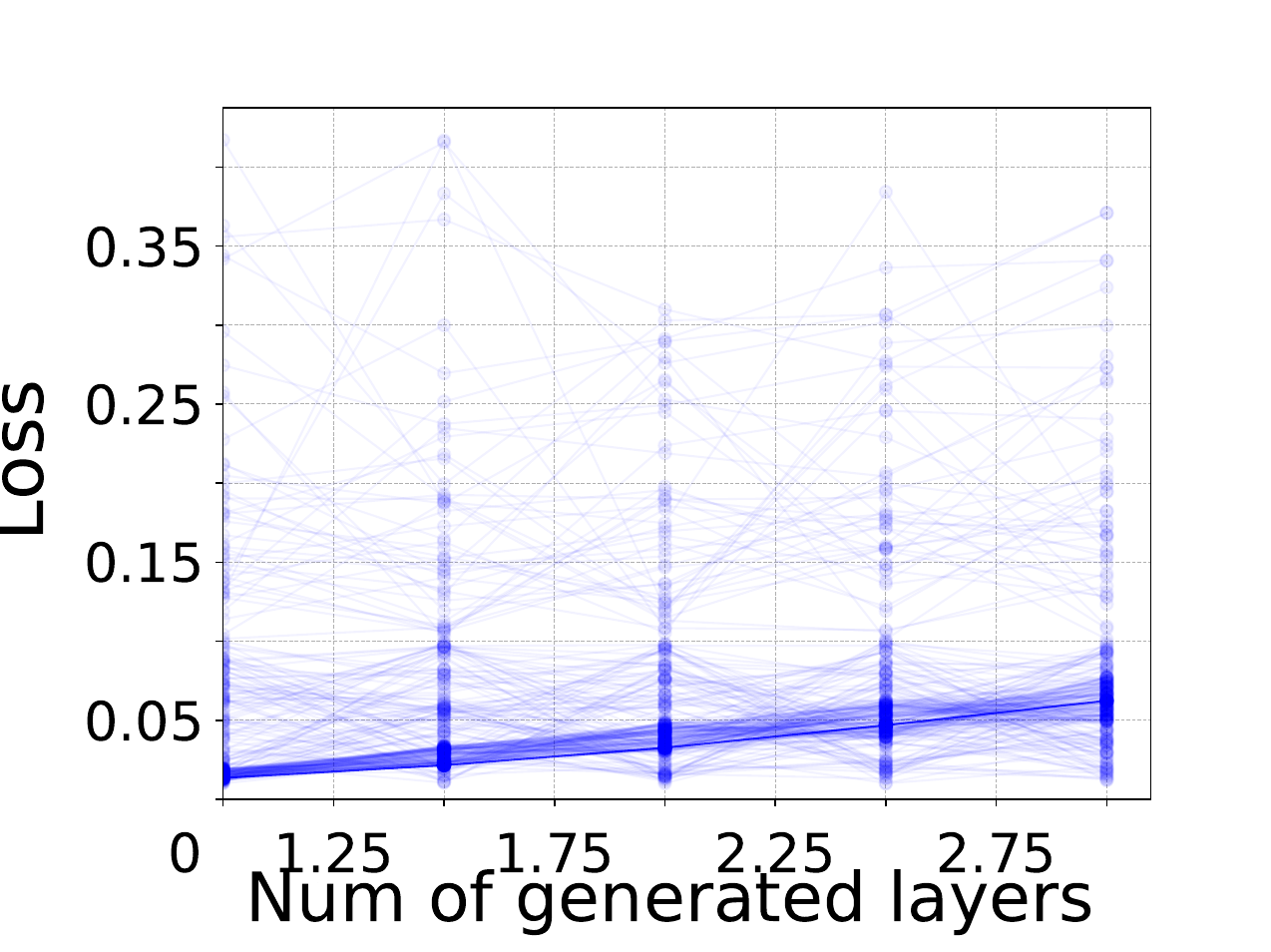}
\caption{Loss vs Num of generated layers}
\end{subfigure}
\begin{subfigure}[t]{0.32\textwidth}
\centering
\includegraphics[width=\textwidth]{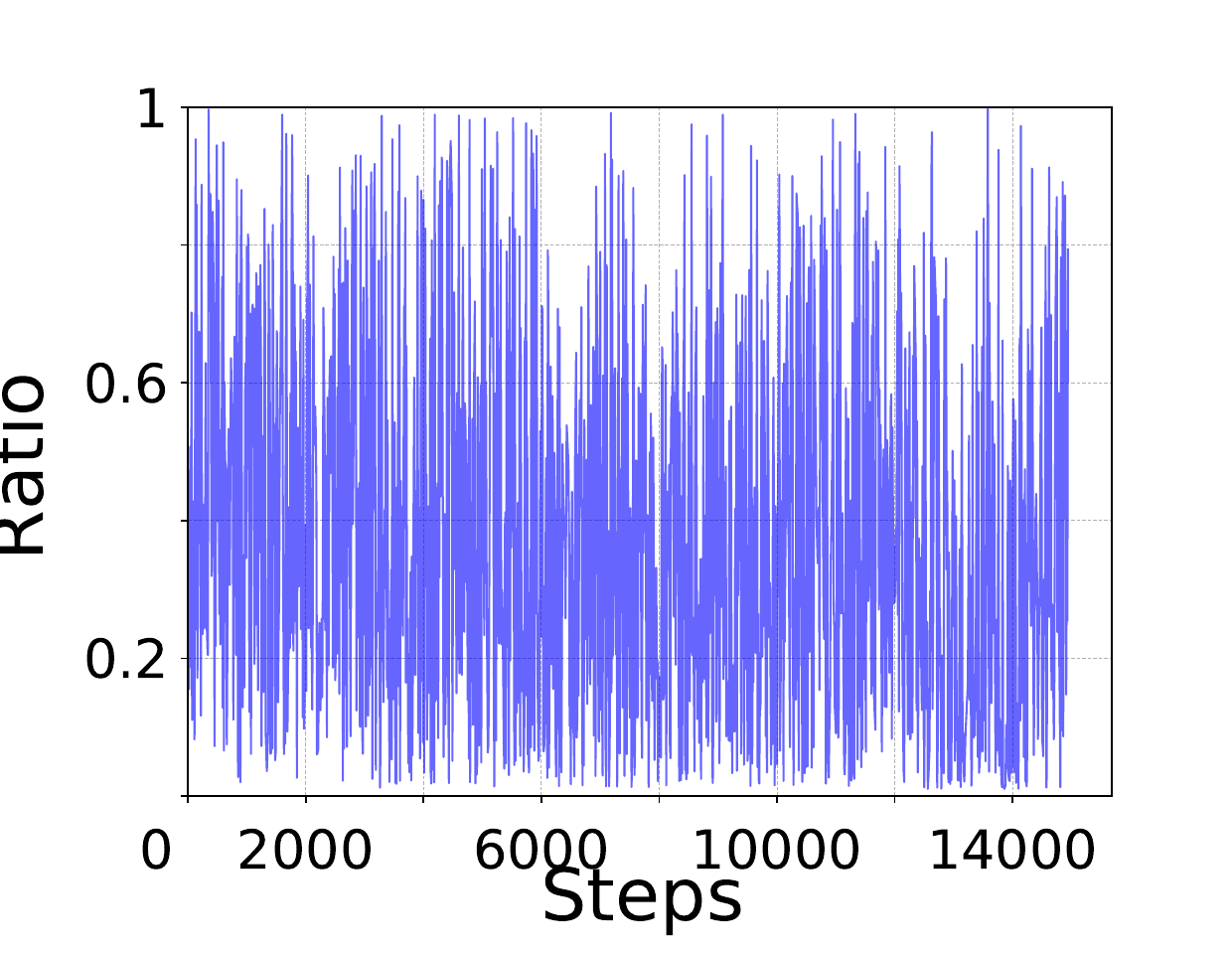}
\caption{Masking ratio for layer 3 (which is the second base layer (generated layers also have masking ratios))}
\end{subfigure}
\caption{
Pretraining curves
}
\label{fig:pretrain}
\end{figure*}

\paragraph{Pretraining properties.}
In Figure \ref{fig:pretrain},
we show over a large number of training steps that ELM loss (including router loss) can converge.
The model is trained to be adaptive, encountering highly varying masking ratio and number of generated layers throughout training.
To train the model effectively, we monitor the 
loss over number of generated layers, 
and loss over masking ratio, 
such that loss is low over a wide range of configurations.
For example, we can see as the masking ratio remains high, the loss tends to trend downwards.
We also see that loss tends to be  lower for lower number of generated layers (as generating larger number of layers helps training lower number of layers too).

\paragraph{Randomized depth.}
\textbf{Fixed depth training} (training on a fixed number of generated layers N) performs worse than \textbf{random depth training} (randomly sampling the number of generated layers between 1-N per train step) (Figure \ref{fig:pretrain}).
Randomized depth training takes longer to converge because we need to lower the loss for each sampled number of generated layers.
However, the loss of generating (1, 2, ..., N-1, N) layers is lower
under randomized depth than fixed depth. 
Generating less layers ($<$N) at test=-time is important, 
as it lets users run TTS with fewer generated layers without performance degradation.
We also notice that training with randomized depth also helps generalize to larger unseen numbers of generated layers ($>$N).
When we train for fixed depth, 
the model will expect to generate all N layers, and discourage early exit.
When the (N-1)th layer is generated, the model is trained to assume another Nth layer is going to be generated, and thus under-computes the embeddings.
With randomized depth, the model expects different depths, and does not know if it will pass the embeddings through another generated layer or not, and it relies on the router to judge.
Hence, for fixed depth training, if we train with a fixed N during training, we need to use the same N during test-time.

\paragraph{Sampling base layers.}
One variation we tested was randomly sampling the number of base layers that we generate layers for.
Given a min and max number of base layers, we sampled the number of base layers per train step. 
If we sample fewer base layers, this ensures we can allocate more of the token budget to those layers, ensuring a high token-layer assignment per layer. If we sample more base layers, similarly we may tend to have lower token-layer assignment per layer.
We find that this does not help with training significantly, and do not use this.
Instead, it is better to train with as many layers as possible, with as high token-layer assignment per layer.

\paragraph{Multi-task training.}
Weights generation is a common approach in multi-task or meta learning.
One advantage of our w2w module is that we can learn multiple tasks and generate layers for (unseen) tasks.
This can be useful for other post-training applications, such as steering (e.g. pluralistic alignment), personalization, etc.

PEFT modules are usually task-specific, trained one task at a time. 
While we can craft a small ELM model (1 transformer block for the w2w module, chunk size 10,000), for a large number of tasks T, we can reuse 1 ELM model to tackle these many tasks, where PEFT modules (e.g. LoRA) may require T different copies. At scale, ELM may offer more parameter-efficiency.

\paragraph{Hyperparameters.}
With the correct initialization, architectural hyperparameters do not tend to affect the model training that much. We selected our current hyperparameters to balance between model quality vs computation cost. For example, we can train bigger w2w modules, but with an increase in compute cost. Moreover, we find that smaller w2w modules perform reasonably well.

\begin{table}[h]
\centering
\footnotesize
\caption{Ablation: w2w module size, input size, and output size.}
\label{tab:w2w_size}
\begin{tabular}{@{}lccccc@{}}
\toprule
& \begin{tabular}[b]{@{}c@{}}GSM8K\\accuracy\end{tabular} & \begin{tabular}[b]{@{}c@{}}w2w module\\params (M)\end{tabular} & \begin{tabular}[b]{@{}c@{}}FLOPs (per w2w\\forward pass)\end{tabular} & \begin{tabular}[b]{@{}c@{}}Wall clock\\time (s)\end{tabular} & \begin{tabular}[b]{@{}c@{}}Memory\\(GB)\end{tabular} \\
\midrule
\multicolumn{6}{@{}l}{\textit{w2w size (Transformer blocks $\times$ Attention heads):}} \\
\quad $2 \times 2$ & 0.646 & 119 & 4.5e8 & 2.71 & 2.83 \\
\quad $4 \times 2$ & 0.650 & 137 & 4.8e8 & 2.85 & 2.86 \\
\quad $4 \times 4$ & 0.652 & 139 & 2.1e9 & 2.86 & 2.87 \\
\quad $8 \times 4$ & 0.658 & 177 & 5.6e9 & 3.14 & 2.94 \\
\midrule
\multicolumn{6}{@{}l}{\textit{Chunk size (input/output size):}} \\
\quad 10k \ (350 chunks) & 0.648 & 45 & 1.0e8 & 3.63 & 2.68 \\
\quad 100k \ (35 chunks) & 0.650 & 137 & 4.7e8 & 2.85 & 2.86 \\
\quad 500k \ (7 chunks) & 0.649 & 547 & 2.1e9 & 5.88 & 3.68 \\
\bottomrule
\end{tabular}
\end{table}

\begin{table}[h]
\centering
\footnotesize
\setlength{\tabcolsep}{4pt}
\caption{Ablation: Size of generated weights.}
\label{tab:w2w_config}
\begin{tabular}{@{}L{0.325\textwidth}C{0.075\textwidth}C{0.17\textwidth}C{0.125\textwidth}C{0.085\textwidth}C{0.07\textwidth}@{}}
\toprule
Config & GSM8K accuracy & Num of generated params in floating layer (M) & FLOPs to generate 1 layer's weights & Wall clock time (s) & Memory (GB) \\
\midrule
\multicolumn{6}{@{}l}{\textit{Full-layer weights:}} \\
\quad MLP intermediate size $=$ 608 & 0.650 & 3.47 & 1.6e10 & 2.85 & 2.81 \\
\quad MLP intermediate size $=$ 1216 & 0.653 & 5.1 & 2.4e10 & 3.07 & 2.82 \\
\quad MLP intermediate size $=$ 4864 & 0.655 & 14.9 & 7.0e10 & 5.44 & 2.84 \\
\midrule
\multicolumn{6}{@{}l}{\textit{Module-specific weights:}} \\
\quad Generate self-attn weights only & 0.605 & 1.84 & 8.6e9 & 2.83 & 2.80 \\
\quad Generate mlp weights only & 0.615 & 1.63 & 7.7e9 & 2.81 & 2.80 \\
\quad Generate self-attn $+$ mlp weights (not 0.0018M layernorms) & 0.648 & 3.47 & 1.6e10 & 2.84 & 2.81 \\
\quad Generate self-attn $+$ mlp $+$ layernorm weights & 0.650 & 3.47 & 1.6e10 & 2.84 & 2.81 \\
\bottomrule
\end{tabular}
\end{table}

Tables \ref{tab:w2w_size}-\ref{tab:w2w_config} show an ablative sweep on how GSM8K accuracy ({\scalebox{0.9}[1]{RANDOMTOKENMASKING}}, $[23, 22, 21]$, $N{=}1$) changes when we vary the w2w module's size, input size, and output size.
Particularly for scalability, we highlight that our floating layer (that loads generated weights) is smaller (3.47M params) than the standard base model's layer (14.9M params), by reducing the MLP intermediate size from 4864 to 608. As long as the floating layer receives and returns hidden states of the same dimensions, we can reduce its parameter count by making its modules (e.g. self-attn, mlp) smaller.
If we use a smaller floating layer or generate weights for specific modules only, the w2w module size remains the same, but it means we need to generate fewer weights chunks (i.e. fewer w2w FLOPs).

For scaling, this means we should adapt the w2w module to the compute constraints available. The w2w module can be made bigger or smaller depending on available capacity. The minimum size of the w2w module is dependent on quality. For example, if we use a bigger base model, the input/output size of w2w is not dependent on the number of parameters in the base layer, since we can fix the chunk size.
For parameter-efficient fine-tuning use cases, we can make the w2w module as small as possible (e.g. reducing chunk size and w2w size) to even below 10-50M params.

\section{Test-time scaling comparisons}
\label{sec:appendix_revision}

\begin{figure}[!ht]
\centering
\includegraphics[width=0.65\textwidth]{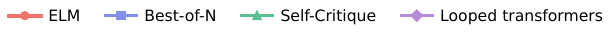}

\begin{subfigure}[t]{0.272\textwidth}
\centering
\includegraphics[width=\linewidth]{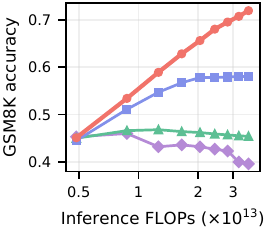}
\caption{Accuracy}
\end{subfigure}
\hspace{0.75cm}
\begin{subfigure}[t]{0.275\textwidth}
\centering
\includegraphics[width=\linewidth]{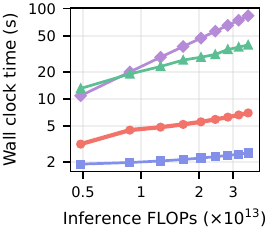}
\caption{Wall clock time (log scale)}
\end{subfigure}
\hspace{0.75cm}
\begin{subfigure}[t]{0.262\textwidth}
\centering
\includegraphics[width=\linewidth]{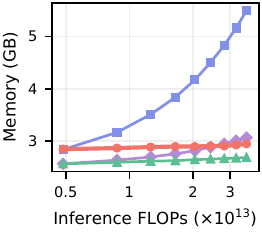}
\caption{Memory}
\end{subfigure}

\vspace{0.8em}

\begin{minipage}{\textwidth}
\centering
\scriptsize
\setlength{\tabcolsep}{4pt}
\begin{tabular}{@{}lcccc@{}}
\toprule
FLOPs & $N$ & Wall clock time (s) & Memory (GB) & GSM8K \\
\midrule
\multicolumn{5}{@{}l}{\textit{ELM}} \\
\quad 4.86e12 & 1 $\times$ {[}23{]} & 3.18 & 2.85 & 0.451 \\
\quad 8.74e12 & 1 $\times$ {[}23,22{]} & 4.54 & 2.87 & 0.534 \\
\quad 1.26e13 & 1 $\times$ {[}23,22,21{]} & 4.89 & 2.89 & 0.589 \\
\quad 1.65e13 & 1 $\times$ {[}23,22,21,20{]} & 5.25 & 2.90 & 0.628 \\
\quad 2.04e13 & 1 $\times$ {[}23,...,19{]} & 5.60 & 2.90 & 0.656 \\
\quad 2.42e13 & 1 $\times$ {[}23,...,18{]} & 5.96 & 2.91 & 0.680 \\
\quad 2.81e13 & 1 $\times$ {[}23,...,17{]} & 6.31 & 2.91 & 0.695 \\
\quad 3.20e13 & 1 $\times$ {[}23,...,16{]} & 6.67 & 2.93 & 0.707 \\
\quad 3.58e13 & 1 $\times$ {[}23,...,15{]} & 7.02 & 2.95 & 0.719 \\
\midrule
\multicolumn{5}{@{}l}{\textit{Best-of-N}} \\
\quad 4.86e12 & 6 & 1.91 & 2.84 & 0.445 \\
\quad 8.74e12 & 11 & 1.99 & 3.17 & 0.511 \\
\quad 1.26e13 & 15 & 2.07 & 3.51 & 0.547 \\
\quad 1.65e13 & 20 & 2.15 & 3.84 & 0.567 \\
\quad 2.04e13 & 25 & 2.23 & 4.17 & 0.578 \\
\quad 2.42e13 & 30 & 2.31 & 4.50 & 0.578 \\
\quad 2.81e13 & 34 & 2.38 & 4.83 & 0.579 \\
\quad 3.20e13 & 39 & 2.46 & 5.16 & 0.580 \\
\quad 3.58e13 & 44 & 2.54 & 5.49 & 0.580 \\
\midrule
\multicolumn{5}{@{}l}{\textit{Self-Critique}} \\
\quad 4.86e12 & 3 & 13.10 & 2.57 & 0.450 \\
\quad 8.74e12 & 4 & 18.93 & 2.60 & 0.466 \\
\quad 1.26e13 & 5 & 22.90 & 2.62 & 0.468 \\
\quad 1.65e13 & 6 & 26.95 & 2.63 & 0.464 \\
\quad 2.04e13 & 7 & 29.00 & 2.65 & 0.462 \\
\quad 2.42e13 & 7 & 31.08 & 2.66 & 0.459 \\
\quad 2.81e13 & 8 & 35.30 & 2.67 & 0.457 \\
\quad 3.20e13 & 8 & 37.45 & 2.68 & 0.455 \\
\quad 3.58e13 & 9 & 39.63 & 2.69 & 0.454 \\
\midrule
\multicolumn{5}{@{}l}{\textit{Looped transformers}} \\
\quad 4.86e12 & 6 & 10.89 & 2.57 & 0.453 \\
\quad 8.74e12 & 11 & 19.94 & 2.64 & 0.460 \\
\quad 1.26e13 & 16 & 29.00 & 2.70 & 0.432 \\
\quad 1.65e13 & 21 & 38.05 & 2.76 & 0.436 \\
\quad 2.04e13 & 26 & 47.11 & 2.82 & 0.432 \\
\quad 2.42e13 & 31 & 56.16 & 2.89 & 0.427 \\
\quad 2.81e13 & 36 & 65.22 & 2.95 & 0.423 \\
\quad 3.20e13 & 41 & 74.27 & 3.01 & 0.400 \\
\quad 3.58e13 & 46 & 83.33 & 3.07 & 0.396 \\
\bottomrule
\end{tabular}

\subcaption{$N$ is samples for Best-of-N, revision rounds for Self-Critique, and loops for Looped transformers; for ELM it is the number of generated layers per base layer $\times$ which base layers are expanded.}
\end{minipage}
\caption{Test-time scaling comparison at matched inference FLOPs.}
\label{fig:isoflop}
\end{figure}

\paragraph{Baselines.}
We compare the different TTS methods standalone, to see how much each method adds on top of each other. We also measure compute FLOPs incurred during the forward passes, accuracy, wall-clock time, and GPU memory used (Table \ref{fig:isoflop}).

The base model for all baselines are Qwen2.5-0.5B-Instruct.
Solving math reasoning problems requires generating chain-of-thought anyways \citep{wei2022chain}. Since all of our methods use CoT, we do not evaluate CoT separately. Each decoded token is a forward pass through the model.
Best-of-n \citep{cobbe2021trainingverifierssolvemath, snell2025scaling} samples N responses, and we pick the sample that matches the correct answer, i.e. ground-truth verifier. As such, we do not separately evaluate with a trained verifier / reward model.
For revisioning/self-critique \citep{madaan2023selfrefine}, after generating the initial response, we pass the response back through the model to self-critique and revise its response, and return a revised response. This can repeat N times. Decoding-based TTS methods (such as CoT and self-critique) tend to generate much longer token sequences. They may not generate layers, but they do incur significant FLOPs from repeated forward passes during decode. Sometimes generating a layer and decoding fewer tokens may spend comparatively less compute.
In looped transformers \citep{dehghani2018universal, yang2024loopedtransformersbetterlearning}, the hidden states from the last layer are passed back to the first layer, and through all the model layers again. We loop through the model N times. 
We train the Qwen2.5-0.5B-Instruct as a looped transformer in-line with \citet{geiping2025scalingtesttimecomputelatent}, where we sample N loops from (1, 50) per train step.

For ELM, we use the w2w module and router, with {\scalebox{0.9}[1]{RANDOMTOKENMASKING}}, {\scalebox{0.9}[1]{DECODETOKENONLY}}, $\tau=0.15$. This means we generate layers on decode tokens only, not prefill tokens. During autoregressive decode, we generate a layer for one token at a time at a given base/generated layer, and re-use that preallocated memory when we generate another layer. This is why inference-time memory does not explode. We run isoFLOP comparison with these configurations, because setting $\tau\geq0.5$ means that looped transformers would need $N\gg100$ loops, and looped transformers were not designed to do this many loops. 
The memory is relatively constant, because the floating layer occupies a fixed preallocated memory that is overwritten with weights.

From these results, we can see that ELM performs better standalone compared to other TTS methods. 
There is clear diminishing returns on exerting more test-time compute for baselines. ELM accumulates test-time compute very scalably from each new generated layer, yet can attain corresponding quality gains. But for TTS baselines, if we tried to add that much compute, it would not be able to get corresponding quality gains.
ELM is also very efficient in accumulating test-time compute with minimal jump in memory and wall clock time. 

\paragraph{ELM with model-wise revisioning.}
ELM works complementary with other TTS methods, not in replacement of it. We compare ELM without these TTS baselines, against ELM with these TTS baselines added on top, and show that ELM performs even better when working with other TTS baselines.
Table~\ref{tab:revision_bon} reports ELM (Qwen2.5-0.5B-Instruct backbone) accuracy with and without an additional model-wise revision loop or sampling best-of-n, swept over base-layer selections and number of generated layers per base layer.

As a result, the takeaway is not that we should use ELM alone, but that we should use ELM (that does structured computation) alongside other TTS methods (unstructured computation) for maximum benefit, scaling along both the quality and computational cost axes.

\begin{table}[ht]
\centering
\caption{ELM with/without revisioning and best-of-N, on GSM8K. 
ELM runs with {\scalebox{0.9}[1]{OPTIMALTOKENROUTING}}, except ELM+BoN which needs to run with {\scalebox{0.9}[1]{RANDOMTOKENSAMPLING}} to sample non-deterministically.
}
\label{tab:revision_bon}
\footnotesize
\setlength{\tabcolsep}{5pt}
\begin{tabular}{@{}llccc c@{}}
\toprule
Model & Base layers & $N$ & \begin{tabular}[b]{@{}c@{}}without Revision\\ / BoN\end{tabular} & \begin{tabular}[b]{@{}c@{}}with Revision\\ model\end{tabular} & \begin{tabular}[b]{@{}c@{}}with BoN$=$16\\ (\scalebox{0.9}[1]{RANDOMTOKENSAMPLING})\end{tabular} \\
\midrule
\multicolumn{3}{@{}l}{Qwen2.5-0.5B-Instruct} & 0.3907 & 0.4625 & 0.4112 \\
\midrule
ELM & {[}23{]} & 1 & 0.4833 & 0.5368 & 0.4856 \\
ELM &  & 2 & 0.5599 & 0.5739 & 0.5615 \\
ELM &  & 3 & 0.6070 & 0.6282 & 0.6032 \\
\midrule
ELM & {[}23, 22{]} & 1 & 0.6335 & 0.6672 & 0.6373 \\
ELM &  & 2 & 0.6555 & 0.6850 & 0.6525 \\
ELM &  & 3 & 0.6806 & 0.6976 & 0.6753 \\
\midrule
ELM & {[}23, 22, 21{]} & 1 & 0.6927 & 0.7210 & 0.6980 \\
ELM &  & 2 & 0.7109 & 0.7287 & 0.7132 \\
ELM &  & 3 & 0.7261 & 0.7406 & 0.7284 \\
\midrule
ELM & {[}23, 22, 21, 20{]} & 1 & 0.7360 & 0.7566 & 0.7322 \\
ELM &  & 2 & 0.7451 & 0.7935 & 0.7398 \\
ELM &  & 3 & 0.7610 & 0.8029 & 0.7587 \\
\midrule
\multicolumn{3}{@{}l}{Qwen2.5-1.5B-Instruct} & 0.6426 & 0.6914 & 0.6588 \\
\multicolumn{3}{@{}l}{Qwen2.5-3B-Instruct} & 0.7618 & 0.8067 & 0.7798 \\
\multicolumn{3}{@{}l}{Qwen2.5-7B-Instruct} & 0.8308 & 0.8514 & 0.8547 \\
\bottomrule
\end{tabular}
\end{table}

\section{Pretraining dataset}

\subsection{Reasoning traces}

Supervised Fine-Tuning (SFT) on reasoning traces is a standard approach to improving the reasoning capabilities of models, and is a backbone supporting many RL-based methods.
ELM training does not modify the base model in any way. Instead, it takes embeddings coming out from one layer, and transforming the embeddings before it enters another layer. 
ELM trains the w2w to adapt to the base model and its reasoning formats.
As such, we cannot modify the embeddings in such a way that is incompatible with the natural mode of reasoning for the base model. 
If we used incompatible reasoning traces, we would need to fine-tune the base model as well.
This is part of the reason that training on the base model's reasoning traces is more valuable than training on other reasoning traces (such as that of GSM8K).
There are 3 reasoning settings to consider:
1) original dataset reasoning trace,
2) no reasoning trace,
3) base model’s reasoning trace.

\noindent\textbf{SFT on original dataset's reasoning traces:}
Some datasets (e.g. GSM8K, TinyGSM) provide reasoning traces on how to solve math problems.
The baseline is to SFT on the dataset's reasoning traces. However, models are sensitive to which types of reasoning traces to train on.
For pre-training reasoning, it is sensible to spend a lot of compute on learning new or superior reasoning. 
For post-training reasoning, it may make more sense to train on reasoning traces that are more similar (in-distribution) to that of the base model.

\noindent\textbf{SFT on answer-only (No reasoning traces):}
We consider if training ELM even needs to generate reasoning traces, and if we can train to directly predict the answer value.
Training on (question:answer\_value) pairs (where answer\_value only contains the final answer, with no reasoning trace) is much faster since the training dataset is smaller and does not require generating long token lengths. Intuitively, we want to push from reasoning in token space to reasoning in latent space. 
While it is possible to train the model to predict the answer directly, in aggregate this performs worse than generating reasoning traces.
This suggests reasoning tokens still matter, and motivates us to explore SFT on reasoning trace, as the right reasoning tokens matter.

\noindent\textbf{SFT on model's reasoning traces:}
In each train step, we rollout (generate M sampled responses per question), evaluate to find the correct response, and train on that response as the ground-truth answer (instead of the original GSM8K answer). 
We validate the M responses (filter out the incorrect answers), and 
train on correct reasoning traces as the ground-truth output (discarding the original GSM8K output).
To remove incorrect chains, we use strict filters (e.g. formatting checks, length checks), even if the answer is correct.
This form of self-training is in-line with RL-based methods (e.g. DPO, GRPO). 

\noindent\textbf{--- SFT on model's reasoning traces (generate every N steps):}
This is a memory-efficient implementation, where we generate reasoning traces every N train steps.
Instead of generating the rollouts per train step (since evaluation uses memory), we can precompute the reasoning traces every N steps to form a dataset. 
With the re-computed dataset every N steps, we can SFT on the latest dataset every 1 step, and refresh the dataset every N steps.

\noindent\textbf{--- SFT on model's reasoning traces (static dataset):}
Rather than generating every N steps, we can reduce memory consumption even further by precomputing the reasoning traces dataset in advance.
Where N$\rightarrow\infty$, we use the rollout from the frozen model, and train on this. We find the performance drop to be quite minimal, while being the most memory-efficient.
A downside is
the number of training samples is smaller than generating reasoning traces every N=1 steps.
As the model trains, the reasoning traces may improve over time, and we can learn how to solve problems that the base model originally solved incorrectly. 
But now we are only training on samples that the base model already can solve correctly.
Furthermore, we do not enable the model to explore changes to its reasoning traces, so now the model will only lean towards producing its original traces, rather than more efficient or smarter alternatives.
After generating the dataset, we manually inspect parts of the dataset as well to make sure it is valid for training.
As we find this dataset to be a very efficient alternative, 
we open-source release this dataset mixture.

\begin{table}[!ht]
\centering
\caption{
Our pretraining dataset (N=138,607) has a total sequence length (including reasoning traces) of 986.
After filtering for sequences longer than 250 tokens, we train on the subset (N=4,163).
While most of our test sets have questions less than 250 tokens (e.g. GSM8K test set has a max sequence length of 209 tokens), we can still perform inference on longer sequences (e.g. in our revisioning experiments).
}
\label{tab:mixture}
\fontsize{7pt}{7pt}\selectfont
\resizebox{.6\textwidth}{!}{%
\begin{tabular}{clc}
\toprule
Train/Eval & Dataset            & Num of samples
\\
\hline
Train      & GSM8K \citep{cobbe2021trainingverifierssolvemath}              & 7,096                                    \\
Train      & OpenMathInstruct-2 \citep{toshniwal2024openmath2} & 118,403                                    \\
Train      & Orca-Math \citep{mitra2024orcamath}               & 12,034                                     \\
Train       & MathQA-numeric \citep{amini-etal-2019-mathqa}        & 726                                    \\
Train      & SVAMP \citep{patel-etal-2021-nlp}              & 348                                    \\
\hline
Eval       & GSM8K \citep{cobbe2021trainingverifierssolvemath}              & 1318                                    \\
Eval       & MathQA-numeric \citep{amini-etal-2019-mathqa}        & 1605                                    \\
Eval       & SVAMP \citep{patel-etal-2021-nlp}              & 1000                                    \\
Eval       & AIME25             & 30                                    \\
Eval       & AIME24             & 30                                    \\
Eval       & AMC23              & 40                                    \\
Eval       & Minerva \citep{10.5555/3600270.3600548}        & 272                                    \\
Eval       & OlympiadBench \citep{he-etal-2024-olympiadbench}      & 674                                    \\
Eval       & GPQA \citep{rein2024gpqa}               & 198                                   \\
\bottomrule
\end{tabular}%
}
\end{table}

\subsection{Token length limit}
For our static dataset, we have reasoning traces that exceed 250 tokens, so we filter for training sequences $<=$250 tokens.
Token length is mostly a measure of reasoning trace length, not input/question length.
Filtering for token length does not mean we are not training for "long-context problems", but means we are training on shorter reasoning traces.
GSM8K has total sequences of upto 700 tokens, and our dataset mixture has total sequences upto 990 tokens. However, training on sequences upto 250 tokens performs well on reasoning problems. 
For example, GSM8K questions are less than 209 tokens. On other evaluation datasets, the question token lengths are much longer (e.g. $>$900 length for AIME25), and training on $<=$250 tokens still works with longer questions.
The length of reasoning trace may be related to the complexity of the problem, but we still perform well in more complex subjects/domains (e.g. geometry, number theory, physics). 
The ELM reasoning traces tend to be shorter ($<$250 tokens, much less than the ground-truth answers), so we also gain some token-efficiency.
Thus, training with a token length limit also consumes less memory, both during train-time and test-time. 
The ELM model is still capable of generating longer reasoning traces as needed (longer than 250 tokens), i.e. training on less than 250 tokens does not limit us to 250 tokens at test-time.

\begin{table*}[!ht]
\centering
\caption{Architectural decision}
\label{tab:my-table}
\fontsize{7pt}{7pt}\selectfont
\resizebox{\textwidth}{!}{%
\begin{tabular}{lcccc}
\toprule
 & \multicolumn{1}{c}{ELM} & \multicolumn{1}{p{0.1\textwidth}}{+Routing-optimal router} & \multicolumn{1}{p{0.1\textwidth}}{+Compute-optimal router} & \multicolumn{1}{p{0.1\textwidth}}{+Revisioning} \\
 \hline
\textit{w2w model} \\
Floating layer & \checkmark & \checkmark & \checkmark & \checkmark \\
Freeze base model & \checkmark & \checkmark & \checkmark & \checkmark \\
Transformer-based w2w module & \checkmark & \checkmark & \checkmark & \checkmark \\
Recurrent weights & \checkmark & \checkmark & \checkmark & \checkmark \\
Chunking & \checkmark & \checkmark & \checkmark & \checkmark \\
\hline
\textit{Encoding positionality} \\
Process embeddings independently (with attention) & \checkmark & \checkmark & \checkmark & \checkmark \\
\hline
\textit{Weights tying} \\
1 shared w2w for all base layer modules & \checkmark & \checkmark & \checkmark & \checkmark \\
Shared input/output head & \checkmark & \checkmark & \checkmark & \checkmark  \\
\hline
\textit{Train-time Token-Layer Assignment} \\
{\scalebox{0.9}[1]{RANDOMTOKENSAMPLING}} & \checkmark &  &  &  \\
{\scalebox{0.9}[1]{OPTIMALTOKENROUTING}} &  & \checkmark & \checkmark & \checkmark \\
\hline
\textit{Order of computation} \\
{\scalebox{0.9}[1]{JUST-IN-TIME}} & \checkmark & \checkmark & \checkmark & \checkmark \\
Base layer skipping &  &  &  & \checkmark \\
Randomized-order of base layers & \checkmark & \checkmark & \checkmark & \checkmark \\
\hline
Token budget & \checkmark & \checkmark & \checkmark & \checkmark \\
Layerwise partial gradient & \checkmark & \checkmark & \checkmark & \checkmark \\
\hline
\textit{Router training} \\
Staged/Separate training &  &  & \checkmark & \\
Joint training &  & \checkmark &  & \checkmark \\
Router loss (masking threshold $\tau<$1.0) &  &  & \checkmark & \\
Router loss (masking threshold $\tau$=1.0) + next-token prediction loss &  & \checkmark &  & \checkmark \\
Mixing router logits with LLM activations &  & \checkmark & \checkmark & \checkmark \\
Masking threshold loss for router &  & \checkmark & \checkmark & \checkmark \\
Random router initialization &  &  & \checkmark & \\
Routing-optimal router initialization &  & \checkmark &  & \checkmark \\
Masking by router &  & \checkmark & \checkmark & \checkmark \\
Masking by token budget & \checkmark & \checkmark & \checkmark & \checkmark \\
Mask out hidden states before passing through layer &  &  & \checkmark & \\
Mask out hidden states after passing through layer &  & \checkmark &  & \checkmark \\
SFT on Pre-training mixture (reasoning trace, token limit) & \checkmark & \checkmark & \checkmark & \checkmark \\
\bottomrule
\end{tabular}%
}
\end{table*}

\section{Floating layer design decision}

\paragraph{Floating layer design.}
Qwen-2.5 0.5B has 24 fixed-point layers, and our method introduces 1 floating-layer. 
This floating layer can self-expand to add as many layers as required. 
Weights generation is a module embedded inside the floating layer. 
Instead of tampering with the weights for every base layer in the model, we instead have a floating layer that shifts its position throughout the model.

\begin{figure}[ht]
\centering
\includegraphics[width=\linewidth]{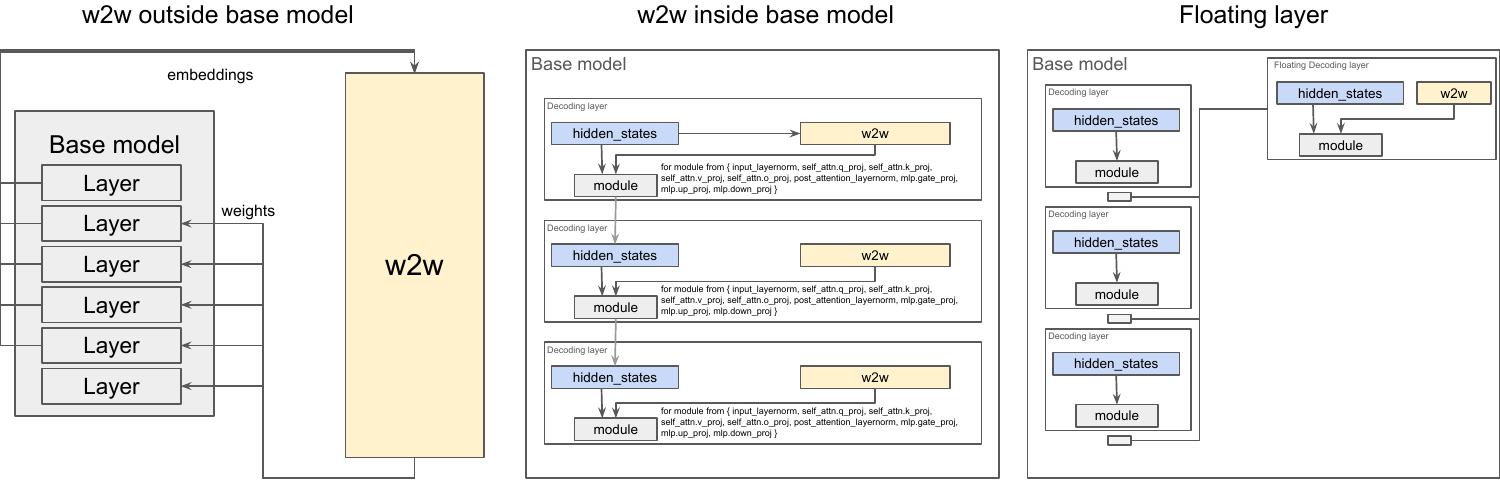}
\caption{Floating layer}
\end{figure}

It is common practice to usually train a separate auxiliary model to support the main model. 
In prior weights generation implementations (e.g. hypernetworks), it is common for the weights generation module to be a separate external module that generates weights and in-place loads weights into the base model. In our setting, we diverge from this intuition.
Consolidating model architectures into 1 unit (as opposed to multiple separate units) is a common paradigm as well. For example, while separate verifier models are feasible, we can use the same model (with a different prompt) to act as the verifier. 

Placing our w2w module (a transformer model) inside a Qwen (transformer) layer also results in a nested layer design. For the w2w module implemented as an MLP, the w2w module is similarly-sized with the base layer MLP. 
As we scale up to using a transformer-based w2w module, there are many more modules that compose the w2w module (layernorms, self-attn, mlp). 
Although this adds more parameters and increases the complexity of the floating layer, adding these additional modules is necessary (e.g. self-attn in w2w is needed to encode the positionality of the different token positions).
In this nested design, other w2w architectures are possible (e.g. diffusion model, graph neural network) beyond MLP and transformers.

Empirically, there are clues that support intermediate self-expansion.
We tested expanding in-between base model layers against
expanding at the end of the base model only, 
and found that generating layers in-between helps significantly.
This is reflected in Table \ref{tab:datasets}, where we can compare generating 3 layers at the end of base layer [23] against generating 1 layer for base layers [23, 22, 21].
This motivates why we explore intermediate self-expansion, specifically through the use of a floating layer at any position in the base model.
Moreover, we also tested replacing a base layer against adding an addition layer on top of the base layer.
While it is possible to replace the base layer entirely (e.g. in our ELM+revisioning experiments),
there is value from piecewise computation (e.g. using base layers as intermediate anchor points, avoiding the w2w from memorizing base layer weights, etc).

\begin{figure}[ht]
\centering
\begin{subfigure}[c]{0.4\textwidth}
\centering
\includegraphics[width=\linewidth]{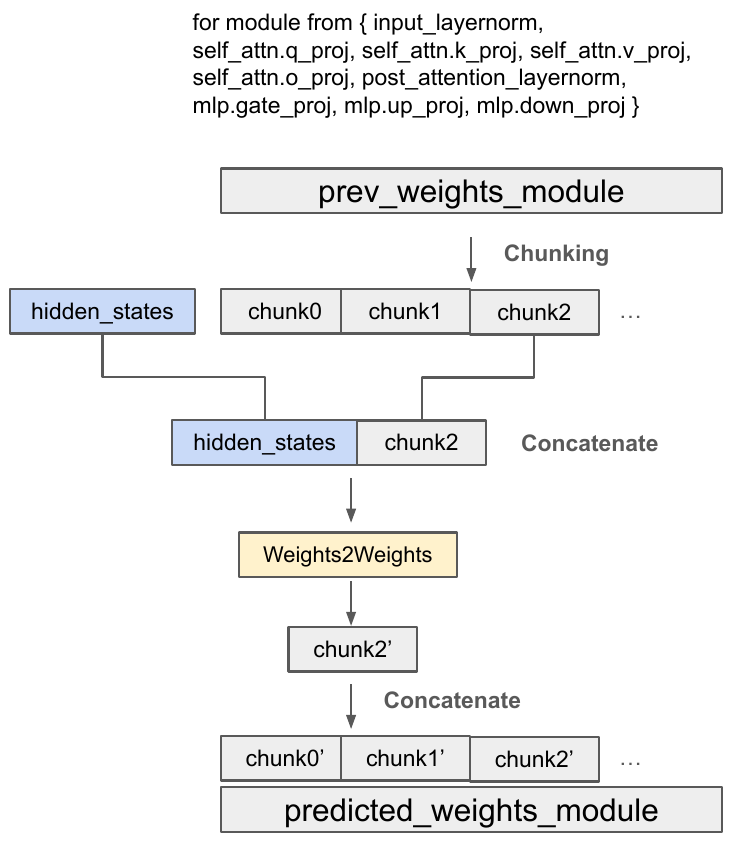}
\caption{Weights-to-Weights: we pass in previous layer weights (with hidden states as context) into the w2w module to return the updated layer weights to load. We chunk the weights input/output.}
\label{fig:w2wchunking}
\end{subfigure}%
\hfill
\begin{subfigure}[c]{0.4\textwidth}
\centering
\includegraphics[width=\linewidth]{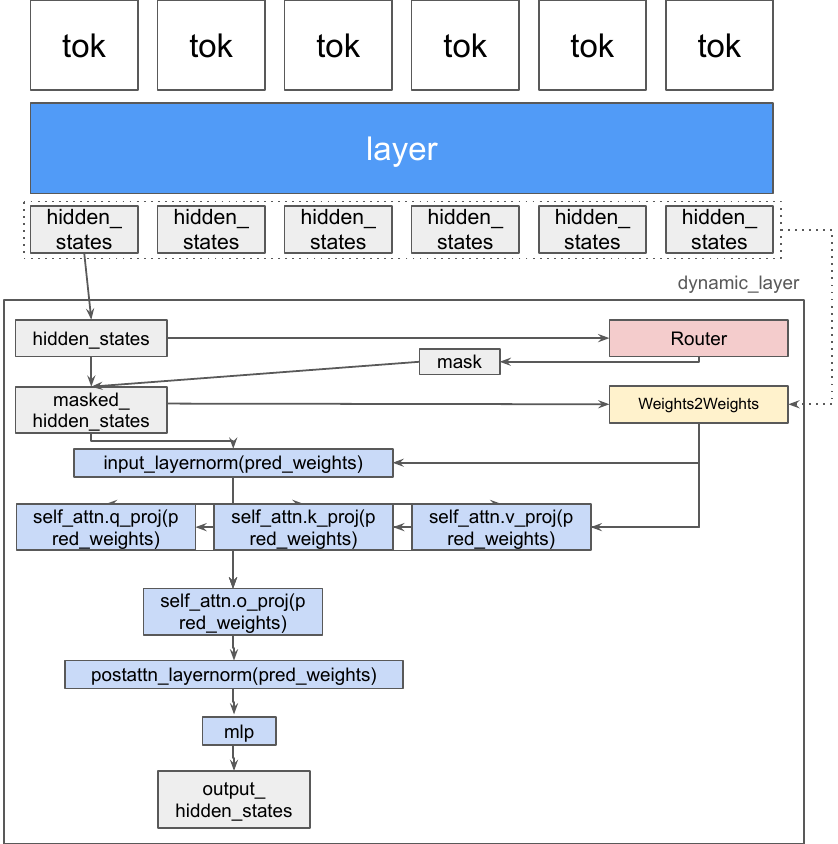}
\caption{Token positionality used in weights generation.}
\label{fig:positionality}
\end{subfigure}
\end{figure}

\paragraph{Floating LoRA module.}
While base layer parameters are on the order of 1-10M parameters, LoRA parameters can be on the order of 100,000 parameters.
As such, it may be even more parameter-efficient to generate LoRA module parameters, where w2w generates LoRA weights instead of a full layer's weights.

Following the intuition for the floating layer, 
the w2w module should not be separate and external from the model class.
The w2w module should not be placed inside any base layer, but should be initialized inside the LoRA module.
Though we can initialize 24 LoRA adapters (with w2w modules) for each of 24 Qwen base layers, we can also use 1 shared floating LoRA adapter that can operate with any base layer.

\begin{table*}[!t]
\centering
\caption{
We iteratively increase the test-time parameters, by first increasing the number of generated layers, and then the number of base layers to generate layers upon.
For example, 
the lowest budget (last N layers, layergen=L),
then increasing budget (last N layers, layergen=L+1),
then increasing budget (last N+1 layers, layergen=L),
and so on.
This is based on our finding that the number of base layers has a stronger effect on TTS than number of generated layers per base layer.
}
\fontsize{8pt}{8pt}\selectfont
\label{tab:datasets}
\resizebox{\textwidth}{!}{%
\begin{tabular}{llccc|ccc|c|c|c|c}
\toprule
Model & Base Layers & \multicolumn{1}{p{0.1\textwidth}}{Num of generated layers} & \multicolumn{1}{p{0.08\textwidth}}{Num of base layers} & \multicolumn{1}{p{0.1\textwidth}}{Test-time params} & \multicolumn{1}{p{0.10\textwidth}}{GSM8K (ALL-N, N=1318)} & \multicolumn{1}{p{0.14\textwidth}}{GSM8K (OPTIMALTOKENROUTING)} & \multicolumn{1}{p{0.15\textwidth}}{GSM8K (RANDOMTOKENSAMPLING (BoN=16))} & \multicolumn{1}{p{0.03\textwidth}}{AMC23 (N=40)} & \multicolumn{1}{p{0.03\textwidth}}{AIME25 (N=30)} & \multicolumn{1}{p{0.03\textwidth}}{AIME24 (N=30)} & \multicolumn{1}{p{0.03\textwidth}}{SVAMP (N=1000)} \\
\hline
\multicolumn{4}{l}{Qwen2.5-0.5B-Instruct} & 0.5 & \multicolumn{3}{c}{0.3907435508} & 0.05 & 0 & 0 & 0.526 \\
\hline
ELM & {[}23{]} & 1 & 1 & 0.52 & 0.4840667678 & 0.483308 & 0.4855842185 & 0.1 & 0 & 0 & 0.632 \\
ELM &  & 2 & 1 & 0.54 & 0.5470409712 & 0.559939 & 0.5614567527 & 0.1 & 0 & 0 & 0.692 \\
ELM &  & 3 & 1 & 0.56 & 0.5606980273 & 0.60698 & 0.6031866464 & 0.15 & 0 & 0 & 0.72 \\
\hline
ELM & {[}23, 22{]} & 1 & 2 & 0.54 & 0.5769522365 & 0.633536 & 0.6373292868 & 0.15 & 0 & 0 & 0.748 \\
ELM &  & 2 & 2 & 0.58 & 0.6231993935 & 0.655539 & 0.6525037936 & 0.2 & 0 & 0 & 0.755 \\
ELM &  & 3 & 2 & 0.62 & 0.6335356601 & 0.680577 & 0.6752655539 & 0.225 & 0 & 0 & 0.762 \\
\hline
ELM & {[}23, 22, 21{]} & 1 & 3 & 0.56 & 0.6391205459 & 0.692716 & 0.6980273141 & 0.25 & 0 & 0 & 0.775 \\
ELM &  & 2 & 3 & 0.62 & 0.6679302502 & 0.710926 & 0.7132018209 & 0.25 & 0 & 0 & 0.783 \\
ELM &  & 3 & 3 & 0.68 & 0.6767830046 & 0.7261 & 0.7283763278 & 0.25 & 0 & 0 & 0.79 \\
\hline
ELM & \multirow{3}{0.2\textwidth}{{[}23, 22, 21, 20{]}} & 1 & 4 & 0.58 & 0.6830932525 & 0.735964 & 0.7321699545 & 0.25 & 0 & 0 & 0.797 \\
ELM &  & 2 & 4 & 0.66 & 0.699772555 & 0.745068 & 0.7397572079 & 0.3 & 0 & 0 & 0.803 \\
ELM &  & 3 & 4 & 0.74 & 0.7101669196 & 0.761002 & 0.7587253414 & 0.325 & 0 & 0 & 0.812 \\
\hline
ELM & \multirow{3}{0.2\textwidth}{{[}23, 22, 21, 20, 19{]}} & 1 & 5 & 0.6 & 0.7149355572 & 0.764795 & 0.7663125948 & 0.325 & 0 & 0.033333 & 0.822 \\
ELM &  & 2 & 5 & 0.7 & 0.7316148597 & 0.772382 & 0.7738998483 & 0.325 & 0 & 0.033333 & 0.83 \\
ELM &  & 3 & 5 & 0.8 & 0.7329286798 & 0.781487 & 0.7852807284 & 0.35 & 0 & 0.033333 & 0.832 \\
\hline
ELM & \multirow{3}{0.2\textwidth}{{[}23, 22, 21, 20, 19, 18{]}} & 1 & 6 & 0.62 & 0.7412746586 & 0.789833 & 0.7852807284 & 0.375 & 0 & 0.033333 & 0.84 \\
ELM &  & 2 & 6 & 0.74 & 0.7427921093 & 0.793627 & 0.7966616085 & 0.45 & 0 & 0.033333 & 0.846 \\
ELM &  & 3 & 6 & 0.86 & 0.7473444613 & 0.801214 & 0.8042488619 & 0.45 & 0 & 0.033333 & 0.851 \\
\hline
ELM & \multirow{3}{0.2\textwidth}{{[}23, 22, 21, 20, 19, 18, 17{]}} & 1 & 7 & 0.64 & 0.7587253414 & 0.805766 & 0.8004552352 & 0.45 & 0 & 0.033333 & 0.858 \\
ELM &  & 2 & 7 & 0.78 & 0.7625189681 & 0.810319 & 0.8042488619 & 0.45 & 0 & 0.033333 & 0.862 \\
ELM &  & 3 & 7 & 0.92 & 0.7678300455 & 0.814871 & 0.8194233687 & 0.45 & 0 & 0.033333 & 0.865 \\
\hline
ELM & \multirow{3}{0.2\textwidth}{{[}23, 22, 21, 20, 19, 18, 17, 16{]}} & 1 & 8 & 0.66 & 0.7716236722 & 0.817147 & 0.8232169954 & 0.475 & 0 & 0.033333 & 0.87 \\
ELM &  & 2 & 8 & 0.82 & 0.7738998483 & 0.822458 & 0.8254931715 & 0.475 & 0 & 0.033333 & 0.872 \\
ELM &  & 3 & 8 & 0.98 & 0.7761760243 & 0.823976 & 0.8270106222 & 0.475 & 0 & 0.033333 & 0.876 \\
\hline
ELM & \multirow{3}{0.2\textwidth}{{[}23, 22, 21, 20, 19, 18, 17, 16, 15{]}} & 1 & 9 & 0.68 & 0.7852807284 & 0.830046 & 0.8308042489 & 0.475 & 0 & 0.033333 & 0.88 \\
ELM &  & 2 & 9 & 0.86 & 0.7860394537 & 0.830804 & 0.8323216995 & 0.475 & 0 & 0.033333 & 0.884 \\
ELM &  & 3 & 9 & 1.04 & 0.7890743551 & 0.832322 & 0.8345978756 & 0.5 & 0 & 0.033333 & 0.89 \\
\hline
ELM & \multirow{3}{0.2\textwidth}{{[}23, 22, 21, 20, 19, 18, 17, 16, 15, 14{]}} & 1 & 10 & 0.7 & 0.7921092564 & 0.837633 & 0.8353566009 & 0.5 & 0 & 0.033333 & 0.895 \\
ELM &  & 2 & 10 & 0.9 & 0.7951441578 & 0.8383917253 & 0.8368740516 & 0.5 & 0 & 0.033333 & 0.896 \\
ELM &  & 3 & 10 & 1.1 & 0.7974203338 & 0.8391504507 & 0.8391502276 & 0.5 & 0 & 0.033333 & 0.897 \\
\hline
ELM & \multirow{3}{0.2\textwidth}{{[}23, 22, 21, 20, 19, 18, 17, 16, 15, 14, 13{]}} & 1 & 11 & 0.72 & 0.7996965099 & 0.842185 & 0.842185129 & 0.5 & 0 & 0.033333 & 0.902 \\
ELM &  & 2 & 11 & 0.94 & 0.8027314112 & 0.8429437253 & 0.8452200303 & 0.5 & 0.0333335 & 0.033333 & 0.904 \\
ELM &  & 3 & 11 & 1.16 & 0.8057663126 & 0.8437024507 & 0.846737481 & 0.5 & 0.0333335 & 0.033333 & 0.905 \\
\hline
ELM & \multirow{3}{0.2\textwidth}{{[}23, 22, 21, 20, 19, 18, 17, 16, 15, 14, 13, 12{]}} & 1 & 12 & 0.74 & 0.8080424886 & 0.84522 & 0.8482549317 & 0.5 & 0.066667 & 0.033333 & 0.907 \\
ELM &  & 2 & 12 & 0.98 & 0.81107739 & 0.8459787253 & 0.8497723824 & 0.5 & 0.066667 & 0.033333 & 0.909 \\
ELM &  & 3 & 12 & 1.22 & 0.8125948407 & 0.8467374507 & 0.8520485584 & 0.5 & 0.066667 & 0.033333 & 0.911 \\
\hline
ELM & \multirow{3}{0.2\textwidth}{{[}23, 22, 21, 20, 19, 18, 17, 16, 15, 14, 13, 12, 11{]}} & 1 & 13 & 0.76 & 0.8148710167 & 0.848255 & 0.8543247344 & 0.5 & 0.066667 & 0.033333 & 0.917 \\
ELM &  & 2 & 13 & 1.02 & 0.8163884674 & 0.848255 & 0.8558421851 & 0.5 & 0.066667 & 0.033333 & 0.918 \\
ELM &  & 3 & 13 & 1.28 & 0.8186646434 & 0.849014 & 0.8588770865 & 0.5 & 0.066667 & 0.033333 & 0.919 \\
\hline
ELM & \multirow{3}{0.2\textwidth}{{[}23, 22, 21, 20, 19, 18, 17, 16, 15, 14, 13, 12, 11, 10{]}} & 1 & 14 & 0.78 & 0.8216995448 & 0.849014 & 0.8619119879 & 0.5 & 0.066667 & 0.033333 & 0.921 \\
ELM &  & 2 & 14 & 1.06 & 0.8239757208 & 0.849014 & 0.8657056146 & 0.5 & 0.066667 & 0.033333 & 0.922 \\
ELM &  & 3 & 14 & 1.34 & 0.8239757208 & 0.850531 & 0.8687405159 & 0.5 & 0.066667 & 0.033333 & 0.922 \\
\hline
ELM & \multirow{3}{0.2\textwidth}{{[}23, 22, 21, 20, 19, 18, 17, 16, 15, 14, 13, 12, 11, 10, 9{]}} & 1 & 15 & 0.8 & 0.8247344461 & 0.850531 & 0.871016692 & 0.5 & 0.066667 & 0.033333 & 0.924 \\
ELM &  & 2 & 15 & 1.1 & 0.8254931715 & 0.8512897253 & 0.8725341426 & 0.5 & 0.066667 & 0.033333 & 0.924 \\
ELM &  & 3 & 15 & 1.4 & 0.8262518968 & 0.8520484507 & 0.8740515933 & 0.5 & 0.066667 & 0.033333 & 0.924 \\
\hline
ELM & \multirow{3}{0.2\textwidth}{{[}23, 22, 21, 20, 19, 18, 17, 16, 15, 14, 13, 12, 11, 10, 9, 8{]}} & 1 & 16 & 0.82 & 0.8270106222 & 0.852807 & 0.8763277693 & 0.5 & 0.066667 & 0.033333 & 0.924 \\
ELM &  & 2 & 16 & 1.14 & 0.8277693475 & 0.852807 & 0.87784522 & 0.5 & 0.066667 & 0.033333 & 0.924 \\
ELM &  & 3 & 16 & 1.46 & 0.8285280728 & 0.852807 & 0.8801213961 & 0.5 & 0.066667 & 0.033333 & 0.925 \\
\hline
ELM & \multirow{3}{0.2\textwidth}{{[}23, 22, 21, 20, 19, 18, 17, 16, 15, 14, 13, 12, 11, 10, 9, 8, 7{]}} & 1 & 17 & 0.84 & 0.8292867982 & 0.852807 & 0.8823975721 & 0.5 & 0.066667 & 0.033333 & 0.927 \\
ELM &  & 2 & 17 & 1.18 & 0.8300455235 & 0.8535657253 & 0.8831562974 & 0.5 & 0.066667 & 0.033333 & 0.927 \\
ELM &  & 3 & 17 & 1.52 & 0.8308042489 & 0.8543244507 & 0.8861911988 & 0.5 & 0.066667 & 0.033333 & 0.927 \\
\hline
ELM & \multirow{3}{0.2\textwidth}{{[}23, 22, 21, 20, 19, 18, 17, 16, 15, 14, 13, 12, 11, 10, 9, 8, 7, 6{]}} & 1 & 18 & 0.86 & 0.8315629742 & 0.854325 & 0.8877086495 & 0.5 & 0.066667 & 0.033333 & 0.928 \\
ELM &  & 2 & 18 & 1.22 & 0.8323216995 & 0.854325 & 0.8892261002 & 0.5 & 0.066667 & 0.033333 & 0.928 \\
ELM &  & 3 & 18 & 1.58 & 0.8330804249 & 0.854325 & 0.8899848255 & 0.5 & 0.066667 & 0.033333 & 0.928 \\
\hline
ELM & \multirow{3}{0.2\textwidth}{{[}23, 22, 21, 20, 19, 18, 17, 16, 15, 14, 13, 12, 11, 10, 9, 8, 7, 6, 5{]}} & 1 & 19 & 0.88 & 0.8338391502 & 0.854325 & 0.8915022762 & 0.5 & 0.066667 & 0.033333 & 0.928 \\
ELM &  & 2 & 19 & 1.26 & 0.8345978756 & 0.854325 & 0.8922610015 & 0.5 & 0.066667 & 0.033333 & 0.928 \\
ELM &  & 3 & 19 & 1.64 & 0.8353566009 & 0.854325 & 0.8930197269 & 0.5 & 0.066667 & 0.033333 & 0.928 \\
\hline
ELM & \multirow{3}{0.2\textwidth}{{[}23, 22, 21, 20, 19, 18, 17, 16, 15, 14, 13, 12, 11, 10, 9, 8, 7, 6, 5, 4{]}} & 1 & 20 & 0.9 & 0.8361153263 & 0.854325 & 0.8945371775 & 0.525 & 0.066667 & 0.033333 & 0.929 \\
ELM &  & 2 & 20 & 1.3 & 0.8368740516 & 0.854325 & 0.8952959029 & 0.525 & 0.066667 & 0.033333 & 0.929 \\
ELM &  & 3 & 20 & 1.7 & 0.8376327769 & 0.855842 & 0.8960546282 & 0.525 & 0.066667 & 0.033333 & 0.929 \\
\hline
ELM & \multirow{3}{0.2\textwidth}{{[}23, 22, 21, 20, 19, 18, 17, 16, 15, 14, 13, 12, 11, 10, 9, 8, 7, 6, 5, 4, 3{]}} & 1 & 21 & 0.92 & 0.8383915023 & 0.855842 & 0.8968133536 & 0.525 & 0.066667 & 0.033333 & 0.929 \\
ELM &  & 2 & 21 & 1.34 & 0.8391502276 & 0.855842 & 0.8983308042 & 0.525 & 0.066667 & 0.033333 & 0.929 \\
ELM &  & 3 & 21 & 1.76 & 0.839908953 & 0.8566007253 & 0.8990895296 & 0.525 & 0.066667 & 0.033333 & 0.929 \\
\hline
ELM & \multirow{3}{0.2\textwidth}{{[}23, 22, 21, 20, 19, 18, 17, 16, 15, 14, 13, 12, 11, 10, 9, 8, 7, 6, 5, 4, 3, 2{]}} & 1 & 22 & 0.94 & 0.8406676783 & 0.856601 & 0.9006069803 & 0.525 & 0.066667 & 0.033333 & 0.929 \\
ELM &  & 2 & 22 & 1.38 & 0.8414264036 & 0.8573597253 & 0.9013657056 & 0.525 & 0.066667 & 0.033333 & 0.929 \\
ELM &  & 3 & 22 & 1.82 & 0.842185129 & 0.8581184507 & 0.9028831563 & 0.525 & 0.066667 & 0.033333 & 0.929 \\
\hline
ELM & \multirow{3}{0.21\textwidth}{{[}23, 22, 21, 20, 19, 18, 17, 16, 15, 14, 13, 12, 11, 10, 9, 8, 7, 6, 5, 4, 3, 2, 1{]}} & 1 & 23 & 0.96 & 0.8429438543 & 0.858877 & 0.904400607 & 0.525 & 0.066667 & 0.033333 & 0.93 \\
ELM &  & 2 & 23 & 1.42 & 0.8437025797 & 0.8596357253 & 0.9051593323 & 0.525 & 0.066667 & 0.033333 & 0.93 \\
ELM &  & 3 & 23 & 1.88 & 0.844461305 & 0.8603944507 & 0.9059180577 & 0.525 & 0.066667 & 0.033333 & 0.93 \\
\hline
ELM & \multirow{3}{0.21\textwidth}{{[}23, 22, 21, 20, 19, 18, 17, 16, 15, 14, 13, 12, 11, 10, 9, 8, 7, 6, 5, 4, 3, 2, 1, 0{]}} & 1 & 24 & 0.98 & 0.8452200303 & 0.860395 & 0.906676783 & 0.525 & 0.066667 & 0.033333 & 0.93 \\
ELM &  & 2 & 24 & 1.46 & 0.8459787557 & 0.8611537253 & 0.9074355083 & 0.525 & 0.066667 & 0.033333 & 0.93 \\
ELM &  & 3 & 24 & 1.94 & 0.846737481 & 0.8619124507 & 0.908952959 & 0.525 & 0.066667 & 0.033333 & 0.93 \\
\hline
\multicolumn{4}{l}{Qwen2.5-1.5B-Instruct} & 1.5 & \multicolumn{3}{c}{0.6426403642} & 0.15 & 0 & 0 & 0.757 \\
\multicolumn{4}{l}{Qwen2.5-3B-Instruct} & 3 & \multicolumn{3}{c}{0.7617602428} & 0.3 & 0 & 0 & 0.859 \\
\multicolumn{4}{l}{Qwen2.5-7B-Instruct} & 7 & \multicolumn{3}{c}{0.8308042489} & 0.4 & 0.03333333333 & 0.1 & 0.886 \\
\bottomrule
\end{tabular}%
}
\end{table*}

\paragraph{Modular, retrofittable, plug-and-play design.}
Most recurrent architectures need to be pre-trained from random initialization to develop latent reasoning capabilities. ELM provides a workaround to retrofit this capability without pre-training.
Moreover, this modular component is reminiscent of PEFT modules (e.g. LoRA) that can be easily inserted into large models.
The ELM architectural change is localized to a single floating layer (with a router and w2w module nested inside).
This floating layer can be used with other base models, as long as they share the same embedding size.
\newpage

\begin{table*}[!ht]
\centering
\caption{
Both routers are using {\scalebox{0.9}[1]{OPTIMALTOKENROUTING}}.
We colour-code the configurations with the same number of test-time parameters generated ({\color{green}0.52B}, {\color{orange}0.54B}, {\color{blue}0.56B}, {\color{red}0.58B}).
}
\label{tab:maskthreshold}
\fontsize{8pt}{8pt}\selectfont
\resizebox{\textwidth}{!}{%
\begin{tabular}{lccc|c|c|cc|cc|cc}
\toprule
Base Layers & \multicolumn{1}{p{0.07\textwidth}}{Num of generated layers} & \multicolumn{1}{p{0.05\textwidth}}{Num of base layers} & \multicolumn{1}{p{0.06\textwidth}}{Test-time params} & \multicolumn{1}{p{0.07\textwidth}}{GSM8K ({\scalebox{0.9}[1]{ALL-N}})} & \multicolumn{1}{p{0.06\textwidth}}{GSM8K (Routing-optimal router)} & \multicolumn{6}{c}{GSM8K (Compute-optimal router, N=1318)} \\
 & \multicolumn{1}{l}{} & \multicolumn{1}{l}{} & \multicolumn{1}{l}{} & \multicolumn{1}{l}{} & \multicolumn{1}{l}{} & \multicolumn{1}{p{0.06\textwidth}}{Test-time params} & \multicolumn{1}{p{0.07\textwidth}}{Masking Threshold $\tau$=0.3} & \multicolumn{1}{p{0.06\textwidth}}{Test-time params} & \multicolumn{1}{p{0.07\textwidth}}{Masking Threshold $\tau$=0.5} & \multicolumn{1}{p{0.06\textwidth}}{Test-time params} & \multicolumn{1}{p{0.07\textwidth}}{Masking Threshold $\tau$=0.7} \\
 \hline
{[}23{]} & 1 & 1 & \cellcolor{green!20} 0.52 &  \cellcolor{green!20} 0.4840667678 & 0.483308 & 0.506 & 0.4540546282 & 0.51 & 0.4637359636 & 0.514 & 0.4782579666 \\
 & 2 & 1 & \cellcolor{yellow!20} 0.54 &  \cellcolor{yellow!20} 0.5470409712 & 0.559939 & 0.512 & 0.513124431 & \cellcolor{green!20} 0.52 &  \cellcolor{green!20} 0.5240652504 & 0.528 & 0.5404764795 \\
 & 3 & 1 & \cellcolor{blue!20} 0.56 &  \cellcolor{blue!20} 0.5606980273 & 0.60698 & 0.518 & 0.5259347496 & 0.53 & 0.5371487102 & 0.542 & 0.553969651 \\
 \hline
{[}23, 22{]} & 1 & 2 & \cellcolor{yellow!20} 0.54 &  \cellcolor{yellow!20} 0.5769522365 & 0.633536 & 0.512 & 0.5411811979 & \cellcolor{green!20} 0.52 &  \cellcolor{green!20} 0.5527202426 & 0.528 & 0.5700288097 \\
 & 2 & 2 & \cellcolor{pink!40} 0.58 &  \cellcolor{pink!40} 0.6231993935 & 0.655539 & 0.524 & 0.5845610311 & \cellcolor{yellow!20} 0.54 &  \cellcolor{yellow!20} 0.597025019 & 0.556 & 0.6157210008 \\
 & 3 & 2 & 0.62 & 0.6335356601 & 0.680577 & 0.536 & 0.5942564492 & \cellcolor{blue!20} 0.56 &  \cellcolor{blue!20} 0.6069271624 & 0.584 & 0.6259332322 \\
 \hline
{[}23, 22, 21{]} & 1 & 3 & \cellcolor{blue!20} 0.56 &  \cellcolor{blue!20} 0.6391205459 & 0.692716 & 0.518 & 0.599495072 & 0.53 & 0.6122774829 & 0.542 & 0.6314510993 \\
 & 2 & 3 & 0.62 & 0.6679302502 & 0.710926 & 0.536 & 0.6265185747 & \cellcolor{blue!20} 0.56 &  \cellcolor{blue!20} 0.6398771797 & 0.584 & 0.6599150872 \\
 & 3 & 3 & 0.68 & 0.6767830046 & 0.7261 & 0.554 & 0.6348224583 & 0.59 & 0.6483581184 & 0.626 & 0.6686616085 \\
 \hline
{[}23, 22, 21, 20{]} & 1 & 4 & \cellcolor{pink!40} 0.58 &  \cellcolor{pink!40} 0.6830932525 & 0.735964 & 0.524 & 0.6407414708 & \cellcolor{yellow!20} 0.54 &  \cellcolor{yellow!20} 0.6544033359 & 0.556 & 0.6748961334 \\
 & 2 & 4 & 0.66 & 0.699772555 & 0.745068 & 0.548 & 0.6563866566 & \cellcolor{pink!40} 0.58 &  \cellcolor{pink!40} 0.6703821077 & 0.612 & 0.6913752843 \\
 & 3 & 4 & 0.74 & 0.7101669196 & 0.761002 & 0.572 & 0.6661365706 & 0.62 & 0.680339909 & 0.668 & 0.7016449165 \\
 \hline
{[}23, 22, 21, 20, 19{]} & 1 & 5 & 0.6 & 0.7149355572 & 0.764795 & 0.53 & 0.6706095527 & 0.55 & 0.6849082638 & 0.57 & 0.7063563306 \\
 & 2 & 5 & 0.7 & 0.7316148597 & 0.772382 & \cellcolor{blue!20} 0.56 &  \cellcolor{blue!20} 0.6862547384 & 0.6 & 0.7008870356 & 0.64 & 0.7228354814 \\
 & 3 & 5 & 0.8 & 0.7329286798 & 0.781487 & 0.59 & 0.6874871017 & 0.65 & 0.7021456753 & 0.71 & 0.7241335357 \\
 \hline
\multirow{3}{0.2\textwidth}{{[}23, 22, 21, 20, 19, 18{]}} & 1 & 6 & 0.62 & 0.7412746586 & 0.789833 & 0.536 & 0.6953156297 & \cellcolor{blue!20} 0.56 &  \cellcolor{blue!20} 0.7101411229 & 0.584 & 0.7323793627 \\
 & 2 & 6 & 0.74 & 0.7427921093 & 0.793627 & 0.572 & 0.6967389985 & 0.62 & 0.7115948407 & 0.668 & 0.7338786039 \\
 & 3 & 6 & 0.86 & 0.7473444613 & 0.801214 & 0.608 & 0.7010091047 & 0.68 & 0.7159559939 & 0.752 & 0.7383763278 \\
 \hline
\multirow{3}{0.2\textwidth}{{[}23, 22, 21, 20, 19, 18, 17{]}} & 1 & 7 & 0.64 & 0.7587253414 & 0.805766 & 0.542 & 0.7116843703 & 0.57 & 0.7268588771 & 0.598 & 0.7496206373 \\
 & 2 & 7 & 0.78 & 0.7625189681 & 0.810319 & 0.584 & 0.7152427921 & 0.64 & 0.7304931715 & 0.696 & 0.7533687405 \\
 & 3 & 7 & 0.92 & 0.7678300455 & 0.814871 & 0.626 & 0.7202245827 & 0.71 & 0.7355811836 & 0.794 & 0.758616085 \\
 \hline
\multirow{3}{0.2\textwidth}{{[}23, 22, 21, 20, 19, 18, 17, 16{]}} & 1 & 8 & 0.66 & 0.7716236722 & 0.817147 & 0.548 & 0.7237830046 & \cellcolor{pink!40} 0.58 &  \cellcolor{pink!40} 0.739215478 & 0.612 & 0.7623641882 \\
 & 2 & 8 & 0.82 & 0.7738998483 & 0.822458 & 0.596 & 0.7259180577 & 0.66 & 0.7413960546 & 0.724 & 0.7646130501 \\
 & 3 & 8 & 0.98 & 0.7761760243 & 0.823976 & 0.644 & 0.7280531108 & 0.74 & 0.7435766313 & 0.836 & 0.766861912 \\
 \hline
\multirow{3}{0.2\textwidth}{{[}23, 22, 21, 20, 19, 18, 17, 16, 15{]}} & 1 & 9 & 0.68 & 0.7852807284 & 0.830046 & 0.554 & 0.7365933232 & 0.59 & 0.7522989378 & 0.626 & 0.7758573596 \\
 & 2 & 9 & 0.86 & 0.7860394537 & 0.830804 & 0.608 & 0.7373050076 & 0.68 & 0.7530257967 & 0.752 & 0.7766069803 \\
 & 3 & 9 & 1.04 & 0.7890743551 & 0.832322 & 0.662 & 0.7401517451 & 0.77 & 0.7559332322 & 0.878 & 0.7796054628 \\
 \hline
\multirow{3}{0.2\textwidth}{{[}23, 22, 21, 20, 19, 18, 17, 16, 15, 14{]}} & 1 & 10 & 0.7 & 0.7921092564 & 0.837633 & \cellcolor{blue!20} 0.56 &  \cellcolor{blue!20} 0.7429984825 & 0.6 & 0.7588406677 & 0.64 & 0.7826039454 \\
 & 2 & 10 & 0.9 & 0.7951441578 & 0.8383917253 & 0.62 & 0.74584522 & 0.7 & 0.7617481032 & 0.78 & 0.7856024279 \\
 & 3 & 10 & 1.1 & 0.7974203338 & 0.8391504507 & 0.68 & 0.7479802731 & 0.8 & 0.7639286798 & 0.92 & 0.7878512898 \\
 \hline
\multirow{3}{0.2\textwidth}{{[}23, 22, 21, 20, 19, 18, 17, 16, 15, 14, 13{]}} & 1 & 11 & 0.72 & 0.7996965099 & 0.842185 & 0.566 & 0.7501153263 & 0.61 & 0.7661092564 & 0.654 & 0.7901001517 \\
 & 2 & 11 & 0.94 & 0.8027314112 & 0.8429437253 & 0.632 & 0.7529620637 & 0.72 & 0.769016692 & 0.808 & 0.7930986343 \\
 & 3 & 11 & 1.16 & 0.8057663126 & 0.8437024507 & 0.698 & 0.7558088012 & 0.83 & 0.7719241275 & 0.962 & 0.7960971168 \\
 \hline
\multirow{3}{0.2\textwidth}{{[}23, 22, 21, 20, 19, 18, 17, 16, 15, 14, 13, 12{]}} & 1 & 12 & 0.74 & 0.8080424886 & 0.84522 & 0.572 & 0.7579438543 & 0.62 & 0.7741047041 & 0.668 & 0.7983459788 \\
 & 2 & 12 & 0.98 & 0.81107739 & 0.8459787253 & 0.644 & 0.7607905918 & 0.74 & 0.7770121396 & 0.836 & 0.8013444613 \\
 & 3 & 12 & 1.22 & 0.8125948407 & 0.8467374507 & 0.716 & 0.7622139605 & 0.86 & 0.7784658574 & 1.004 & 0.8028437026 \\
 \hline
\multirow{3}{0.2\textwidth}{{[}23, 22, 21, 20, 19, 18, 17, 16, 15, 14, 13, 12, 11{]}} & 1 & 13 & 0.76 & 0.8148710167 & 0.848255 & 0.578 & 0.7643490137 & 0.63 & 0.780646434 & 0.682 & 0.8050925645 \\
 & 2 & 13 & 1.02 & 0.8163884674 & 0.848255 & 0.656 & 0.7657723824 & 0.76 & 0.7821001517 & 0.864 & 0.8065918058 \\
 & 3 & 13 & 1.28 & 0.8186646434 & 0.849014 & 0.734 & 0.7679074355 & 0.89 & 0.7842807284 & 1.046 & 0.8088406677 \\
 \hline
\multirow{3}{0.2\textwidth}{{[}23, 22, 21, 20, 19, 18, 17, 16, 15, 14, 13, 12, 11, 10{]}} & 1 & 14 & 0.78 & 0.8216995448 & 0.849014 & 0.584 & 0.770754173 & 0.64 & 0.7871881639 & 0.696 & 0.8118391502 \\
 & 2 & 14 & 1.06 & 0.8239757208 & 0.849014 & 0.668 & 0.7728892261 & 0.78 & 0.7893687405 & 0.892 & 0.8140880121 \\
 & 3 & 14 & 1.34 & 0.8239757208 & 0.850531 & 0.752 & 0.7728892261 & 0.92 & 0.7893687405 & 1.088 & 0.8140880121 \\
 \hline
\multirow{3}{0.2\textwidth}{{[}23, 22, 21, 20, 19, 18, 17, 16, 15, 14, 13, 12, 11, 10, 9{]}} & 1 & 15 & 0.8 & 0.8247344461 & 0.850531 & 0.59 & 0.7736009105 & 0.65 & 0.7900955994 & 0.71 & 0.8148376328 \\
 & 2 & 15 & 1.1 & 0.8254931715 & 0.8512897253 & 0.68 & 0.7743125948 & 0.8 & 0.7908224583 & 0.92 & 0.8155872534 \\
 & 3 & 15 & 1.4 & 0.8262518968 & 0.8520484507 & 0.77 & 0.7750242792 & 0.95 & 0.7915493171 & 1.13 & 0.8163368741 \\
 \hline
\multirow{3}{0.2\textwidth}{{[}23, 22, 21, 20, 19, 18, 17, 16, 15, 14, 13, 12, 11, 10, 9, 8{]}} & 1 & 16 & 0.82 & 0.8270106222 & 0.852807 & 0.596 & 0.7757359636 & 0.66 & 0.792276176 & 0.724 & 0.8170864947 \\
 & 2 & 16 & 1.14 & 0.8277693475 & 0.852807 & 0.692 & 0.776447648 & 0.82 & 0.7930030349 & 0.948 & 0.8178361153 \\
 & 3 & 16 & 1.46 & 0.8285280728 & 0.852807 & 0.788 & 0.7771593323 & 0.98 & 0.7937298938 & 1.172 & 0.818585736 \\
 \hline
\multirow{3}{0.2\textwidth}{{[}23, 22, 21, 20, 19, 18, 17, 16, 15, 14, 13, 12, 11, 10, 9, 8, 7{]}} & 1 & 17 & 0.84 & 0.8292867982 & 0.852807 & 0.602 & 0.7778710167 & 0.67 & 0.7944567527 & 0.738 & 0.8193353566 \\
 & 2 & 17 & 1.18 & 0.8300455235 & 0.8535657253 & 0.704 & 0.7785827011 & 0.84 & 0.7951836115 & 0.976 & 0.8200849772 \\
 & 3 & 17 & 1.52 & 0.8308042489 & 0.8543244507 & 0.806 & 0.7792943854 & 1.01 & 0.7959104704 & 1.214 & 0.8208345979 \\
 \hline
\multirow{3}{0.2\textwidth}{{[}23, 22, 21, 20, 19, 18, 17, 16, 15, 14, 13, 12, 11, 10, 9, 8, 7, 6{]}} & 1 & 18 & 0.86 & 0.8315629742 & 0.854325 & 0.608 & 0.7800060698 & 0.68 & 0.7966373293 & 0.752 & 0.8215842185 \\
 & 2 & 18 & 1.22 & 0.8323216995 & 0.854325 & 0.716 & 0.7807177542 & 0.86 & 0.7973641882 & 1.004 & 0.8223338392 \\
 & 3 & 18 & 1.58 & 0.8330804249 & 0.854325 & 0.824 & 0.7814294385 & 1.04 & 0.798091047 & 1.256 & 0.8230834598 \\
 \hline
\multirow{3}{0.2\textwidth}{{[}23, 22, 21, 20, 19, 18, 17, 16, 15, 14, 13, 12, 11, 10, 9, 8, 7, 6, 5{]}} & 1 & 19 & 0.88 & 0.8338391502 & 0.854325 & 0.614 & 0.7821411229 & 0.69 & 0.7988179059 & 0.766 & 0.8238330804 \\
 & 2 & 19 & 1.26 & 0.8345978756 & 0.854325 & 0.728 & 0.7828528073 & 0.88 & 0.7995447648 & 1.032 & 0.8245827011 \\
 & 3 & 19 & 1.64 & 0.8353566009 & 0.854325 & 0.842 & 0.7835644917 & 1.07 & 0.8002716237 & 1.298 & 0.8253323217 \\
 \hline
\multirow{3}{0.2\textwidth}{{[}23, 22, 21, 20, 19, 18, 17, 16, 15, 14, 13, 12, 11, 10, 9, 8, 7, 6, 5, 4{]}} & 1 & 20 & 0.9 & 0.8361153263 & 0.854325 & 0.62 & 0.784276176 & 0.7 & 0.8009984825 & 0.78 & 0.8260819423 \\
 & 2 & 20 & 1.3 & 0.8368740516 & 0.854325 & 0.74 & 0.7849878604 & 0.9 & 0.8017253414 & 1.06 & 0.826831563 \\
 & 3 & 20 & 1.7 & 0.8376327769 & 0.855842 & 0.86 & 0.7856995448 & 1.1 & 0.8024522003 & 1.34 & 0.8275811836 \\
 \hline
\multirow{3}{0.2\textwidth}{{[}23, 22, 21, 20, 19, 18, 17, 16, 15, 14, 13, 12, 11, 10, 9, 8, 7, 6, 5, 4, 3{]}} & 1 & 21 & 0.92 & 0.8383915023 & 0.855842 & 0.626 & 0.7864112291 & 0.71 & 0.8031790592 & 0.794 & 0.8283308042 \\
 & 2 & 21 & 1.34 & 0.8391502276 & 0.855842 & 0.752 & 0.7871229135 & 0.92 & 0.8039059181 & 1.088 & 0.8290804249 \\
 & 3 & 21 & 1.76 & 0.839908953 & 0.8566007253 & 0.878 & 0.7878345979 & 1.13 & 0.8046327769 & 1.382 & 0.8298300455 \\
 \hline
\multirow{3}{0.2\textwidth}{{[}23, 22, 21, 20, 19, 18, 17, 16, 15, 14, 13, 12, 11, 10, 9, 8, 7, 6, 5, 4, 3, 2{]}} & 1 & 22 & 0.94 & 0.8406676783 & 0.856601 & 0.632 & 0.7885462822 & 0.72 & 0.8053596358 & 0.808 & 0.8305796662 \\
 & 2 & 22 & 1.38 & 0.8414264036 & 0.8573597253 & 0.764 & 0.7892579666 & 0.94 & 0.8060864947 & 1.116 & 0.8313292868 \\
 & 3 & 22 & 1.82 & 0.842185129 & 0.8581184507 & 0.896 & 0.789969651 & 1.16 & 0.8068133536 & 1.424 & 0.8320789074 \\
 \hline
\multirow{3}{0.21\textwidth}{{[}23, 22, 21, 20, 19, 18, 17, 16, 15, 14, 13, 12, 11, 10, 9, 8, 7, 6, 5, 4, 3, 2, 1{]}} & 1 & 23 & 0.96 & 0.8429438543 & 0.858877 & 0.638 & 0.7906813354 & 0.73 & 0.8075402124 & 0.822 & 0.8328285281 \\
 & 2 & 23 & 1.42 & 0.8437025797 & 0.8596357253 & 0.776 & 0.7913930197 & 0.96 & 0.8082670713 & 1.144 & 0.8335781487 \\
 & 3 & 23 & 1.88 & 0.844461305 & 0.8603944507 & 0.914 & 0.7921047041 & 1.19 & 0.8089939302 & 1.466 & 0.8343277693 \\
 \hline
\multirow{3}{0.21\textwidth}{{[}23, 22, 21, 20, 19, 18, 17, 16, 15, 14, 13, 12, 11, 10, 9, 8, 7, 6, 5, 4, 3, 2, 1, 0{]}} & 1 & 24 & 0.98 & 0.8452200303 & 0.860395 & 0.644 & 0.7928163885 & 0.74 & 0.8097207891 & 0.836 & 0.83507739 \\
 & 2 & 24 & 1.46 & 0.8459787557 & 0.8611537253 & 0.788 & 0.7935280728 & 0.98 & 0.810447648 & 1.172 & 0.8358270106 \\
 & 3 & 24 & 1.94 & 0.846737481 & 0.8619124507 & 0.932 & 0.7942397572 & 1.22 & 0.8111745068 & 1.508 & 0.8365766313 \\
 \bottomrule
\end{tabular}%
}
\end{table*}

\begin{table*}[!ht]
\centering
\caption{
Average token-layer assignment per token.
Average number of generated layers per base layer, averaged over number of base layers.
}
\label{tab:avgpertoken}
\resizebox{\textwidth}{!}{%
\begin{tabular}{cc|cccccccccccccccc}
\toprule
\multicolumn{1}{p{0.12\textwidth}}{num of base layers} & \multicolumn{1}{p{0.15\textwidth}}{num of generated layers} & \multicolumn{1}{l}{token\_0} & \multicolumn{1}{l}{token\_1} & \multicolumn{1}{l}{token\_2} & \multicolumn{1}{l}{token\_3} & \multicolumn{1}{l}{token\_4} & \multicolumn{1}{l}{token\_5} & \multicolumn{1}{l}{token\_6} & \multicolumn{1}{l}{token\_7} & \multicolumn{1}{l}{token\_8} & \multicolumn{1}{l}{token\_9} & \multicolumn{1}{l}{token\_10} & \multicolumn{1}{l}{token\_11} & \multicolumn{1}{l}{token\_12} & \multicolumn{1}{l}{token\_13} & \multicolumn{1}{l}{token\_14} & \multicolumn{1}{l}{token\_15} \\
\hline
1 & 1 & 0.710 & 0.698 & 0.703 & 0.691 & 0.703 & 0.683 & 0.687 & 0.723 & 0.713 & 0.706 & 0.714 & 0.691 & 0.722 & 0.719 & 0.698 & 0.710 \\
1 & 2 & 1.371 & 1.340 & 1.344 & 1.350 & 1.317 & 1.369 & 1.385 & 1.288 & 1.366 & 1.342 & 1.362 & 1.361 & 1.378 & 1.329 & 1.327 & 1.354 \\
1 & 3 & 1.838 & 1.785 & 1.870 & 1.784 & 1.822 & 1.854 & 1.837 & 1.760 & 1.817 & 1.812 & 1.841 & 1.793 & 1.810 & 1.739 & 1.811 & 1.767 \\
\hline
2 & 1 & 0.689 & 0.711 & 0.692 & 0.708 & 0.705 & 0.703 & 0.686 & 0.685 & 0.702 & 0.704 & 0.693 & 0.687 & 0.693 & 0.688 & 0.700 & 0.694 \\
2 & 2 & 1.355 & 1.355 & 1.350 & 1.360 & 1.336 & 1.363 & 1.354 & 1.353 & 1.335 & 1.340 & 1.373 & 1.330 & 1.340 & 1.359 & 1.359 & 1.351 \\
2 & 3 & 1.857 & 1.791 & 1.784 & 1.813 & 1.811 & 1.780 & 1.800 & 1.800 & 1.788 & 1.798 & 1.804 & 1.798 & 1.852 & 1.812 & 1.787 & 1.779 \\
\hline
3 & 1 & 0.696 & 0.710 & 0.710 & 0.712 & 0.708 & 0.694 & 0.687 & 0.696 & 0.703 & 0.710 & 0.712 & 0.692 & 0.699 & 0.711 & 0.710 & 0.696 \\
3 & 2 & 1.364 & 1.363 & 1.336 & 1.345 & 1.356 & 1.362 & 1.338 & 1.366 & 1.350 & 1.360 & 1.368 & 1.361 & 1.354 & 1.344 & 1.351 & 1.343 \\
3 & 3 & 1.779 & 1.801 & 1.782 & 1.797 & 1.801 & 1.805 & 1.807 & 1.818 & 1.793 & 1.791 & 1.790 & 1.820 & 1.794 & 1.796 & 1.816 & 1.779 \\
\hline
4 & 1 & 0.720 & 0.706 & 0.703 & 0.702 & 0.708 & 0.702 & 0.691 & 0.709 & 0.690 & 0.698 & 0.696 & 0.692 & 0.698 & 0.693 & 0.695 & 0.695 \\
4 & 2 & 1.349 & 1.353 & 1.342 & 1.366 & 1.341 & 1.340 & 1.361 & 1.350 & 1.349 & 1.362 & 1.358 & 1.356 & 1.367 & 1.342 & 1.337 & 1.341 \\
4 & 3 & 1.789 & 1.808 & 1.789 & 1.802 & 1.798 & 1.791 & 1.796 & 1.808 & 1.799 & 1.786 & 1.804 & 1.792 & 1.820 & 1.811 & 1.823 & 1.822 \\
\hline
5 & 1 & 0.702 & 0.700 & 0.694 & 0.709 & 0.696 & 0.697 & 0.705 & 0.703 & 0.704 & 0.702 & 0.695 & 0.700 & 0.702 & 0.691 & 0.691 & 0.701 \\
5 & 2 & 1.339 & 1.357 & 1.352 & 1.347 & 1.350 & 1.326 & 1.343 & 1.369 & 1.347 & 1.347 & 1.346 & 1.341 & 1.344 & 1.331 & 1.355 & 1.351 \\
5 & 3 & 1.785 & 1.778 & 1.801 & 1.814 & 1.801 & 1.780 & 1.773 & 1.802 & 1.763 & 1.807 & 1.797 & 1.821 & 1.802 & 1.788 & 1.818 & 1.798 \\
\hline
6 & 1 & 0.700 & 0.688 & 0.702 & 0.706 & 0.701 & 0.700 & 0.698 & 0.696 & 0.697 & 0.699 & 0.712 & 0.701 & 0.697 & 0.707 & 0.704 & 0.697 \\
6 & 2 & 1.350 & 1.362 & 1.343 & 1.334 & 1.357 & 1.358 & 1.358 & 1.356 & 1.347 & 1.337 & 1.335 & 1.352 & 1.345 & 1.362 & 1.357 & 1.348 \\
6 & 3 & 1.796 & 1.807 & 1.816 & 1.821 & 1.801 & 1.808 & 1.802 & 1.808 & 1.791 & 1.817 & 1.801 & 1.797 & 1.801 & 1.811 & 1.816 & 1.812 \\
\hline
7 & 1 & 0.704 & 0.698 & 0.702 & 0.704 & 0.698 & 0.705 & 0.711 & 0.703 & 0.697 & 0.696 & 0.693 & 0.704 & 0.703 & 0.708 & 0.699 & 0.698 \\
7 & 2 & 1.341 & 1.335 & 1.343 & 1.348 & 1.347 & 1.347 & 1.347 & 1.338 & 1.357 & 1.358 & 1.346 & 1.361 & 1.364 & 1.359 & 1.339 & 1.356 \\
7 & 3 & 1.790 & 1.809 & 1.788 & 1.816 & 1.818 & 1.810 & 1.785 & 1.786 & 1.789 & 1.792 & 1.801 & 1.806 & 1.821 & 1.806 & 1.798 & 1.792 \\
\hline
8 & 1 & 0.696 & 0.702 & 0.692 & 0.697 & 0.707 & 0.693 & 0.700 & 0.703 & 0.696 & 0.705 & 0.704 & 0.694 & 0.705 & 0.702 & 0.705 & 0.699 \\
8 & 2 & 1.352 & 1.343 & 1.355 & 1.356 & 1.363 & 1.339 & 1.356 & 1.353 & 1.325 & 1.352 & 1.345 & 1.345 & 1.353 & 1.350 & 1.363 & 1.338 \\
8 & 3 & 1.780 & 1.809 & 1.780 & 1.795 & 1.816 & 1.789 & 1.791 & 1.800 & 1.791 & 1.779 & 1.808 & 1.803 & 1.812 & 1.798 & 1.788 & 1.790 \\
\hline
9 & 1 & 0.698 & 0.696 & 0.701 & 0.703 & 0.702 & 0.710 & 0.699 & 0.700 & 0.705 & 0.686 & 0.707 & 0.701 & 0.703 & 0.698 & 0.701 & 0.696 \\
9 & 2 & 1.350 & 1.344 & 1.362 & 1.349 & 1.360 & 1.354 & 1.352 & 1.346 & 1.348 & 1.352 & 1.353 & 1.360 & 1.351 & 1.348 & 1.344 & 1.356 \\
9 & 3 & 1.799 & 1.811 & 1.813 & 1.795 & 1.786 & 1.796 & 1.798 & 1.800 & 1.791 & 1.795 & 1.803 & 1.799 & 1.801 & 1.807 & 1.798 & 1.785 \\
\hline
10 & 1 & 0.703 & 0.704 & 0.701 & 0.704 & 0.708 & 0.702 & 0.702 & 0.702 & 0.705 & 0.706 & 0.702 & 0.701 & 0.692 & 0.695 & 0.700 & 0.695 \\
10 & 2 & 1.349 & 1.345 & 1.347 & 1.339 & 1.348 & 1.342 & 1.351 & 1.363 & 1.341 & 1.352 & 1.359 & 1.346 & 1.354 & 1.349 & 1.359 & 1.339 \\
10 & 3 & 1.811 & 1.817 & 1.799 & 1.815 & 1.809 & 1.793 & 1.809 & 1.804 & 1.811 & 1.805 & 1.799 & 1.806 & 1.804 & 1.808 & 1.829 & 1.794 \\
\hline
11 & 1 & 0.699 & 0.706 & 0.704 & 0.692 & 0.701 & 0.703 & 0.702 & 0.690 & 0.700 & 0.690 & 0.700 & 0.702 & 0.699 & 0.695 & 0.697 & 0.700 \\
11 & 2 & 1.347 & 1.365 & 1.346 & 1.358 & 1.354 & 1.357 & 1.345 & 1.370 & 1.351 & 1.339 & 1.358 & 1.348 & 1.351 & 1.356 & 1.353 & 1.345 \\
11 & 3 & 1.807 & 1.797 & 1.812 & 1.808 & 1.808 & 1.801 & 1.798 & 1.797 & 1.817 & 1.803 & 1.800 & 1.801 & 1.802 & 1.795 & 1.799 & 1.806 \\
\hline
12 & 1 & 0.707 & 0.701 & 0.695 & 0.702 & 0.705 & 0.699 & 0.690 & 0.705 & 0.701 & 0.695 & 0.707 & 0.704 & 0.698 & 0.704 & 0.697 & 0.700 \\
12 & 2 & 1.349 & 1.360 & 1.355 & 1.354 & 1.352 & 1.350 & 1.352 & 1.347 & 1.355 & 1.351 & 1.356 & 1.339 & 1.350 & 1.352 & 1.341 & 1.357 \\
12 & 3 & 1.806 & 1.804 & 1.811 & 1.800 & 1.816 & 1.786 & 1.794 & 1.788 & 1.806 & 1.806 & 1.806 & 1.795 & 1.798 & 1.800 & 1.797 & 1.807 \\
\hline
13 & 1 & 0.702 & 0.699 & 0.689 & 0.697 & 0.700 & 0.699 & 0.699 & 0.702 & 0.704 & 0.694 & 0.698 & 0.687 & 0.692 & 0.706 & 0.703 & 0.701 \\
13 & 2 & 1.337 & 1.357 & 1.349 & 1.343 & 1.344 & 1.348 & 1.354 & 1.345 & 1.350 & 1.346 & 1.357 & 1.352 & 1.352 & 1.363 & 1.359 & 1.344 \\
13 & 3 & 1.776 & 1.808 & 1.812 & 1.795 & 1.803 & 1.801 & 1.801 & 1.802 & 1.798 & 1.806 & 1.790 & 1.800 & 1.801 & 1.799 & 1.801 & 1.805 \\
\hline
14 & 1 & 0.700 & 0.710 & 0.703 & 0.699 & 0.701 & 0.697 & 0.698 & 0.699 & 0.702 & 0.698 & 0.705 & 0.705 & 0.705 & 0.700 & 0.700 & 0.704 \\
14 & 2 & 1.361 & 1.345 & 1.350 & 1.348 & 1.353 & 1.348 & 1.348 & 1.342 & 1.348 & 1.352 & 1.352 & 1.350 & 1.357 & 1.351 & 1.350 & 1.341 \\
14 & 3 & 1.813 & 1.796 & 1.814 & 1.784 & 1.801 & 1.790 & 1.819 & 1.809 & 1.803 & 1.801 & 1.809 & 1.783 & 1.807 & 1.805 & 1.796 & 1.812 \\
\hline
15 & 1 & 0.707 & 0.695 & 0.706 & 0.703 & 0.700 & 0.703 & 0.701 & 0.698 & 0.698 & 0.703 & 0.698 & 0.702 & 0.701 & 0.705 & 0.697 & 0.704 \\
15 & 2 & 1.353 & 1.353 & 1.360 & 1.359 & 1.348 & 1.350 & 1.352 & 1.347 & 1.352 & 1.347 & 1.342 & 1.349 & 1.351 & 1.351 & 1.362 & 1.355 \\
15 & 3 & 1.799 & 1.797 & 1.798 & 1.804 & 1.803 & 1.787 & 1.812 & 1.799 & 1.820 & 1.804 & 1.793 & 1.808 & 1.796 & 1.794 & 1.797 & 1.795 \\
\hline
16 & 1 & 0.698 & 0.703 & 0.700 & 0.704 & 0.698 & 0.706 & 0.701 & 0.701 & 0.703 & 0.699 & 0.700 & 0.702 & 0.701 & 0.702 & 0.700 & 0.696 \\
16 & 2 & 1.351 & 1.350 & 1.344 & 1.343 & 1.357 & 1.351 & 1.350 & 1.352 & 1.344 & 1.344 & 1.354 & 1.349 & 1.354 & 1.354 & 1.352 & 1.347 \\
16 & 3 & 1.803 & 1.796 & 1.778 & 1.807 & 1.795 & 1.801 & 1.807 & 1.798 & 1.814 & 1.796 & 1.770 & 1.798 & 1.799 & 1.789 & 1.805 & 1.792 \\
\hline
17 & 1 & 0.700 & 0.696 & 0.699 & 0.699 & 0.704 & 0.703 & 0.697 & 0.701 & 0.703 & 0.700 & 0.698 & 0.701 & 0.703 & 0.697 & 0.693 & 0.696 \\
17 & 2 & 1.343 & 1.349 & 1.352 & 1.348 & 1.355 & 1.364 & 1.352 & 1.350 & 1.342 & 1.348 & 1.351 & 1.350 & 1.341 & 1.350 & 1.351 & 1.357 \\
17 & 3 & 1.785 & 1.814 & 1.798 & 1.801 & 1.813 & 1.816 & 1.808 & 1.790 & 1.790 & 1.807 & 1.818 & 1.801 & 1.790 & 1.816 & 1.808 & 1.801 \\
\hline
18 & 1 & 0.697 & 0.706 & 0.698 & 0.697 & 0.697 & 0.703 & 0.695 & 0.702 & 0.693 & 0.702 & 0.697 & 0.701 & 0.705 & 0.701 & 0.703 & 0.705 \\
18 & 2 & 1.349 & 1.354 & 1.356 & 1.351 & 1.355 & 1.351 & 1.348 & 1.348 & 1.352 & 1.357 & 1.353 & 1.344 & 1.341 & 1.351 & 1.352 & 1.351 \\
18 & 3 & 1.795 & 1.807 & 1.805 & 1.799 & 1.791 & 1.790 & 1.788 & 1.800 & 1.801 & 1.792 & 1.806 & 1.806 & 1.791 & 1.804 & 1.802 & 1.811 \\
\hline
19 & 1 & 0.700 & 0.707 & 0.701 & 0.697 & 0.698 & 0.699 & 0.697 & 0.704 & 0.701 & 0.694 & 0.704 & 0.700 & 0.703 & 0.701 & 0.702 & 0.698 \\
19 & 2 & 1.343 & 1.357 & 1.345 & 1.345 & 1.346 & 1.348 & 1.347 & 1.352 & 1.353 & 1.350 & 1.355 & 1.351 & 1.350 & 1.350 & 1.350 & 1.347 \\
19 & 3 & 1.809 & 1.802 & 1.803 & 1.797 & 1.797 & 1.801 & 1.802 & 1.800 & 1.805 & 1.796 & 1.790 & 1.800 & 1.785 & 1.805 & 1.796 & 1.799 \\
\hline
20 & 1 & 0.697 & 0.702 & 0.701 & 0.700 & 0.698 & 0.693 & 0.698 & 0.700 & 0.698 & 0.700 & 0.698 & 0.694 & 0.699 & 0.699 & 0.699 & 0.702 \\
20 & 2 & 1.353 & 1.349 & 1.357 & 1.358 & 1.350 & 1.357 & 1.349 & 1.355 & 1.348 & 1.349 & 1.349 & 1.345 & 1.348 & 1.355 & 1.347 & 1.350 \\
20 & 3 & 1.798 & 1.791 & 1.794 & 1.802 & 1.812 & 1.811 & 1.794 & 1.797 & 1.788 & 1.785 & 1.794 & 1.798 & 1.798 & 1.792 & 1.792 & 1.791 \\
\hline
21 & 1 & 0.701 & 0.704 & 0.706 & 0.702 & 0.701 & 0.699 & 0.695 & 0.699 & 0.701 & 0.697 & 0.702 & 0.701 & 0.700 & 0.695 & 0.703 & 0.696 \\
21 & 2 & 1.346 & 1.347 & 1.353 & 1.352 & 1.347 & 1.354 & 1.347 & 1.346 & 1.348 & 1.348 & 1.350 & 1.346 & 1.352 & 1.354 & 1.352 & 1.342 \\
21 & 3 & 1.807 & 1.811 & 1.796 & 1.801 & 1.804 & 1.792 & 1.789 & 1.810 & 1.807 & 1.794 & 1.791 & 1.801 & 1.792 & 1.801 & 1.794 & 1.797 \\
\hline
22 & 1 & 0.700 & 0.700 & 0.697 & 0.701 & 0.697 & 0.704 & 0.699 & 0.700 & 0.701 & 0.699 & 0.706 & 0.696 & 0.701 & 0.703 & 0.700 & 0.702 \\
22 & 2 & 1.350 & 1.354 & 1.357 & 1.352 & 1.340 & 1.350 & 1.348 & 1.352 & 1.355 & 1.348 & 1.355 & 1.353 & 1.352 & 1.345 & 1.355 & 1.347 \\
22 & 3 & 1.797 & 1.801 & 1.808 & 1.805 & 1.798 & 1.807 & 1.802 & 1.800 & 1.793 & 1.792 & 1.790 & 1.804 & 1.806 & 1.806 & 1.795 & 1.800 \\
\hline
23 & 1 & 0.702 & 0.695 & 0.699 & 0.700 & 0.696 & 0.699 & 0.704 & 0.700 & 0.698 & 0.695 & 0.702 & 0.695 & 0.701 & 0.702 & 0.698 & 0.702 \\
23 & 2 & 1.348 & 1.350 & 1.352 & 1.352 & 1.354 & 1.352 & 1.349 & 1.350 & 1.346 & 1.348 & 1.353 & 1.347 & 1.349 & 1.350 & 1.356 & 1.352 \\
23 & 3 & 1.809 & 1.815 & 1.799 & 1.804 & 1.799 & 1.803 & 1.805 & 1.804 & 1.796 & 1.799 & 1.800 & 1.802 & 1.798 & 1.810 & 1.798 & 1.791 \\
\hline
24 & 1 & 0.697 & 0.701 & 0.700 & 0.697 & 0.703 & 0.696 & 0.700 & 0.698 & 0.700 & 0.700 & 0.700 & 0.696 & 0.699 & 0.700 & 0.701 & 0.692 \\
24 & 2 & 1.348 & 1.356 & 1.353 & 1.350 & 1.349 & 1.357 & 1.349 & 1.348 & 1.353 & 1.348 & 1.352 & 1.345 & 1.353 & 1.352 & 1.355 & 1.346 \\
24 & 3 & 1.809 & 1.814 & 1.808 & 1.804 & 1.799 & 1.803 & 1.810 & 1.814 & 1.802 & 1.798 & 1.795 & 1.798 & 1.806 & 1.800 & 1.793 & 1.809 \\
\bottomrule
\end{tabular}%
}
\end{table*}

\begin{table*}[!ht]
\centering
\caption{
Token-layer assignment per base layer.
average number of generated layers per base layer.
}
\label{tab:perbaselayer}
\resizebox{\textwidth}{!}{%
\begin{tabular}{llc|cccccccccccccccc}
\toprule
\multicolumn{1}{p{0.11\textwidth}}{num of base layers} & \multicolumn{1}{p{0.1\textwidth}}{num of generated layers} & \multicolumn{1}{p{0.1\textwidth}}{base layer position} & token\_0 & token\_1 & token\_2 & token\_3 & token\_4 & token\_5 & token\_6 & token\_7 & token\_8 & token\_9 & token\_10 & token\_11 & token\_12 & token\_13 & token\_14 & token\_15 \\
\hline
\multicolumn{1}{c}{1} & \multicolumn{1}{c}{1} & 1 & 0.695 & 0.694 & 0.690 & 0.709 & 0.692 & 0.691 & 0.731 & 0.705 & 0.680 & 0.718 & 0.704 & 0.679 & 0.728 & 0.713 & 0.723 & 0.692 \\
\multicolumn{1}{c}{1} & \multicolumn{1}{c}{2} & 1 & 1.335 & 1.383 & 1.348 & 1.378 & 1.345 & 1.351 & 1.343 & 1.330 & 1.345 & 1.358 & 1.385 & 1.382 & 1.331 & 1.397 & 1.322 & 1.308 \\
\multicolumn{1}{c}{1} & \multicolumn{1}{c}{3} & 1 & 1.774 & 1.800 & 1.849 & 1.792 & 1.804 & 1.774 & 1.816 & 1.747 & 1.821 & 1.767 & 1.802 & 1.764 & 1.799 & 1.906 & 1.801 & 1.774 \\
\hline
\multicolumn{1}{c}{2} & \multicolumn{1}{c}{1} & 1 & 0.704 & 0.709 & 0.698 & 0.717 & 0.682 & 0.712 & 0.717 & 0.695 & 0.704 & 0.678 & 0.671 & 0.710 & 0.704 & 0.704 & 0.701 & 0.698 \\
 &  & 2 & 0.719 & 0.709 & 0.697 & 0.709 & 0.678 & 0.709 & 0.685 & 0.722 & 0.686 & 0.689 & 0.712 & 0.699 & 0.699 & 0.675 & 0.737 & 0.691 \\
\multicolumn{1}{c}{2} & \multicolumn{1}{c}{2} & 1 & 1.344 & 1.321 & 1.379 & 1.342 & 1.353 & 1.348 & 1.323 & 1.355 & 1.366 & 1.357 & 1.367 & 1.341 & 1.332 & 1.363 & 1.347 & 1.345 \\
 &  & 2 & 1.314 & 1.356 & 1.327 & 1.341 & 1.341 & 1.346 & 1.339 & 1.367 & 1.338 & 1.358 & 1.325 & 1.332 & 1.312 & 1.353 & 1.350 & 1.350 \\
\multicolumn{1}{c}{2} & \multicolumn{1}{c}{3} & 1 & 1.872 & 1.789 & 1.727 & 1.796 & 1.785 & 1.824 & 1.842 & 1.830 & 1.753 & 1.824 & 1.864 & 1.746 & 1.805 & 1.857 & 1.816 & 1.785 \\
 &  & 2 & 1.869 & 1.806 & 1.813 & 1.826 & 1.776 & 1.778 & 1.852 & 1.782 & 1.784 & 1.828 & 1.784 & 1.795 & 1.774 & 1.775 & 1.803 & 1.769 \\
\hline
\multicolumn{1}{c}{3} & \multicolumn{1}{c}{1} & 1 & 0.695 & 0.701 & 0.715 & 0.712 & 0.691 & 0.684 & 0.679 & 0.678 & 0.715 & 0.714 & 0.711 & 0.705 & 0.692 & 0.726 & 0.712 & 0.712 \\
 &  & 2 & 0.677 & 0.683 & 0.719 & 0.692 & 0.687 & 0.712 & 0.696 & 0.683 & 0.703 & 0.695 & 0.681 & 0.704 & 0.689 & 0.681 & 0.671 & 0.722 \\
 &  & 3 & 0.708 & 0.694 & 0.712 & 0.715 & 0.718 & 0.664 & 0.715 & 0.680 & 0.693 & 0.723 & 0.695 & 0.703 & 0.706 & 0.707 & 0.684 & 0.675 \\
\multicolumn{1}{c}{3} & \multicolumn{1}{c}{2} & 1 & 1.352 & 1.363 & 1.355 & 1.388 & 1.344 & 1.358 & 1.355 & 1.382 & 1.343 & 1.354 & 1.335 & 1.361 & 1.374 & 1.302 & 1.387 & 1.344 \\
 &  & 2 & 1.331 & 1.363 & 1.356 & 1.366 & 1.362 & 1.366 & 1.379 & 1.389 & 1.353 & 1.387 & 1.367 & 1.335 & 1.319 & 1.302 & 1.361 & 1.366 \\
 &  & 3 & 1.331 & 1.352 & 1.335 & 1.361 & 1.331 & 1.347 & 1.328 & 1.335 & 1.390 & 1.345 & 1.352 & 1.344 & 1.375 & 1.343 & 1.329 & 1.320 \\
\multicolumn{1}{c}{3} & \multicolumn{1}{c}{3} & 1 & 1.798 & 1.795 & 1.793 & 1.765 & 1.755 & 1.795 & 1.775 & 1.789 & 1.809 & 1.723 & 1.823 & 1.824 & 1.877 & 1.828 & 1.799 & 1.793 \\
 &  & 2 & 1.842 & 1.806 & 1.775 & 1.865 & 1.783 & 1.828 & 1.750 & 1.734 & 1.840 & 1.849 & 1.779 & 1.783 & 1.794 & 1.829 & 1.844 & 1.822 \\
 &  & 3 & 1.760 & 1.808 & 1.841 & 1.800 & 1.828 & 1.813 & 1.843 & 1.775 & 1.807 & 1.838 & 1.858 & 1.804 & 1.769 & 1.816 & 1.803 & 1.819 \\
\hline
\multicolumn{1}{c}{4} & \multicolumn{1}{c}{1} & 1 & 0.709 & 0.724 & 0.706 & 0.709 & 0.710 & 0.687 & 0.676 & 0.722 & 0.720 & 0.717 & 0.706 & 0.714 & 0.693 & 0.689 & 0.690 & 0.695 \\
 &  & 2 & 0.715 & 0.676 & 0.689 & 0.690 & 0.684 & 0.690 & 0.702 & 0.710 & 0.701 & 0.687 & 0.712 & 0.703 & 0.688 & 0.710 & 0.690 & 0.729 \\
 &  & 3 & 0.699 & 0.705 & 0.688 & 0.699 & 0.711 & 0.717 & 0.716 & 0.672 & 0.726 & 0.685 & 0.703 & 0.703 & 0.689 & 0.725 & 0.676 & 0.703 \\
 &  & 4 & 0.708 & 0.687 & 0.695 & 0.726 & 0.695 & 0.698 & 0.726 & 0.700 & 0.726 & 0.687 & 0.712 & 0.702 & 0.713 & 0.705 & 0.694 & 0.713 \\
\multicolumn{1}{c}{4} & \multicolumn{1}{c}{2} & 1 & 1.333 & 1.333 & 1.326 & 1.365 & 1.357 & 1.306 & 1.347 & 1.314 & 1.343 & 1.331 & 1.329 & 1.362 & 1.370 & 1.382 & 1.346 & 1.356 \\
 &  & 2 & 1.371 & 1.347 & 1.401 & 1.331 & 1.367 & 1.363 & 1.332 & 1.322 & 1.360 & 1.362 & 1.360 & 1.348 & 1.330 & 1.375 & 1.374 & 1.339 \\
 &  & 3 & 1.313 & 1.378 & 1.352 & 1.324 & 1.364 & 1.350 & 1.359 & 1.340 & 1.321 & 1.357 & 1.363 & 1.320 & 1.354 & 1.342 & 1.380 & 1.340 \\
 &  & 4 & 1.349 & 1.350 & 1.360 & 1.327 & 1.375 & 1.360 & 1.375 & 1.336 & 1.391 & 1.331 & 1.342 & 1.326 & 1.328 & 1.326 & 1.372 & 1.360 \\
\multicolumn{1}{c}{4} & \multicolumn{1}{c}{3} & 1 & 1.782 & 1.734 & 1.781 & 1.715 & 1.766 & 1.815 & 1.789 & 1.781 & 1.746 & 1.831 & 1.795 & 1.840 & 1.793 & 1.750 & 1.788 & 1.758 \\
 &  & 2 & 1.843 & 1.795 & 1.841 & 1.770 & 1.800 & 1.831 & 1.783 & 1.762 & 1.774 & 1.806 & 1.795 & 1.824 & 1.839 & 1.792 & 1.762 & 1.807 \\
 &  & 3 & 1.755 & 1.805 & 1.858 & 1.799 & 1.769 & 1.805 & 1.805 & 1.777 & 1.823 & 1.783 & 1.868 & 1.817 & 1.845 & 1.853 & 1.763 & 1.816 \\
 &  & 4 & 1.804 & 1.805 & 1.783 & 1.823 & 1.830 & 1.821 & 1.827 & 1.803 & 1.812 & 1.777 & 1.797 & 1.786 & 1.796 & 1.832 & 1.784 & 1.817 \\
\hline
\multicolumn{1}{c}{5} & \multicolumn{1}{c}{1} & 1 & 0.696 & 0.712 & 0.697 & 0.702 & 0.688 & 0.695 & 0.713 & 0.688 & 0.709 & 0.726 & 0.716 & 0.691 & 0.715 & 0.705 & 0.696 & 0.684 \\
 &  & 2 & 0.691 & 0.718 & 0.714 & 0.704 & 0.709 & 0.689 & 0.662 & 0.705 & 0.722 & 0.667 & 0.697 & 0.704 & 0.682 & 0.701 & 0.729 & 0.711 \\
 &  & 3 & 0.733 & 0.701 & 0.703 & 0.688 & 0.711 & 0.673 & 0.688 & 0.703 & 0.712 & 0.728 & 0.704 & 0.723 & 0.708 & 0.689 & 0.698 & 0.681 \\
 &  & 4 & 0.701 & 0.670 & 0.675 & 0.720 & 0.694 & 0.703 & 0.714 & 0.670 & 0.670 & 0.744 & 0.694 & 0.705 & 0.698 & 0.714 & 0.689 & 0.708 \\
 &  & 5 & 0.700 & 0.695 & 0.686 & 0.704 & 0.703 & 0.682 & 0.706 & 0.675 & 0.710 & 0.716 & 0.714 & 0.722 & 0.704 & 0.724 & 0.690 & 0.699 \\
\multicolumn{1}{c}{5} & \multicolumn{1}{c}{2} & 1 & 1.349 & 1.373 & 1.373 & 1.343 & 1.341 & 1.347 & 1.351 & 1.351 & 1.356 & 1.385 & 1.394 & 1.320 & 1.306 & 1.365 & 1.345 & 1.324 \\
 &  & 2 & 1.365 & 1.349 & 1.305 & 1.322 & 1.336 & 1.363 & 1.372 & 1.371 & 1.339 & 1.348 & 1.379 & 1.358 & 1.317 & 1.371 & 1.377 & 1.359 \\
 &  & 3 & 1.348 & 1.354 & 1.354 & 1.328 & 1.327 & 1.365 & 1.363 & 1.386 & 1.337 & 1.331 & 1.372 & 1.330 & 1.355 & 1.329 & 1.354 & 1.330 \\
 &  & 4 & 1.355 & 1.356 & 1.369 & 1.347 & 1.347 & 1.348 & 1.347 & 1.350 & 1.317 & 1.347 & 1.316 & 1.379 & 1.340 & 1.349 & 1.376 & 1.347 \\
 &  & 5 & 1.330 & 1.340 & 1.348 & 1.343 & 1.347 & 1.344 & 1.378 & 1.353 & 1.341 & 1.360 & 1.354 & 1.370 & 1.361 & 1.399 & 1.321 & 1.351 \\
\multicolumn{1}{c}{5} & \multicolumn{1}{c}{3} & 1 & 1.831 & 1.829 & 1.747 & 1.840 & 1.797 & 1.793 & 1.827 & 1.819 & 1.814 & 1.765 & 1.725 & 1.861 & 1.844 & 1.784 & 1.834 & 1.811 \\
 &  & 2 & 1.820 & 1.792 & 1.794 & 1.777 & 1.781 & 1.796 & 1.818 & 1.715 & 1.812 & 1.770 & 1.765 & 1.799 & 1.798 & 1.778 & 1.843 & 1.774 \\
 &  & 3 & 1.797 & 1.777 & 1.830 & 1.783 & 1.821 & 1.814 & 1.816 & 1.770 & 1.785 & 1.807 & 1.829 & 1.774 & 1.770 & 1.775 & 1.822 & 1.816 \\
 &  & 4 & 1.819 & 1.818 & 1.789 & 1.763 & 1.831 & 1.820 & 1.815 & 1.821 & 1.750 & 1.825 & 1.842 & 1.844 & 1.774 & 1.799 & 1.812 & 1.818 \\
 &  & 5 & 1.783 & 1.779 & 1.797 & 1.796 & 1.811 & 1.846 & 1.777 & 1.791 & 1.763 & 1.779 & 1.803 & 1.794 & 1.810 & 1.782 & 1.816 & 1.815 \\
\hline
\multicolumn{1}{c}{6} & \multicolumn{1}{c}{1} & 1 & 0.694 & 0.708 & 0.688 & 0.688 & 0.725 & 0.708 & 0.692 & 0.684 & 0.707 & 0.726 & 0.689 & 0.718 & 0.684 & 0.700 & 0.676 & 0.715 \\
 &  & 2 & 0.686 & 0.707 & 0.733 & 0.707 & 0.703 & 0.702 & 0.672 & 0.703 & 0.703 & 0.696 & 0.734 & 0.719 & 0.701 & 0.704 & 0.697 & 0.707 \\
 &  & 3 & 0.683 & 0.694 & 0.699 & 0.711 & 0.693 & 0.711 & 0.688 & 0.672 & 0.682 & 0.710 & 0.692 & 0.722 & 0.659 & 0.701 & 0.713 & 0.694 \\
 &  & 4 & 0.700 & 0.701 & 0.689 & 0.686 & 0.668 & 0.708 & 0.686 & 0.689 & 0.691 & 0.698 & 0.712 & 0.703 & 0.695 & 0.683 & 0.717 & 0.675 \\
 &  & 5 & 0.674 & 0.705 & 0.710 & 0.699 & 0.700 & 0.684 & 0.685 & 0.707 & 0.689 & 0.672 & 0.688 & 0.695 & 0.682 & 0.684 & 0.713 & 0.687 \\
 &  & 6 & 0.686 & 0.695 & 0.677 & 0.681 & 0.724 & 0.698 & 0.716 & 0.682 & 0.722 & 0.721 & 0.684 & 0.700 & 0.712 & 0.703 & 0.701 & 0.714 \\
\multicolumn{1}{c}{6} & \multicolumn{1}{c}{2} & 1 & 1.313 & 1.331 & 1.335 & 1.322 & 1.366 & 1.361 & 1.314 & 1.370 & 1.346 & 1.367 & 1.336 & 1.335 & 1.374 & 1.343 & 1.360 & 1.336 \\
 &  & 2 & 1.342 & 1.374 & 1.360 & 1.372 & 1.360 & 1.334 & 1.365 & 1.332 & 1.375 & 1.325 & 1.317 & 1.359 & 1.338 & 1.380 & 1.350 & 1.342 \\
 &  & 3 & 1.352 & 1.363 & 1.382 & 1.352 & 1.340 & 1.342 & 1.360 & 1.338 & 1.326 & 1.354 & 1.369 & 1.349 & 1.347 & 1.353 & 1.319 & 1.345 \\
 &  & 4 & 1.295 & 1.343 & 1.347 & 1.367 & 1.325 & 1.359 & 1.283 & 1.290 & 1.377 & 1.321 & 1.341 & 1.341 & 1.339 & 1.341 & 1.343 & 1.351 \\
 &  & 5 & 1.346 & 1.382 & 1.348 & 1.317 & 1.385 & 1.342 & 1.364 & 1.388 & 1.336 & 1.410 & 1.345 & 1.346 & 1.327 & 1.337 & 1.338 & 1.367 \\
 &  & 6 & 1.345 & 1.347 & 1.370 & 1.347 & 1.331 & 1.327 & 1.333 & 1.361 & 1.345 & 1.328 & 1.313 & 1.343 & 1.351 & 1.371 & 1.363 & 1.361 \\
\multicolumn{1}{c}{6} & \multicolumn{1}{c}{3} & 1 & 1.838 & 1.848 & 1.790 & 1.795 & 1.845 & 1.855 & 1.837 & 1.813 & 1.791 & 1.777 & 1.803 & 1.882 & 1.784 & 1.773 & 1.810 & 1.798 \\
 &  & 2 & 1.809 & 1.763 & 1.804 & 1.810 & 1.790 & 1.861 & 1.814 & 1.803 & 1.793 & 1.771 & 1.836 & 1.785 & 1.777 & 1.804 & 1.778 & 1.775 \\
 &  & 3 & 1.791 & 1.801 & 1.790 & 1.802 & 1.810 & 1.837 & 1.768 & 1.756 & 1.802 & 1.802 & 1.830 & 1.799 & 1.726 & 1.794 & 1.854 & 1.766 \\
 &  & 4 & 1.756 & 1.835 & 1.772 & 1.827 & 1.829 & 1.769 & 1.790 & 1.840 & 1.818 & 1.831 & 1.802 & 1.842 & 1.734 & 1.808 & 1.768 & 1.841 \\
 &  & 5 & 1.814 & 1.775 & 1.774 & 1.781 & 1.807 & 1.767 & 1.838 & 1.792 & 1.737 & 1.861 & 1.783 & 1.765 & 1.797 & 1.763 & 1.809 & 1.798 \\
 &  & 6 & 1.796 & 1.833 & 1.839 & 1.804 & 1.744 & 1.785 & 1.811 & 1.760 & 1.902 & 1.818 & 1.850 & 1.759 & 1.837 & 1.782 & 1.793 & 1.825 \\
 \bottomrule
\end{tabular}%
}
\end{table*}

\section{Encoding positionality for tokenwise generation}

\paragraph{Problem.}
Each embedding alone may not have any positional information wrt the other embeddings.
For a set of N embeddings, if we pass each of them through a w2w model (e.g. MLP), then each embedding's computation is independent from the others.
There are two high-level approaches to pass embeddings through the w2w model that may encode positionality across token positions.

\paragraph{Process embeddings independently.}
We take a batch of N embeddings and processes (in parallel) to return N predicted weights.

\paragraph{--- Embeddings attend wrt each other.}
We can use attention mechanisms to encode positionality by using a Transformer-based w2w. 
When passing a set of embeddings through MLP, each embedding input is independent from the next. For transformers, they are involved in multi-head attention, so this factors in positional information. 

\paragraph{Concatenate embeddings.}
We could concatenate all N embeddings into 1 embedding. This would works for any architecture (e.g. MLP).
An issue is that the input token length (T) can vary, so the embeddings change dimensions (T, $d_{\text{model}}$). For max token length of the model $T_{\text{max}}$, we could train the w2w model to take in $T_{\text{max}}\times d_{\text{model}}$-length inputs (and zero-pad whenever $<T_{\text{max}}$ tokens).
Although this allows all embeddings to view each other within 1 sequence (encode positional information), it does not allow per-token weights generation.
To generate per-token weights, we need to encode per-token positional information, otherwise we can only generate 1 set of shared weights (shared by all tokens).

Empirically, when we trained an MLP on either 
processing each embedding independently vs concatenating embeddings, 
we find that positional information adds value.
Similarly, when we trained an MLP (no positional information) and a transformer (attention-based positional information), comparing how they process embeddings independently, 
we reaffirm that position information adds value.

\newpage
\section{Efficiencies from weights sharing/tying}

There are different efficiencies that we enjoy from different forms of weight sharing.

\subsection{Shared weights-to-weights}

There are different modules within each base layer (e.g. self-attn, layernorm, mlp).
Is it better to have a different w2w for each module, or use one shared w2w for all modules? 
In ELM, we use one shared w2w for all modules.
Empirically, there is a slight drop if reduce the number of base layer modules adapted (e.g. only adapting self-attn), but adapting less modules also introduces efficiencies (e.g. fewer forward passes through the w2w module, lower backward pass memory requirements for generating layers during training).
If we reuse the parameters of an existing layer (e.g. the last Qwen base layer), then we do not need to store model parameters for those unmodified modules either.

The first question is: Which modules need to be generated?
Some modules might be more important than others.
Some prior work focus on adapting self-attention modules only, 
while others focus on adapting mlp modules only.
Given that we are moving the floating layer at different positions in the base model, if we do not modify certain modules, then those frozen module weights would need to be reusable at different positions in the base model. 
If w2w generates the input layernorm weights, then the w2w step needs to occur before the embedding is passed through the input layernorm.
Empirically, we find that generating all the module weights are important.

The second question is: Should weights be generated separately?
If we use 1 shared w2w for all modules, there are 2 ways generate weights.
We could either 
pass 1 weights sequence per module one-by-one (different sequences), 
or 1 weights sequence for all modules
(shared sequence).
The first way is to process each module weights individually, where we pass in the input, and return the corresponding module's weights.
To differentiate between modules, the shared w2w is relying on contextual information from the module weights alone (e.g. value differences between weights).
The second way is to process all the weights together as 1 sequence, where we output 1 sequence of all the weights concatenated together, and then slice them by index to split into each module's weights.
We concatenate all the module weights (selfattn, layernorm, mlp, etc) into 1 sequence, 
and store the indices so we can slice/split them back into their original module weight's shapes.
For recurrent weights, we pass this 1 sequence as input.
In any case, we return this 1 sequence as output. 
In ELM,
we do not need to concatenate the module weights into 1 sequence, and instead pass in each module weights individually through the w2w module, in order to avoid confusion between different module types.
Empirically, 
we find we do not need to have a separate w2w for each base layer module, and can use a shared w2w model for all modules.
This informs us we do not need to pre-allocate any weights generation parameters for a module type.
Moreover, we can concatenate all the base layer module parameters into 1 sequence, and this also works with the shared w2w model. 
We do not do this concatenation, because we chunk the weights sequences anyways. If we do not chunk, then we need to train a w2w module with a very large input size.
Though chunking a concatenated sequence means we need to perform less padding, we chunk each module type separately to avoid mixing different weights together.

\subsection{Shared input/output heads}

Using a separate w2w model for each base layer module is one option.
Using one shared w2w model for all base layer modules is another option.
An in-between option is to use one shared w2w model, but use different input/output heads for each module. 
Instead of a different w2w for each module, and instead of concatenating module weights into 1 sequence, we could use a different output head for each type of module.
For recurrent weights, where weights are an input, we can similarly use a different input head for each type of module.
In our current implementation, 
we do not have any distinction between modules, and use only 1 input/output head for all modules.  If we use a different input head and output head for each module (i.e. task-specific head), this avoids a chunk from one module from getting confused with a chunk from other modules.
Empirically, 
we find that a shared input/output head still works sufficiently well. It may be possible that the weights are different enough that w2w can infer the module type just based on the weight values.

\subsection{Shared sequence: sliced/chunked weights}

When sequence lengths are very long (e.g. when all base layer module weights are concatenated, or using recurrent weights), 
w2w model parameters may not scale well.
Chunking significantly frees up much memory and sizing limitations on w2w, reducing our input sequences in the order of 100m down to 100k-1mn. 
But our embedding size per embedding block would have been 100k-1mn.
Thus, we add an input\_head (MLP) to downproject the prev\_layer\_weights input to a manageable embedding size (1024). 
Since the biggest chunk of parameters is being held-up by input-head and output-head, we can increase the number of transformer blocks.

Chunking brings surprising little performance degradation. There appears to be sufficient contextual information in the embeddings and weights chunk. 
Empirically, comparing chunking each base layer's module against using the full-length sequence for each module, 
we do not face performance degradation with using chunked weights.
Chunking weights instead improves efficiency by letting us scale up the w2w model size, so with a larger w2w model we perform even better.
Moreover, it is not sustainable to train on ful-length sequences of layer weights. For much larger model architectures, a base layer may have much more parameters than a Qwen2.5-0.5B layer, and chunking helps scale to varying architecture sizes.
As the number of layer parameters increase, a w2w model trained with chunking can still keep a constant parameter count, 
but a w2w model trained on modules individually/concatenated may face an increasing parameter count.

The smaller the chunk size, the larger the number of chunks to process, so this can both slow down training and cause memory issues (if too many chunks). 
Due to this trade-off, the optimal chunk size is not the smallest/largest, and we sweep for the optimal chunk size = 100,000.
Empirically, we find that the chunk size is not a significant limiting factor in performance, and that performance is affected by other variables (e.g. w2w model size). We tested 10k, 100k, 1m, and 10m. We find that chunking works at any chunk size, and its main implication is compute time and memory.

Every chunk should have embeddings prepended.
It should not be the case that only the first weights chunk has hidden\_states prepended, and the remaining chunks have no contextual information.
Moreover, we are chunking each module's weights, not chunking the module weights concatenated into 1 sequence.
Chunking on each module means for each type of module, we chunk its weights and pass it through the w2w module. We process each module individually.
Chunking on concatenated modules means that
after concatenating all the module weights into 1 sequence, we chunk the weights. This means some weights from one module may overlap with weights from a different module. This would reduce the total number of chunks to process, but we do not use this to avoid mixing weights of different modules.

A weights sharing/tying issue that arises
is that we are using the same w2w module to process a fixed range of weights at a time. 
The same w2w module is processing weights indices 1:L, and then (L+1):2L, and so on. 
This is in contrast to the non-chunking setup, where the model processes the whole weights length at once.

\begin{figure*}[ht]
\centering
\begin{subfigure}[b]{0.32\textwidth}
\centering
\includegraphics[width=\textwidth]{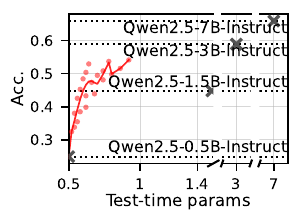}
\caption{general}
\end{subfigure}
\hfill
\begin{subfigure}[b]{0.32\textwidth}
\centering
\includegraphics[width=\textwidth]{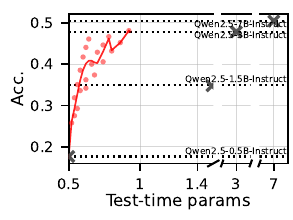}
\caption{gain/loss}
\end{subfigure}
\hfill
\begin{subfigure}[b]{0.32\textwidth}
\centering
\includegraphics[width=\textwidth]{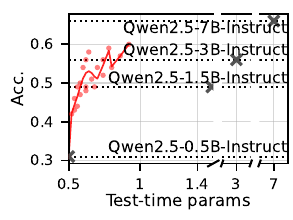}
\caption{geometry}
\end{subfigure}
\hfill
\begin{subfigure}[b]{0.32\textwidth}
\centering
\includegraphics[width=\textwidth]{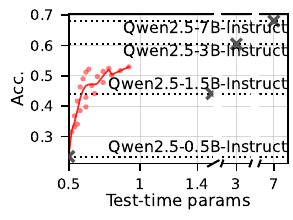}
\caption{physics}
\end{subfigure}
\hfill
\begin{subfigure}[b]{0.32\textwidth}
\centering
\includegraphics[width=\textwidth]{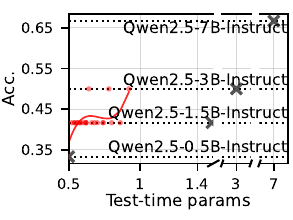}
\caption{probability}
\end{subfigure}
\hfill
\begin{subfigure}[b]{0.32\textwidth}
\centering
\includegraphics[width=\textwidth]{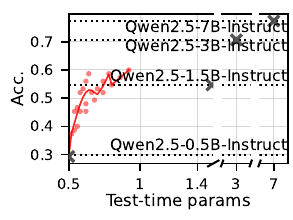}
\caption{other}
\end{subfigure}
\caption{
MathQA-numeric (category)
}
\label{fig:mathnumeric_category}
\end{figure*}

\begin{figure*}[ht]
\centering
\begin{subfigure}[b]{0.32\textwidth}
\centering
\includegraphics[width=\textwidth]{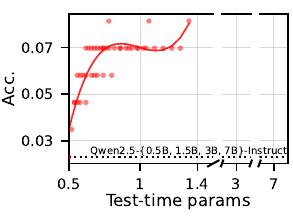}
\caption{physics}
\end{subfigure}
\hfill
\begin{subfigure}[b]{0.32\textwidth}
\centering
\includegraphics[width=\textwidth]{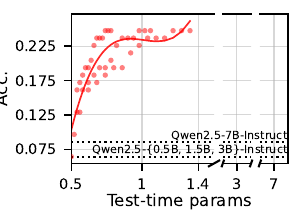}
\caption{chemistry}
\end{subfigure}
\hfill
\begin{subfigure}[b]{0.32\textwidth}
\centering
\includegraphics[width=\textwidth]{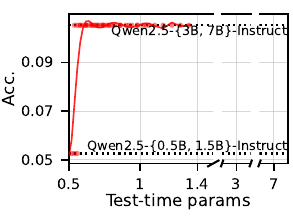}
\caption{biology}
\end{subfigure}
\caption{
GPQA (domain)
}
\label{fig:gpqa}
\end{figure*}

\begin{figure*}[ht]
\centering
\begin{subfigure}[b]{0.24\textwidth}
\centering
\includegraphics[width=\textwidth]{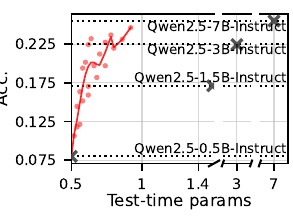}
\caption{algebra}
\end{subfigure}
\hfill
\begin{subfigure}[b]{0.24\textwidth}
\centering
\includegraphics[width=\textwidth]{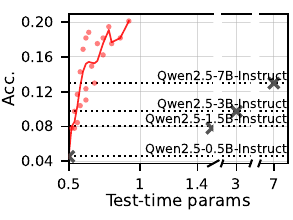}
\caption{combinatorics}
\end{subfigure}
\hfill
\begin{subfigure}[b]{0.24\textwidth}
\centering
\includegraphics[width=\textwidth]{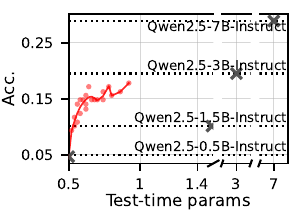}
\caption{geometry}
\end{subfigure}
\begin{subfigure}[b]{0.24\textwidth}
\centering
\includegraphics[width=\textwidth]{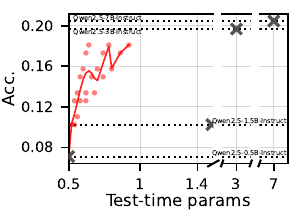}
\caption{number theory}
\end{subfigure}
\caption{
Olympiadbench (subfield)
}
\label{fig:olympiadbench_subfield}
\end{figure*}

\begin{figure*}[ht]
\centering
\begin{subfigure}[b]{0.24\textwidth}
\centering
\includegraphics[width=\textwidth]{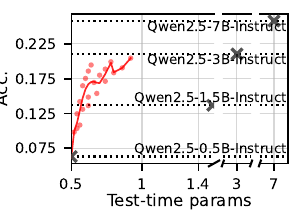}
\caption{numerical}
\end{subfigure}
\hfill
\begin{subfigure}[b]{0.24\textwidth}
\centering
\includegraphics[width=\textwidth]{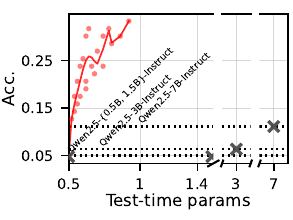}
\caption{expression}
\end{subfigure}
\hfill
\begin{subfigure}[b]{0.24\textwidth}
\centering
\includegraphics[width=\textwidth]{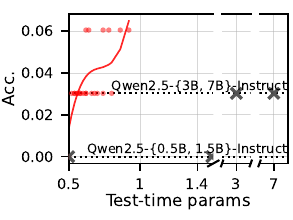}
\caption{tuple}
\end{subfigure}
\hfill
\begin{subfigure}[b]{0.24\textwidth}
\centering
\includegraphics[width=\textwidth]{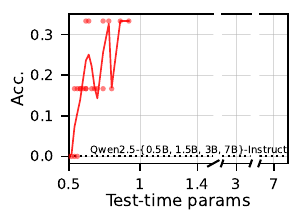}
\caption{interval}
\end{subfigure}
\caption{
Olympiadbench (answer type)
}
\label{fig:olympiadbench_answertype}
\end{figure*}

\newpage
\section{Memory-efficient Token-Layer Assignments}

\begin{figure*}[ht]
\centering
\begin{subfigure}[t]{0.49\textwidth}
\centering
\includegraphics[width=\linewidth]{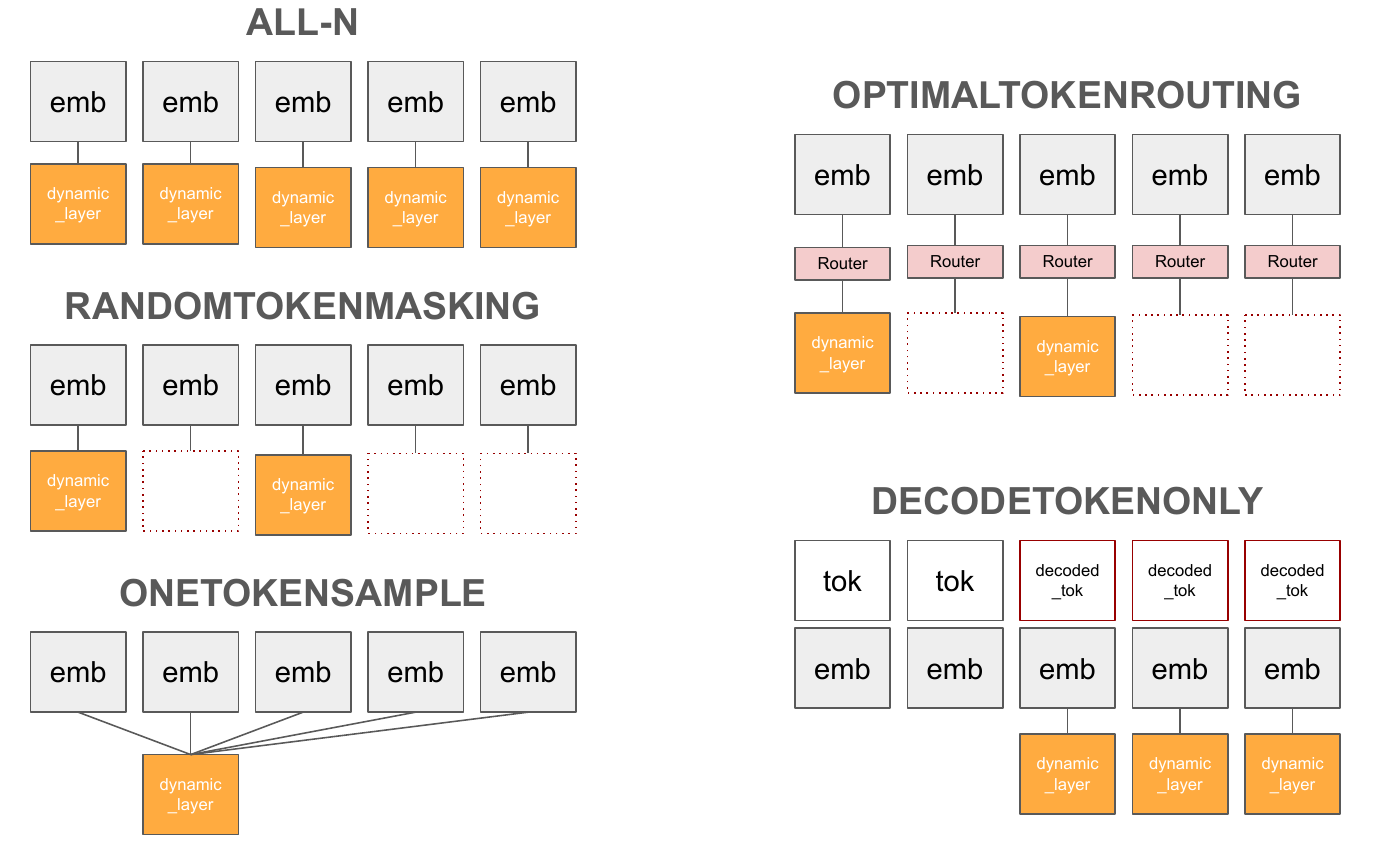}
\caption{Token-Layer Assignment:
We illustrate 
(i) what it means to assign a (generated) layer to each token,
(ii) what it means to mask out token-layer assignments.
}
\end{subfigure}
\hfill
\begin{subfigure}[t]{0.49\textwidth}
\centering
\includegraphics[width=.9\linewidth]{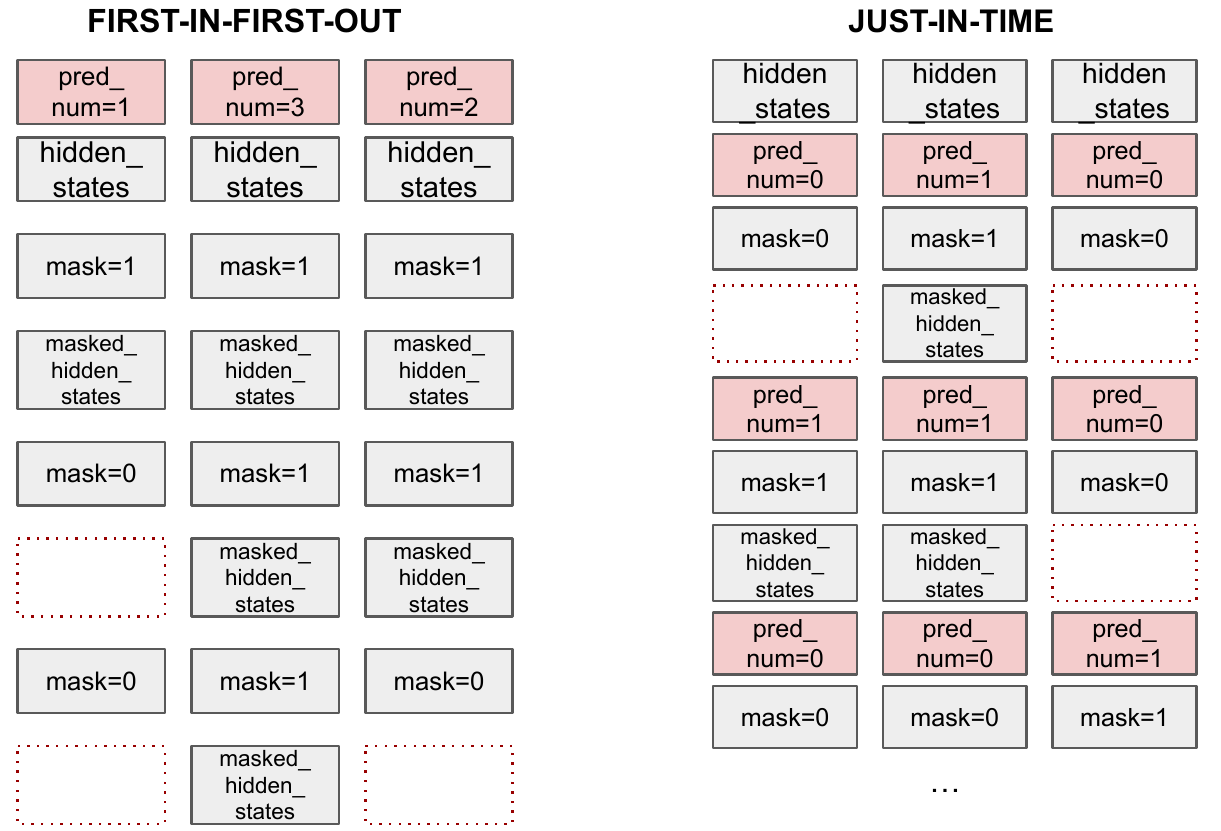}
\caption{Sequence/Order of computation}
\end{subfigure}
\caption{
Tokenwise generation:
Determining optimal computations by token position and layer position.
}
\label{fig:schemes}
\end{figure*}

In Section \ref{sec:tokenlayerassignments}, we introduce different token-layer assignment schemes that are focused on how to perform inference.
This can be used to support 3 types of training/inference modes:
1) set fixed number of layers to generate,
2) random sampling,
and 3) heuristic-based token selection.
Token-Layer assignment can also be critical to introduce memory efficiencies during training. 
While token budget and overriding the initial token-layer assignment (e.g. {\scalebox{0.9}[1]{RANDOMTOKENSAMPLING}}) is one way to fit training into memory, 
you can also use heuristics to select a subset of tokens during training.

\paragraph{Select subset of tokens based on heuristics.}
Other than using a trained router, we can use other (non-parameterized) heuristics to pick a subset of tokens from the whole sequence at a specific layer, and only those tokens will hold token-layer assignments.

\noindent\textbf{--- MEANSEQUENCE:} Given 1 sequence, predict 1 set of weights shared by all the tokens at a specific layer. 
To construct 1 input sequence, 
we can concatenate embeddings into 1 vector, average the embeddings, etc. 

\noindent\textbf{--- N-TOKENSAMPLE:} 
Given N tokens, we generate N weights, and share those N weights across all the tokens.

The simplest approach is to sample N=1 token randomly from the sequence, generate weights from that token, and share the N=1 set of weights with all tokens. 
The aim is that with a large number of training steps, the model learns to generate weights well for each type of individual token, but also minimizes the variance in generated weights (i.e. sticking to a mean). 
This is more FLOPs-efficient than {\scalebox{0.9}[1]{ALL-N}} assignment during training, but shows similar inference-time performance. While it worked well for smaller scale of w2w, {\scalebox{0.9}[1]{ALL-N}} brought significant improvements when scaling up w2w.

\noindent\textbf{--- CLUSTERTOKENSAMPLE:} We set a number of weights (layers) N that would be used by the sequence. 
This involves first clustering embeddings into N buckets. With gradients untracked, we generate the predicted weights for all tokens, then cluster the predicted weights into N buckets, and average each cluster’s generated weights. For each token-mapped-to-clusterweights, we use each token’s corresponding cluster weights. For N clustered weights, we only have N additional layers to backpropagate through. 

\noindent\textbf{--- DECODETOKENONLY:}
We generate layers for only tokens being decoded, not for tokens in the input sequence. 
This is specifically a test-time token-layer assignment scheme, not for train-time.
This would make decoding much faster, as we avoid computing layers for input sequence tokens.
This also would handle long-context sequences very well, as we do not need to generate layers for long-length input sequences.
This can be also be useful when ELM is combined with revisioning/self-critique (e.g. when we pass in the previous output back as input).
This can also be useful when providing few-shot prompts or few-shot examples.

\paragraph{Training efficiency.}
To evaluate training efficiency, we train with one of these memory-efficient token-layer assignment schemes, and run inference with {\scalebox{0.9}[1]{ALL-N}} token-layer assignment.
For smaller model scales (e.g. MLP), we find that training with a subset of tokens (e.g. {\scalebox{0.9}[1]{N=1-TOKENSAMPLE}}) and training with {\scalebox{0.9}[1]{ALL-N}} yields similar {\scalebox{0.9}[1]{ALL-N}} evaluation performance.
Sampling a subset of tokens also means we can train the w2w model much faster and with less memory.
However, as the model scales up (e.g. transformer), the gap becomes wider, and it becomes preferable to train with {\scalebox{0.9}[1]{ALL-N}}. 
Due to memory restrictions, we still sample a subset of tokens with {\scalebox{0.9}[1]{RANDOMTOKENSAMPLING}}, but still lean towards assigning as many layers to as many tokens possible.
Eventually, the token-layer assignment is less of a limiting factor compared to the number of base layers and generated layers.
We find that sampling subsets of tokens on more base layers is better than generating {\scalebox{0.9}[1]{ALL-N}} layers for all tokens on a fewer number of base layers.

We also find that generating unique layers per token (N tokens, N layers) is more valuable than assigning 1 common shared layer across all tokens (N tokens, 1 layer).
With {\scalebox{0.9}[1]{MEANSEQUENCE}}, we use the average of the token embeddings to generate 1 predicted weights, which we use for all tokens, 
and find that this does not work well.

\section{Sequence/Order of computation}

\paragraph{Order of generated layers.}
First, we consider what is the order of assigning generated layers to embeddings. 

\noindent\textbf{--- FIRST-IN-FIRST-OUT:} For a sequence of tokens with assigned number of layers per token, we apply the required number of layers to each token consecutively. 
For example, if num\_generated\_layers=1 for a token, it will take place with the first generated layer of the other tokens of num\_generated\_layers=$>$1.

\noindent\textbf{--- JUST-IN-TIME:} For a sequence of tokens with assigned number of layers per token, given the maximum layer generation trajectory for any other token in that sequence, we apply layer generation for each token at any point in that trajectory. The token is applied to its generated layer based on context at the right time. Layer generation for each token does not need to happen consecutively, i.e. each token can wait for other tokens to be processed accordingly. For example, if num\_generated\_layers=1 for a token, it does not need to be processed immediately, and can wait accordingly. Whether it will be used with other tokens at a specific level is dependent on either the random mask ({\scalebox{0.9}[1]{RANDOMTOKENSAMPLING}}) or a router’s prediction ({\scalebox{0.9}[1]{OPTIMALTOKENROUTING}}).

An advantage of using {\scalebox{0.9}[1]{JUST-IN-TIME}} is that it allows the router predictions to be 0 or 1. 
With {\scalebox{0.9}[1]{FIRST-IN-FIRST-OUT}}, router classes could be between 0 to N. However, this means we cannot use the router to predict classes N+1 onwards.
But if we train the router to predict 0 or 1 (i.e. binary classify to generate a layer or not), 
then we can use the same router to determine layer generation beyond N+1 layers for a given base layer.

Empirically, 
{\scalebox{0.9}[1]{JUST-IN-TIME}} outperforms {\scalebox{0.9}[1]{FIRST-IN-FIRST-OUT}} for a number of reasons.
Rather than predicting the number of layers to generate in advance ({\scalebox{0.9}[1]{FIRST-IN-FIRST-OUT}}), we determine the number of layers to generate based on the intermediate embeddings from the previous layer generation ({\scalebox{0.9}[1]{JUST-IN-TIME}}). 
Moreover, sometimes an embedding needs to be processed and attended wrt other embeddings later on ({\scalebox{0.9}[1]{JUST-IN-TIME}}). {\scalebox{0.9}[1]{FIRST-IN-FIRST-OUT}} forces all embeddings to be processed earlier on, and does not allow “late attention”.

\paragraph{Order of base layers.}
Next, we consider what is the order of performing computation with base layers.

\noindent\textbf{--- Skip base layer.}
Currently we always perform computation with the base layer, and generate additional layers on top of the base layer. We do not replace the weights of the base layer.
Layer skipping is a setting where we include the base layer in the router training, such that the router determines whether a token embedding should be passed through the base layer or not.
This enables skipping even a base layer with router, so we can connect baselayer\_N and baselayer\_N+2 directly with layers generated. It would not be restricted to only generating layers between baselayer\_N and baselayer\_N+1.

\noindent\textbf{--- Bottom-up order vs Randomized order.}
During training, we cannot use all base layers for layer generation, and only a subset of layers can be used at a time. Given that we can generate upon N base layers in a specific train step, should we skew towards selecting layers at the bottom of the model, closer to the output head (\textbf{Bottom-up order})?, Or should we randomly pick any set of layers throughout the whole model (\textbf{Randomized order})? 
We find empirically it is better to train with random order of layers than to skew towards the bottom, even for experiments where we do layer generation starting from the bottom. It appears that training with random order of layers introduces generalizability benefits, and helps the w2w model adapt to varying input weights.
We describe how randomized order complements the token budget in Section \ref{sec:modelleveltokenbudget}.

\paragraph{Order of model-level loops.}
We can pass the output of the first model forward pass back into the model for a second forward pass, and repeat multiple times.
This approach is referred to as revisioning or self-critique. 
In our revision model experiments, we use the prompt:
"""Here is an answer: "\{initial\_output\}" 
Please revise it if necessary and explain your reasoning step by step.""".
In our experiments, we only generate one revised responses (i.e. only 2 model loops). 
Revisioning can also be easily combined with using a verifier model (or process reward model) that verifies each reasoning step.

\section{Token budget}

The \textbf{token budget} refers to the maximum number of layers that can be generated in total.
For the model as a whole, we have a fixed token budget. 
For {\scalebox{0.9}[1]{RANDOMTOKENSAMPLING}} and {\scalebox{0.9}[1]{OPTIMALTOKENROUTING}}, 
each token is assigned its number of layers to generate. 
But we may override this and drop the token (\textbf{token dropout}) from generating layers.
For example, a token may not have have any generated layers assigned to it, if this budget can be assigned to a different token to generate an additional layer.
Token dropout is also referenced in MoE setups, where tokens are usually routed to experts (e.g. each token is routed to at least k experts), and sometimes tokens are dropped out (e.g. to fit a budget, some tokens are routed to $<$k experts).
Alternatively, each expert may have a budget of k tokens that it can receive, and some tokens may need to be dropped out.

\subsection{Implementing model-level token budget}
\label{sec:modelleveltokenbudget}

First, we randomly re-order the base layers for layer generation (randomized order of base layers).
For each base layer, we randomly sample the token budget for that base layer, and assign generated layers to each token. 
We first mask out tokens in a base layer to fit the sampled token budget, then apply the router mask (and update how much budget is available), then repeat for the next base layer.

During training, we generate layers with the router for all token positions, but may override the predicted layernum for certain token positions with a (random) mask if we exceed token budget.
As such, our train-time behaviour does not perfectly match our test-time behaviour.
We hope to ease this with partial gradient computation.

\subsection{Relationship between token budget, token-layer assignments, and sampled base layers}

\paragraph{Token budget vs Number of generated layers.}
How should we allocate token budget per base layer?
While equally distributing token budget per base layer is more “fair”, it does not expose a base layer to layer generation of higher counts. 
We want to maximize the average number of layers generated over the number of tokens (num\_generated\_layers/num\_tokens). If we use a uniform token budget across all base layers, it would be less than 1 layer/token. 
For the maximum number of generated layers N, ideally a few base layers should have N layers/token.

How many layers should we generate per token?
For a fixed token budget, 
if you increase the number of generated layers, this reduces the number of tokens that can be allocated per generated layer (if you spread the token budget out evenly), or reduce the number of generated layers (if you maintain a high token-layer assignment per layer).
We learn empirically that it is preferrable to have a higher token-layer assignment per generated layer (and have fewer generated layers), than balancing token-layer assignment evenly across more generated layers.

\paragraph{Token budget vs Number of base layers.}
For a given token-level budget, we can work with a limited number of base layers. When token budget increases or available base layers increases, the token assignment ratio decreases, and the average token assignment ratio for model goes down.  
We want each layer to have as high token-layer assignment as possible. It is more useful to have more tokens assigned, than more layers assigned. 
We want as many base layers to participate in layer generation (even if they are used in partial gradient computation, or if the masking threshold is $<$0.5).
We would prefer a random order of sampled layers, rather than bottom-up order. Exposing the w2w model to more layer generation variations is more useful.
Empirically, even if we constrain our layer generation to last N layers, it is still more useful to do random-order masking than to do bottom-up masking of those last N layers.
Exposure to more base layers (from randomized order) also helps with
generalisation to unseen token-layer assignments. 
For a given token budget, we may not get to train on all base layers, but we can still do this at test-time. 
It is more useful to train with diverse partial assignments, than to train with limited complete assignments. 
We pursue model-level token budget because it gives us the most number of assignment combinations. 

\begin{figure*}[ht]
\centering
\includegraphics[width=.5\linewidth]{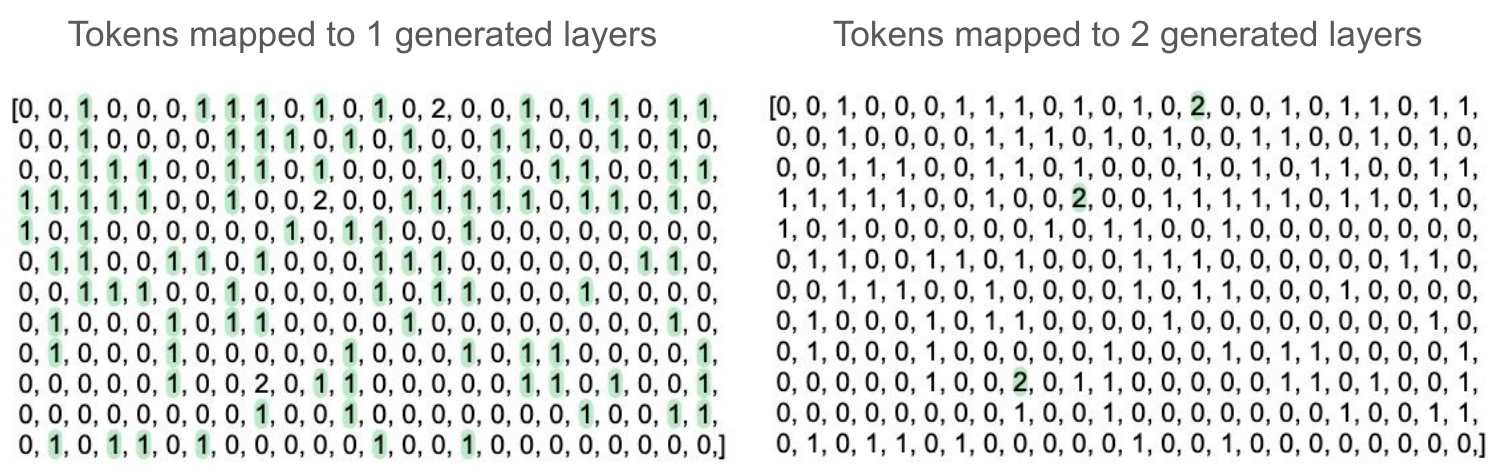}
\caption{
We show the different token budgets sampled per base layer. We find that for smaller number of layers generated (N=1), a tighter per-layer token budget is needed. 
This example also illustrates that for a given per-layer token budget, this may yield sparser token matrices with more 0s.
}
\label{fig:sparsematrices}
\end{figure*}

\paragraph{Token budget vs Other variables.}
To increase the token-layer assignment ratio, 
we can either increase the token budget, 
or reduce the number of allocatable tokens.
To reduce the number of allocatable tokens, it would be preferred to have fewer base/generated layers (with more token-layer assignments) than
more base/generated layers (with fewer token-layer assignments).
We could also reduce the token length per sequence (e.g. $<$250 tokens).
If the token budget too low, then this results in sparser masking matrices, where there are too many 0s per layer (Figure \ref{fig:sparsematrices}). 

\subsection{Compute-constrained token-layer assignments}

\begin{figure}[ht]
\centering
\includegraphics[width=\linewidth]{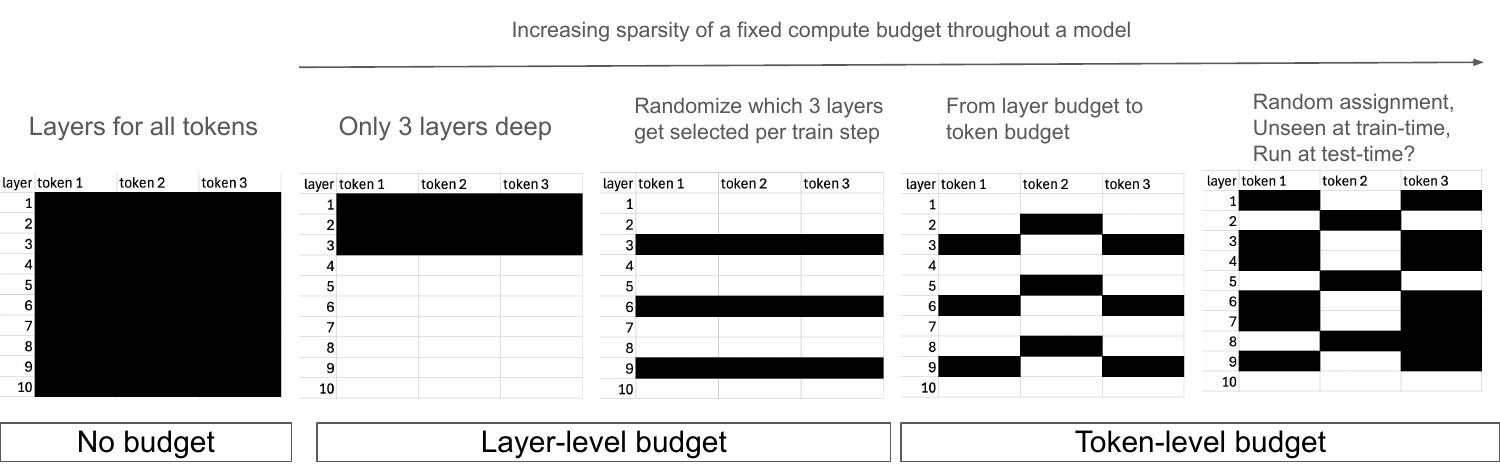}
\caption{Token budget. Replace model-level budget with token-level budget.}
\label{fig:tokenbudget}
\end{figure}

The current model-level token budget scheme allows us to maximize the combinations of token-layer assignments during training. 
Referring to Figure \ref{fig:tokenbudget}, 
if we set no budget, then every token can be assigned its layers to generate, but this results in out-of-memory errors.
If we assign the budget based on a maximum number of layers, then we can only perform token-layer assignments for a fixed number of layers.
By performing token-layer assignments on a token-level, where any set of tokens across any layers throughout the model can keep their token-layer assignments, we can train on many different token-layer assignments. This improves the model's generalizability to when we need to generate layers for all tokens on all layers.

There is a memory limit during training on how many tokens/layers we can process. There is a maximum budget of computation that can be supported. As such, we cannot try a vast range of token-layer assignments that would be used during test-time. 
This is a generalization problem, where we want the w2w module to learn from the limited variations of token-layer assignments during training such that it can generalize to vast variations of token-layer assignments during inference.
How do we randomly sample token-layer assignments during training, such that at test-time we can try unseen assignments?

A concern is that the model would not learn how to deal with multiple base layers that generate layers. 
For example, how would hidden states change in lower layers depending on what happened in earlier layers.
If we explored a token-layer assignment during training that was on lower base layers in one step, and higher base layers in a different step, how does this generalize to all base layers during inference?
The hope is that with a large number of training steps, the model learns from the different combinations of layers, and extrapolates to the setting with layer combinations that cover layers not used during training.

Another issue is that some base layers may be undersampled, and the model may not know how to generate layers for those base layers.
As our inference-time strategy focuses on starting with generating layers closest to the output head first, we considered focusing on allocating as much of the token budget to those base layers during training (bottom-up order of base layers).
However, we found that this does not perform well, and that randomly sampling base layers for the token budget (randomized-order of base layers) performs better. 
We also find it is better to sample sparse orders of base layers throughout the model, as opposed to sampling consecutive layers.

\section{Partial gradient computation}

\begin{figure*}[ht]
\centering
\begin{subfigure}[t]{0.49\textwidth}
\centering
\includegraphics[width=.75\linewidth]{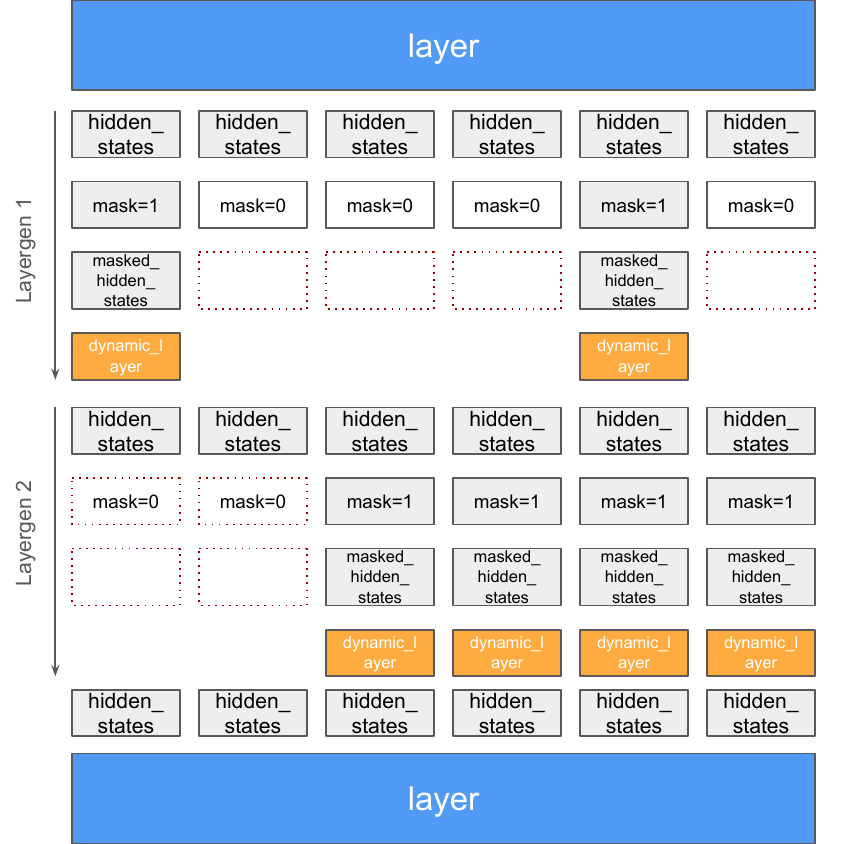}
\caption{Problem: Partial hidden states}
\label{fig:partialHSissue}
\end{subfigure}
\hfill
\begin{subfigure}[t]{0.49\textwidth}
\centering
\includegraphics[width=.5\linewidth]{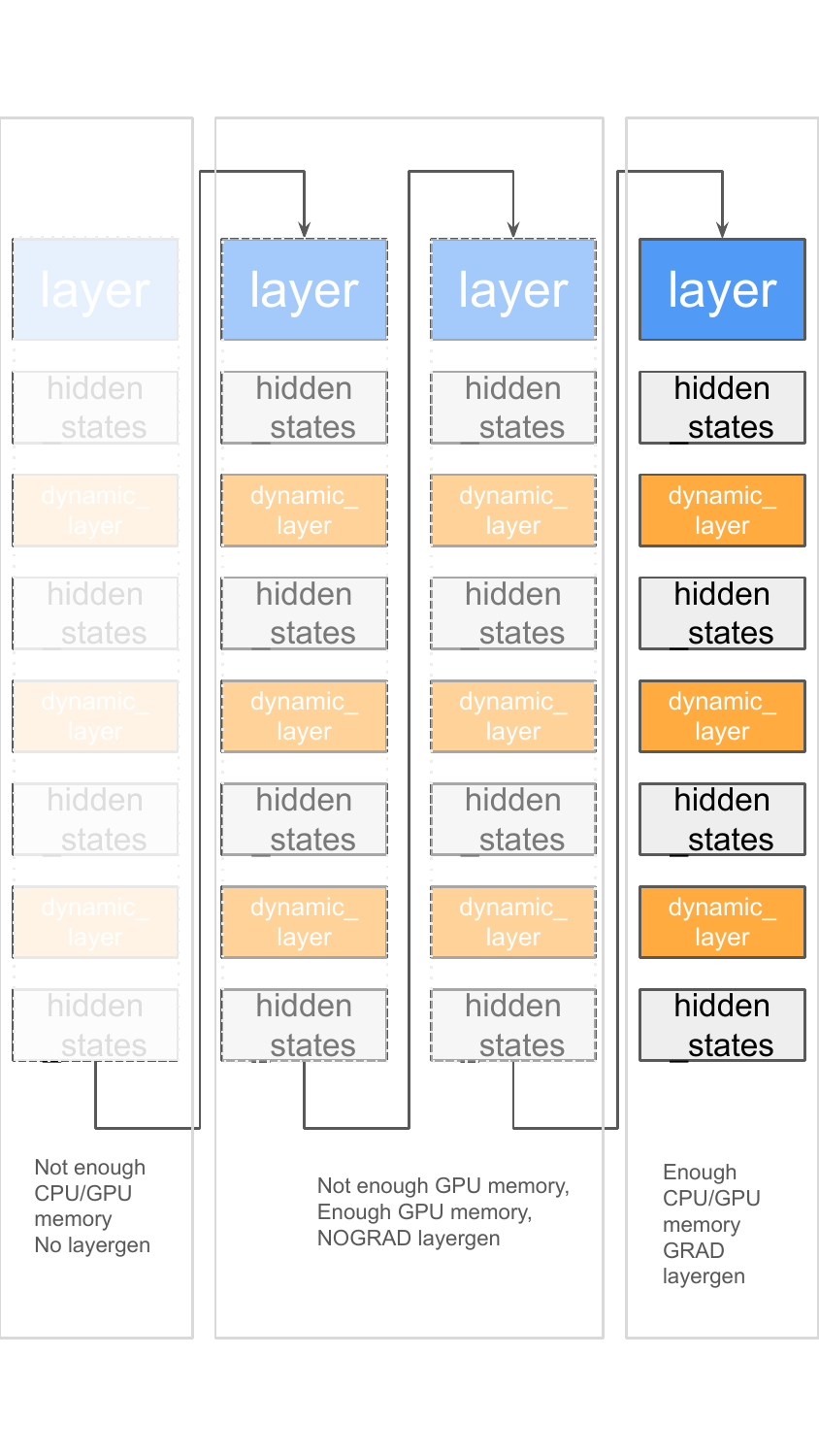}
\caption{Layerwise partial gradient}
\end{subfigure}
\caption{
Partial gradient computation
}
\end{figure*}

\paragraph{Problem: Partial hidden states.}
Some computations rely on viewing the whole sequence of hidden states.
However, after we perform masking (e.g. to fit token budget, or using router), we perform computations on masked hidden states.
This becomes an issue for self-attention mechanisms and KV-caching, which usually
require using all hidden states (every position in the sequence).
For example, when computing self-attention matrix, it requires all hidden states to be mapped against each other.

While training on the whole sequence is usually expected for self-attention, we are also training the model to adapt to partial sequences now, and the model should learn how to compute self-attention matrices given partial sequences.
Partial hidden states is a design choice, where we want to avoid extra computation for the masked out hidden states. 
Therefore, the router implementation that reduces compute (Compute-optimal router) masks out hidden states before performing layer computations. 

\paragraph{Problem: Missing KV cache.}
When tokens are masked out at a specific layer, this skips computing the KV pairs for that layer.
In addition to computing self-attention matrices on partial sequences, we also compute incomplete KV caches for decoding each token.
The attention mechanism usually computes query, key, and value vectors for each token, where keys and values are cached (KV Cache) to avoid redundant computation in subsequent decoding steps. When hidden states skip the attention module, their corresponding key and value vectors are not generated, preventing subsequent tokens from attending to them. 
This missing KV cache problem or attention skipping problem reappears in routing papers (e.g. Mixture-of-Recursions, FlexiDepth, and other papers on early exit or adaptive computation).

\paragraph{Problem: Overriding router predictions.}
The partial hidden states issue is exacerbated from two angles, 
the first when we mask out tokens using the router, 
the second when we mask out tokens to fit the token budget.
Even if the router predicted to retain a hidden state, we may still need to mask it out to fit the token budget. 
This is a separate problem, where we want the model to learn to route to mask or unmask a hidden state, but the router prediction is being over-ridden by the token budget. 
This is a problem because at test-time we will use that hidden state, but we cannot use it during training, so our train-time forward pass mismatches with our test-time forward pass. 
We want them to match as closely as possible.

\paragraph{Partial gradient computation.}
We perform part of the layergen with gradient tracking enabled, and part of it with no gradient tracking.
Specifically, we do the forward pass on all inputs / parameters components, but only do a backward pass on a subset of them. 
We refer to this as partial gradient computation.
Performing a backward pass on only a subset of hidden states allows us to fit to memory constraints better.
Performing forward pass on all the required hidden states (e.g. according to the router predictions, without override) allows the correctly-calculated hidden states to propagate during the forward pass. 

\noindent\textbf{--- Tokenwise partial gradient.}
We first do a forward pass on all tokens and all layers with gradients untracked, then do a second forward pass with some of the tokens and layers under tracked gradients, then combine the outputs of both. Then perform a single backward pass on this merged output. 
We refer to this as tokenwise partial gradient, because we select on a token-by-token basis whether a specific token will carry a gradient or not.
Because we perform two passes, this poses memory constraints.

\noindent\textbf{--- Layerwise partial gradient.}
In this case, we determine on a layer-by-layer basis whether a specific layer will support partial gradient or not.
For layers that support partial gradient, all the token-layer assignments in that layer will be used in a forward pass according to the router prediction, with some carrying a gradient, some not carrying a gradient. 
For layers that do not support partial gradient, the token-layer assignments will be overridden by the token budget to fit memory constraints.
We refer to this as layerwise partial gradient.

We have a token budget for tracked gradient computation, and a separate token budget for untracked gradient computation.
When doing token budget assignment, we can assign a layer to perform untracked gradient computation. Because no token from the whole layer will perform tracked gradient computation, there is no need to perform two forward passes and merge gradient-tracked hidden states with gradient-untracked hidden states.
When the token budget for untracked gradient computation is exceeded, those remaining layers will masked out (i.e. their routing predictions will be overridden).

Computing partial gradients helps us increase the number of base layers and number of layers generated per train step. 
Although we are using hidden states that are not connected to the computational graph, and this renders changes to the downstream hidden states in the model network, this does not hinder the w2w model training, and instead the generalization gains yields performance improvements.

\section{Router training}

\subsection{Routing loss}

The routing loss (Eqt \ref{eq:routerloss}) upweights layerwise router masks that are larger, and downweights layerwise router masks that are small or near-zero.
Given a masking threshold (e.g. $\tau=1.0$), we compute the difference between each layerwise router mask and the masking threshold. The more layers that are close to the masking threshold, the smaller the threshold difference. Smaller threshold differences have higher weighting coefficients, while larger differences are downweighted by their small coefficients.
For example, if we set $\tau=0.5$, then any token-layer assignments (whose routing mask) is more or less than 0.5 is penalized accordingly.
We want to maximize token-layer assignment per layer, rather than balancing token-layer assignment across layers.
For example, when a few layers are 1.0 but rest are 0.0, this is the ideal behaviour, but mean token-layer assignment (averaged over all layers) is low. Hence using these weight coefficients resolve this issue.

By tying both the router and LLM into the same computational graph, 
we optimize the router for both maximixing/minimizing towards the masking threshold, as well as next-prediction loss (i.e. discover optimal routing pathways). 
Even without the router loss (i.e. only LLM loss), the router still carries a gradient.
Using standard load balancing losses (Auxiliary loss, Z-loss)
does not yield any reasonable performance.
These loss designs tend to have router losses that are not attached to the computational graph of the LLM.
The computational graphs of these routers and LLM are independent.
They train the router as a pointer, and the LLM is expected to adapt to the router’s behaviour, so these routers do not tend to learn the optimal routing pathways available within a model.
This is by design, because the objective of load balancing loss functions are to ensure the router generates non-skewed (or diverse) token-layer assignments.

\subsection{Router training jointly with or separately from w2w module}
To train a router that discovers optimal routing (token-layer assignment) pathways during inference, 
we could either train the router jointly with the w2w module, or train the w2w module first and then the router.
We find we can train both approaches but under very specific conditions.

\paragraph{Staged training (w2w module first, then router).}
Staged/separate training is the simplest training setting that works.
If you pre-train the w2w module with {\scalebox{0.9}[1]{RANDOMTOKENSAMPLING}}, then it works with a wide range of token-layer assignments. Afterwards you can train a router that learns the optimal token-layer assignments per input.

We pursue staged training as
we encounter difficulties with joint training a router with a randomly-initialized w2w model.
Random routing refers to a router that produces random routing predictions (e.g. random token-layer assignments). 
This usually occurs when you randomly initialize a router, and the router at early training steps produces random routing predictions.
This usually works as a joint optimization setup, where your base model would adapt to the routing predictions, and your router would adapt to the optimal routing pathways of the base model, but this does not work in our setting. 
Joint training with a router (particularly a low masking threshold) also limits the range of token-layer assignments for the w2w module, resulting in a weaker w2w module.
To train our compute-optimal router, we need to train a randomly initialized router with a pre-trained w2w model (i.e. staged setup), so that the router can learn the optimal routing pathways.
It is better to pre-train the w2w module with {\scalebox{0.9}[1]{RANDOMTOKENSAMPLING}} first, because then it is a strong w2w module that can adapt to any router of any given masking threshold.

\begin{figure}[ht]
\centering
\includegraphics[width=\linewidth]{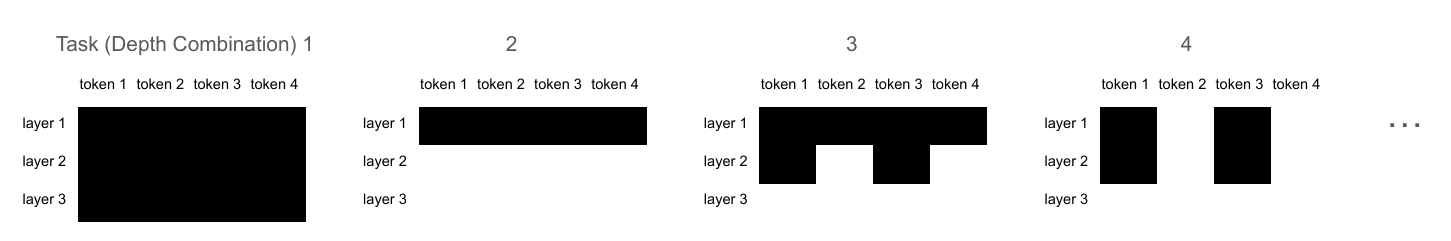}
\caption{Capacity issue if learning too many token-layer assignments}
\label{fig:capacityissue}
\end{figure}

One challenge with staged training is that if you pre-train the w2w model with {\scalebox{0.9}[1]{RANDOMTOKENSAMPLING}}, then your w2w model is learning many “tasks” (token-layer assignments), which consumes model capacity (Figure \ref{fig:capacityissue}).
Joint training with a router may be more capacity-efficient, as it allows for expert specialization.

\paragraph{Joint training (w2w module + router).}
Training jointly means to train the w2w module with the router (both from random initialization). This does not work well, unless you train with a routing-optimal router.
The routing-optimal router skews the router predictions towards {\scalebox{0.9}[1]{ALL-N}} at initialization (i.e. router at step 0 approximates {\scalebox{0.9}[1]{ALL-N}}).
This allows the w2w module to begin learning token-layer assignments that are similar to {\scalebox{0.9}[1]{RANDOMTOKENSAMPLING}}, but eventually as the router changes token-layer assignments, the w2w module learns the optimal assignments that the router learned from the w2w module.

A challenge that may arise in joint training is that your trained model (w2w module) may end up fitting to the routing predictions produced by the router during training. 
Train-time behaviour likely needs to be followed at test-time.
For example, if only 15\% of hidden states make it to the last layer during training, your model may not have seen enough to learn.
If the routing layer becomes too biased, then we cannot try other token-layer assignments.
Therefore, it is very tricky to train the router together with the w2w module, because the router may develop biases towards certain routing predictions, or even adversely affect the w2w module training and expose the w2w module to limited routing predictions. 
Empirically we find that joint training with a randomly-initialized router performs worse than staged training with a randomly-initialized router. This is because pre-training the w2w module first on a vast range of token-layer assignments avoids biasing the w2w module towards the router's initial random predictions, and also allows an "optimal" token-layer assignment to exist (and thus the router searches for this). 
In staged training, rather than freezing the w2w module when training with the router, we can set a much lower learning rate for the w2w module than the router, so that the w2w module can make small parameter changes to fit with the router better.
However, we find that joint training with a routing-optimal router performs the best, as we can sidestep this issue by skewing the initializing towards generating {\scalebox{0.9}[1]{ALL-N}} assignments.

\begin{figure*}[ht]
\centering
\begin{subfigure}[t]{0.32\textwidth}
\centering
\includegraphics[width=\textwidth]{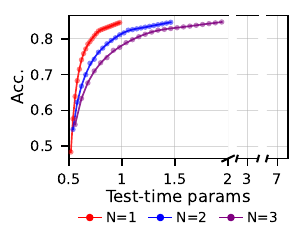}
\caption{Generating layers 1-3: We plot a different curve for each number of generated layers (N). 
The setting is GSM8K, under {\scalebox{0.9}[1]{ALL-N}} decoding.}
\label{fig:scalinglaw}
\end{subfigure}
\hfill
\begin{minipage}[t]{0.655\textwidth}
\centering
\captionsetup[subfigure]{skip=1pt}
\begin{minipage}[t]{0.487\linewidth}
\centering
\includegraphics[width=\linewidth]{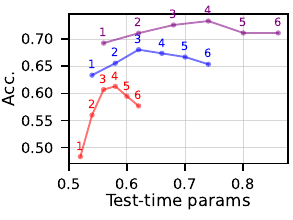}
\end{minipage}
\hfill
\begin{minipage}[t]{0.487\linewidth}
\centering
\includegraphics[width=\linewidth]{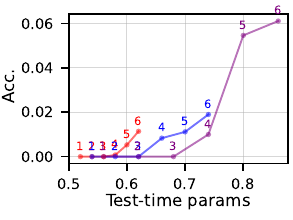}
\end{minipage}

\par\vspace{1pt}
\includegraphics[width=0.78\linewidth]{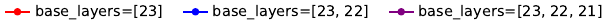}

\par\vspace{-9pt}
\begin{minipage}[t]{0.487\linewidth}
\centering
\subcaption{Generating layers 4-6: all problems}
\label{fig:gen46all}
\end{minipage}
\hfill
\begin{minipage}[t]{0.487\linewidth}
\centering
\subcaption{Generating layers 4-6: unsolved problems}
\label{fig:gen46unsolved}
\end{minipage}
\end{minipage}

\caption{
Scaling laws
}
\label{fig:gen46}
\end{figure*}

\section{Memory and Time complexity}

\paragraph{Time.}
It is faster to generate 1 layer for N base layers,
compared to generating N layers for 1 base layer.
To balance test-time scaling gains with inference speed, it may be preferable to generate fewer layers across more base layers. However, we find that generating more layers per base layer does introduce reasoning improvements.

Moreover, inference time reduces when token-layer assignments are fewer/sparser.
If we have fewer token-layer assignments (e.g. due to shorter sequences, or not generating layers for question input tokens, or using token-layer assignment schemes that sample a subset of tokens), then fewer total layers generated reduces inference time.

The inference time and number of test-time parameters generated are proportional to the compute (FLOPs) spent. As such, generating upon more base layers and using the router yields more FLOPs-efficiency.

\paragraph{Memory.}
Memory scales with
number of tokens, number of base layers, and number of layers generated.
If we use generate fewer layers, over fewer base layers, over a smaller set of tokens per layer, then this will reduce overall memory consumption.

We summarize the general levers for managing memory consumption here.
During training, we use shorter token sequences in dataset (question token length distribution remains the same, only reasoning trace will be shorter). 
We also set an optimal number of layers to generate.
We also adjust the w2w module size.
We also adjust the size/parameters of the floating layer (e.g. the MLP in our floating layer has less parameters than the standard base layer). 
We also adjust the chunk size.
We adjust the batch size.
We can also change the token-layer assignment scheme (e.g. using subset of tokens, instead of full sequence). 
We can also adjust the token budget.
We also enable or disable the partial gradient computation scheme (disabling frees up more memory).

\begin{figure*}[ht]
\centering
\begin{subfigure}[t]{0.49\textwidth}
\centering
\includegraphics[width=\textwidth]{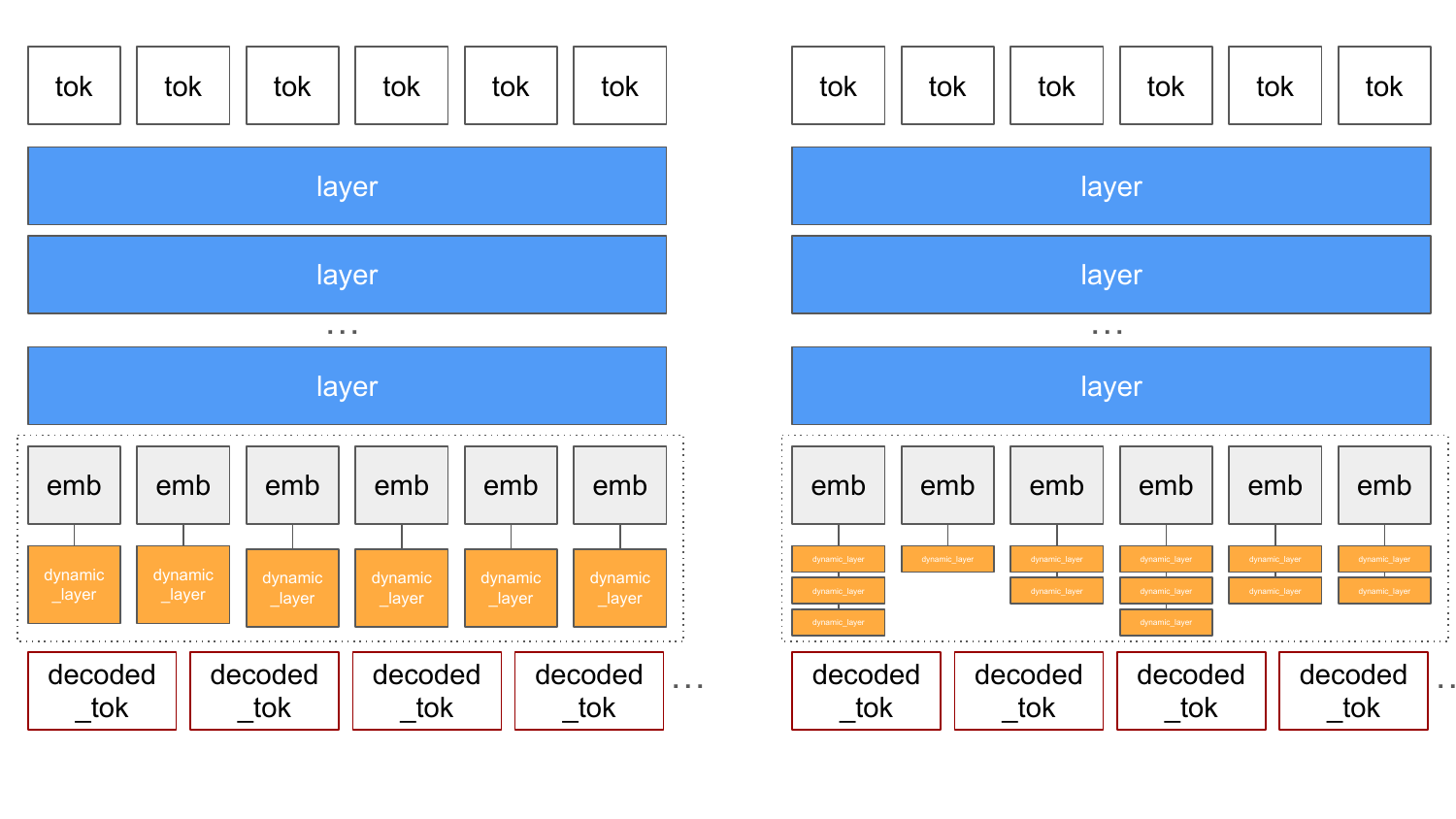}
\caption{Tokenwise layer generation}
\label{fig:tokenlayergen}
\end{subfigure}
\hfill
\begin{subfigure}[t]{0.49\textwidth}
\centering
\includegraphics[width=\textwidth]{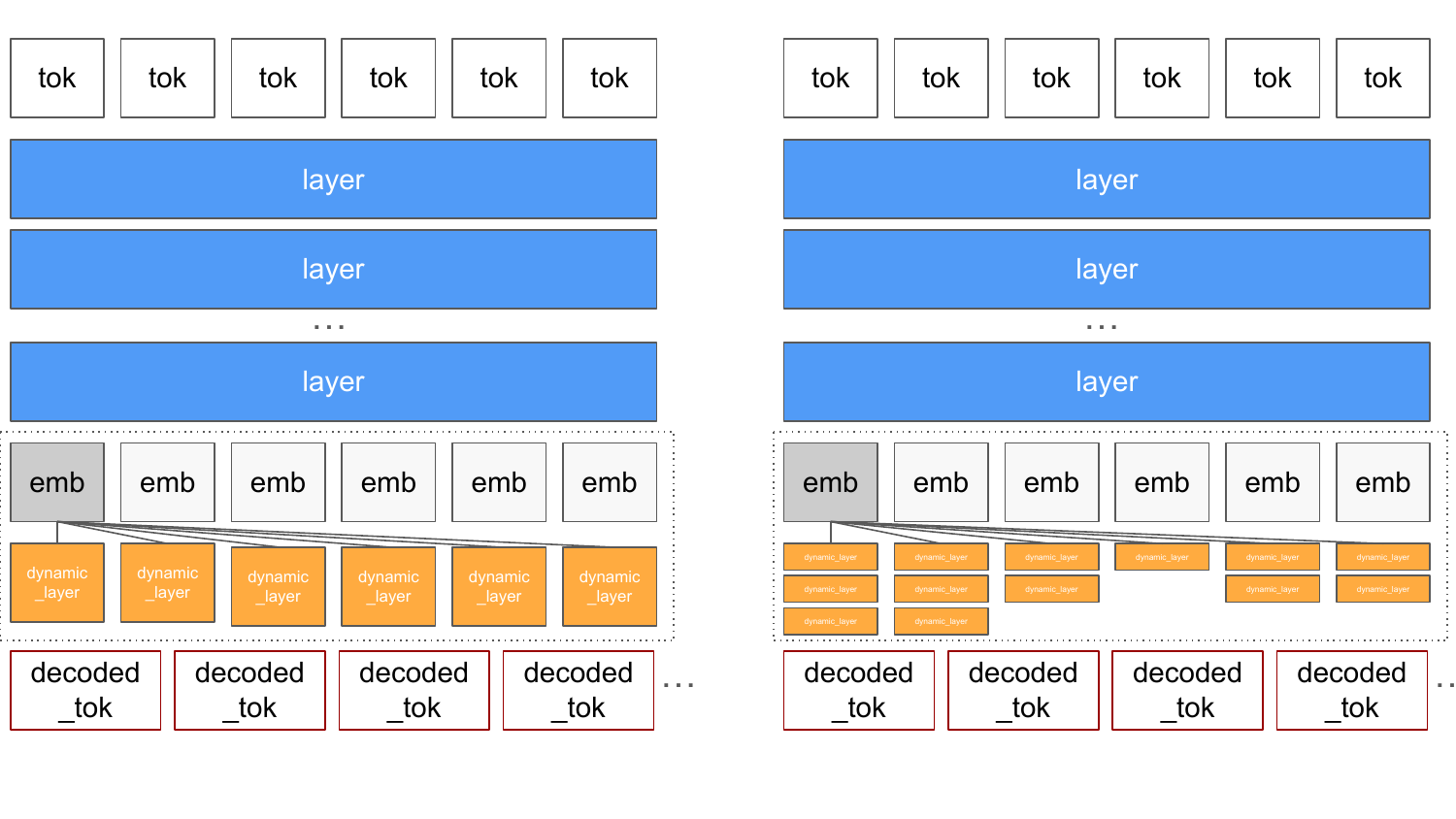}
\caption{Expertwise layer generation}
\label{fig:expertlayergen}
\end{subfigure}
\caption{
Generating experts and layers
}
\label{fig:expertslayers}
\end{figure*}

\section{Sharding}
\label{sec:sharding}

\begin{figure}[ht]
\centering
\includegraphics[width=.7\linewidth]{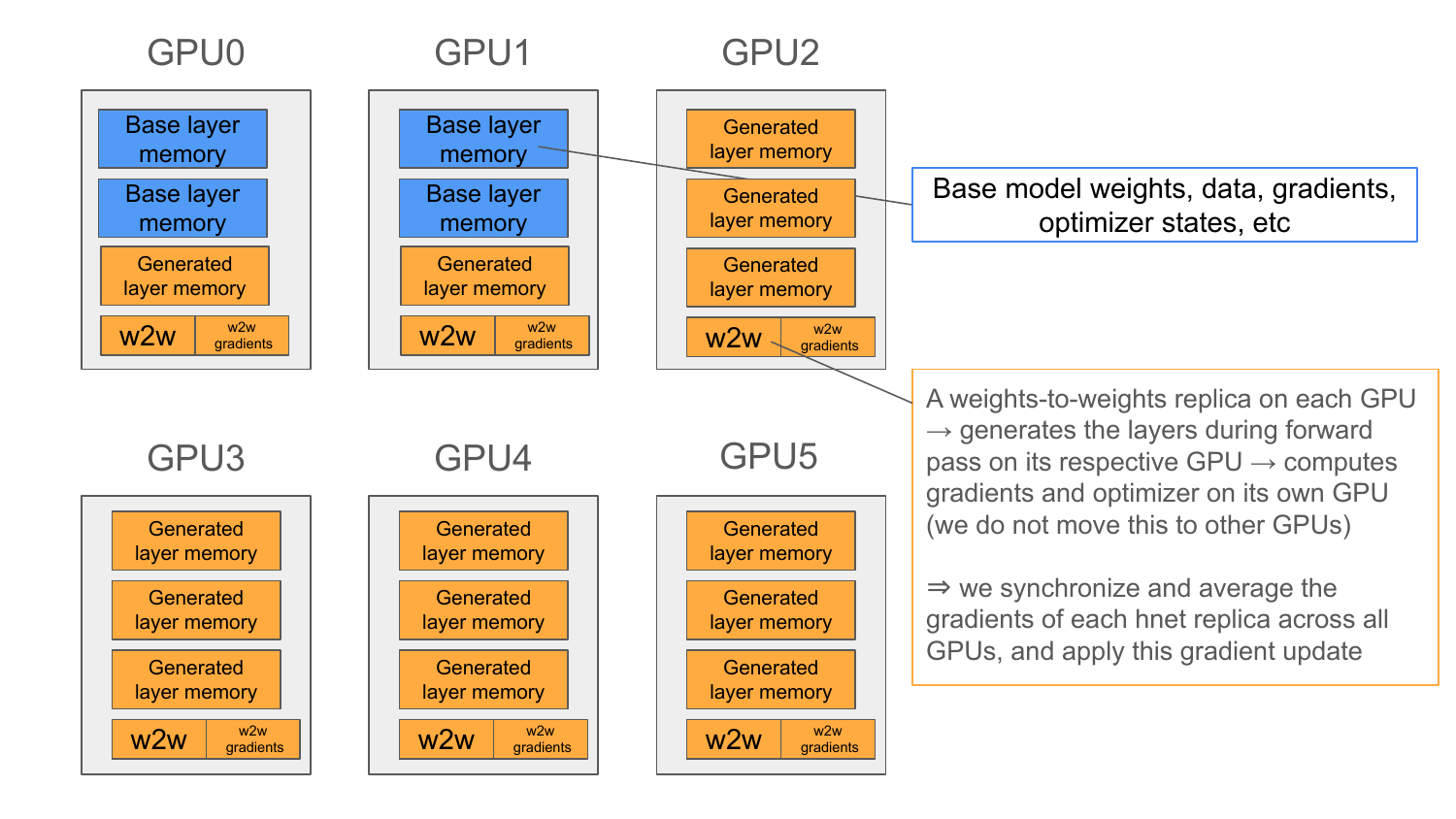}
\caption{Sharding scheme to load large base models and generate many layers.}
\label{fig:sharding}
\end{figure}

Our sharding scheme is as follows (Figure \ref{fig:sharding}): we first place each weight-to-weights module replica per GPU device, and generate layers on each device until memory is filled (reserving space for gradients). We then compute gradients per replica across all devices, sum the gradients, and then synchronize the weight-to-weights module weights across all replicas.
Hidden states, weights, and gradients must reside on the same device in order to maintain the computational graph and complete the backward pass.
We cannot use a single weights-to-weights instance, and need a replica on each device. 

While we can generate more layers, doing so slows down each training step, and distributing across more GPU devices exacerbates this slowdown further. Thus we may actually prefer training with fewer base and generated layers.
Round-robin layer placement, where we assign a generated layer to a device and then assign the next generated layer to the next device in alternating fashion, is ineffective. Instead, we fill up one GPU before moving on to the next, while leaving room on each device for optimizer states, hidden states, and weights.
Memory allocation per GPU is inherently uneven, as some devices carry the additional burden of loading the base model.
Memory utilization and throughput remains low, and continuous batching to maximize it is impractical unless we allocate memory for a second batch, which reduces the memory available for the first.
Since lean proofs produce long sequences, we apply layer generation only during the decode phase (one token at a time, rather than over the full input sequence), which also avoids prefill KV cache issues (refer to DECODETOKENONLY in Figure \ref{fig:schemes}(a)). 

\section{Serving}

While there are architectural choices that reduce inference FLOPs (such as using smaller w2w models, using routers to avoid layer generation on certain tokens and base layers, generating weights for a smaller floating layer, etc), there are some other implementation decisions to make compute cost more manageable. 

First, how we preallocate inference-time memory (Table \ref{tab:serving_memory}). 
If we preallocate memory for only 1 floating layer, we can swap its weights out across tokens and across base layers. By sequentially reusing that layer’s preallocated memory, we minimize memory, but maximize wall clock time.
If we preallocate max\_num\_generated\_layers N=3 x token length x  floating layers per base layer, and then swap weights out as needed, then we minimize wall clock time but maximize memory. 
Our optimal setup sends batches of (hidden states, weights chunks) across a sequence of tokens into w2w to return (weights chunks) across tokens in parallel. Then we can perform the floating layer’s operations by multiplying the batch of weights against the batch of hidden states in parallel. 

Second, we may generate layers for decode-tokens only instead of prefill tokens (DECODETOKENONLY), instead of generating layers on both prefill+decode tokens.
By doing this, we can operate with prefill tokens as usual for KV caching and batching, and further reduce wall clock time and FLOPs. 

Third, we are not doing repeated loading/unloading or sharding/unsharding of generated weights.
Retrieving weights vectors from storage and loading onto memory take time. To avoid this time cost, multiple GPUs are normally used to load the weights by sharding for large models.
In our case, we are not reading/writing generated weights into storage. Instead, we are using the weights as soon as they are generated in memory, and are multiplied against the hidden states, so there is no “loading/unloading”. The generated weights are discarded after use, and thus we do not accumulate memory over time. 
Chunking can also be called \textit{streaming} weights. As soon as the self-attn weights are generated by the w2w module, we can execute with them within the floating layer, while the w2w module concurrently begins streaming out the mlp weights. We do not need to wait for all the weights to be generated before we can use them in the floating layer.

\begin{table}[h]
\centering
\footnotesize
\setlength{\tabcolsep}{4pt}
\caption{Memory specifically attributed to ELM (including the floating layer, router, w2w module, activations, KV cache, input/output weights).
With DECODETOKENONLY, if we only generate layers on each decode token (not prefill tokens), we never materialize more than one token's generated layers at a time. We do not need to prepare floating layers for the whole sequence of tokens, thus do not need to incur (2,3). DECODETOKENONLY bounds the generated-weight memory by one token instead of the whole sequence, so memory stays relatively flat.}
\label{tab:serving_memory}
\begin{tabular}{@{}p{0.44\textwidth}C{0.20\textwidth}C{0.11\textwidth}C{0.12\textwidth}@{}}
\toprule
Setting & Floating layers materialized & Params & Memory \\
\midrule
1) Reuse the same floating layer for all tokens and layers & 1 & 3.47M & 6.9 MB \\
2) Reuse N=num\_tokens floating layers for all layers & $1024 \times 1$ & 3.55B & 7.1 GB \\
3) Initialize floating layers for every token, base layer, generated layer & $3 \times 24 \times 1024 \times 1$ & 256B & 512 GB \\
\bottomrule
\end{tabular}
\end{table}

\begin{table}[h]
\centering
\footnotesize
\setlength{\tabcolsep}{4pt}
\caption{With DECODETOKENONLY, weights generation is still sequential, so we incur wall clock time. Loading more floating layers in memory reduces latency if we generate layers on prefill tokens as we can process hidden states and input weights by batching.}
\label{tab:serving_walltime}
\begin{tabular}{@{}L{0.46\textwidth}C{0.14\textwidth}@{}}
\toprule
Configuration & Wall-clock time \\
\midrule
Base model (no generated layers) & 1.83 s \\
\multicolumn{2}{@{}l}{\textit{ALL-N}} \\
\quad Base model $+$ N=1 generated layers for all layers & 27 s \\
\quad Base model $+$ N=2 generated layers for all layers & 52 s \\
\quad Base model $+$ N=3 generated layers for all layers & 77 s \\
\multicolumn{2}{@{}l}{\textit{Router (OPTIMALTOKENROUTING)}} \\
\quad Base model $+$ generate layers with router $\tau$=0.05 & 5.6 s \\
\quad Base model $+$ generate layers with router $\tau$=0.5 & 39.4 s \\
\bottomrule
\end{tabular}
\end{table}

\newpage
\section{Generating experts and layers}

While there is work performing recurrence vertically through a model, there is limited work exploring recurrence horizontally against a layer. 
In addition to generating more layers per token (Figure \ref{fig:tokenlayergen}), can generating more experts per token improve reasoning (Figure \ref{fig:expertlayergen})?
We did not develop an implementation for expert generation that introduced significant gains over layer generation, and we discuss several hypotheses on why this approach did not yield gains.

First, the initial rationale for experts in MoE 
is that you provide multiple options of layers per token (as opposed to routing every token to 1 layer). With layer generation, we generate a token-personalized layer, and therefore there is no need to present the token with "options" (referring to the experts). 

It is true that multiple experts is useful if we route each token to multiple experts (e.g. top-k routing). It is possible that generating 1 layer is less optimal compared to generating k layers per token, so we can decompose the hidden states computation across these k layers per token. It is possible that by generating 1 layer per token, we are merging these optimal k experts into 1 layer, and suffer from performance degradation.
Perhaps we want to have multiple different types of knowledge to be used in reasoning at once, but cannot put it into 1 layer due to interference.

Implementing ELMs that generate experts borrows similar ideas from ELMs that generate layers only.
First, w2w needs to generate N distinct experts of non-identical weights. We would need a conditioning mechanism to generate unique weights per expert (e.g. passing expert index as input, using a different seed or prev\_layer\_weights).
One simple approach is that we use the generated expert weights as prev\_layer\_weights.
We first pass (hidden states, prev\_layer\_weights) through w2w to generate weights of next expert, where prev\_layer\_weights is weights of previous layer. 
Then we pass (hidden states, prev\_layer\_weights) through w2w to generate weights of next expert, where prev\_layer\_weights is weights of the expert we just generated. We repeat this N times.
Once all the experts are generated, we then pass the hidden states of previous layer through all the experts, then take weighted average of their hidden states to pass onto next layer. 
We first generate num\_layers mask, e.g. [1, 1, ] or [2, 3,].
Then we generate num\_experts\_per\_num\_layers mask: [[2,], [3,],] or [2, 2,], [3, 1, 2,],].

Training the w2w also re-introduces ELM considerations such as weights tying. For example, should we use two separate w2w modules, one for generating layers, and one for generating experts. Or use one shared w2w module with a different output head (for either layer or expert generation).
Next, we need to know the number of experts to generate. This may re-introduce the use of a router to predict the required number of experts. 
We could also randomize the number of experts to generate per train step, and then train a router afterwards to learn the optimal expert generation pattern.

\begin{figure*}[!ht]
\centering
\begin{subfigure}[t]{.32\textwidth}
\centering
\includegraphics[width=\textwidth]{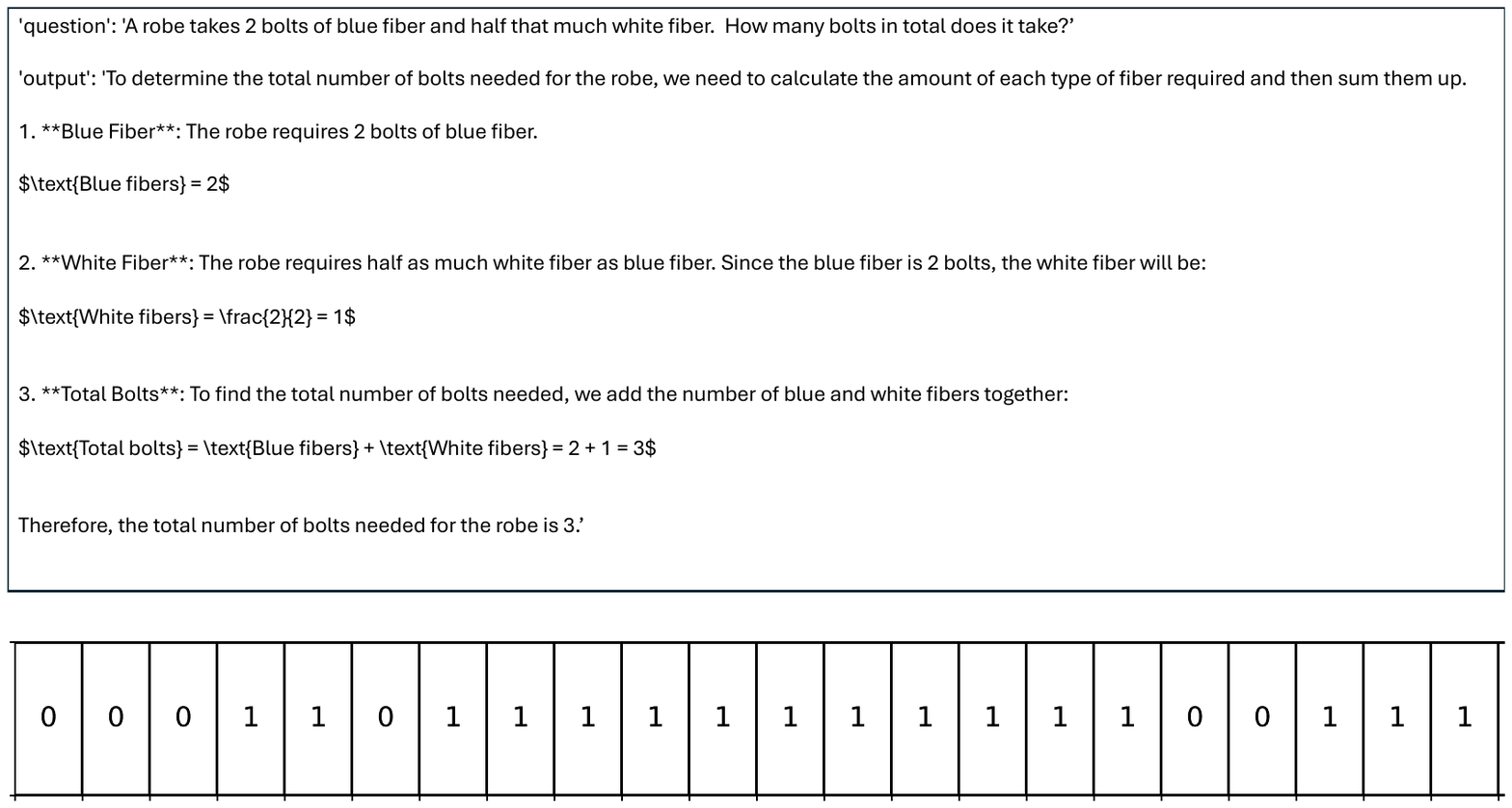}
\caption{baselayers=[23], num of layers to generate = 1}
\end{subfigure}
\begin{subfigure}[t]{.32\textwidth}
\centering
\includegraphics[width=\textwidth]{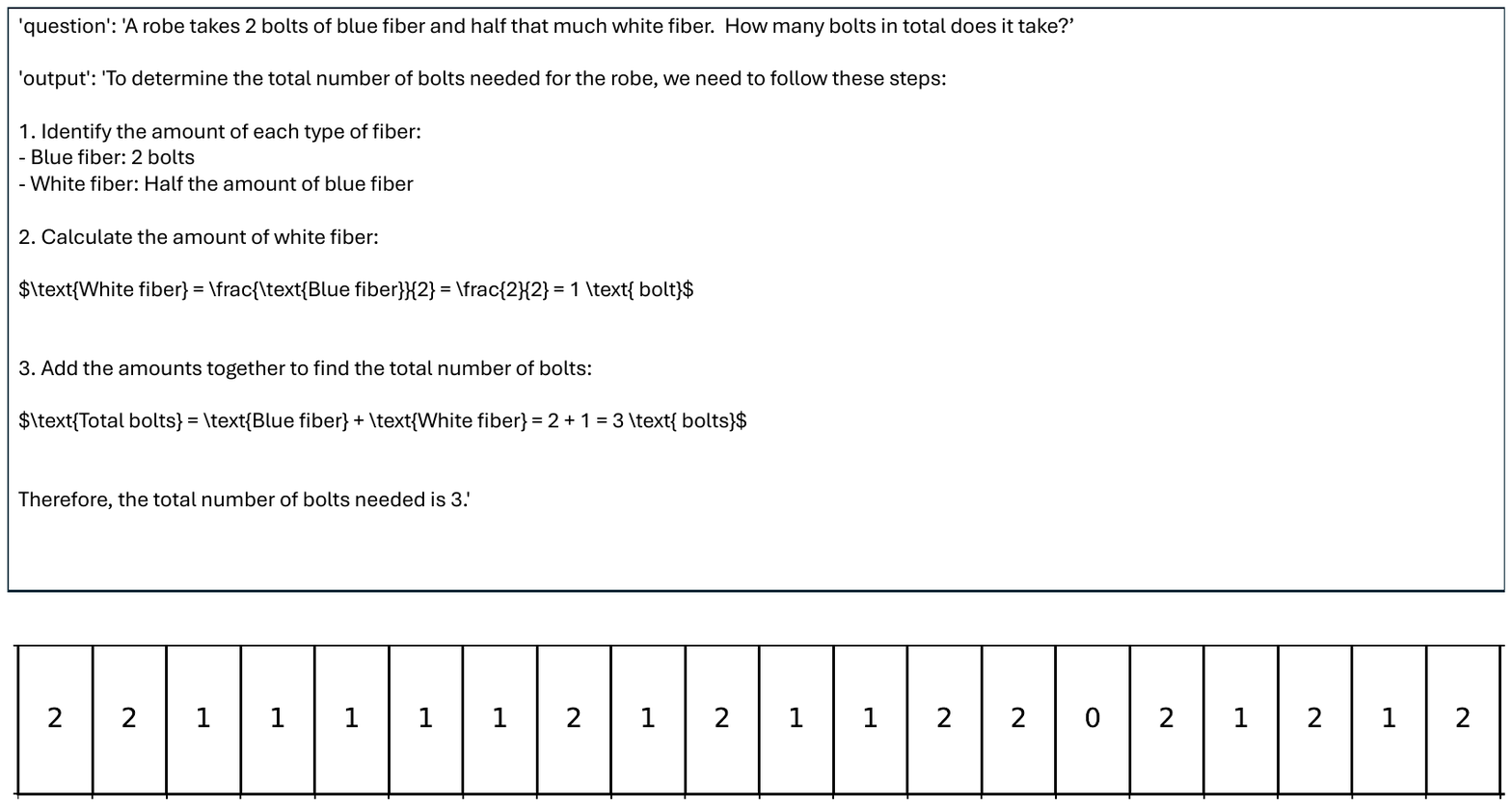}
\caption{baselayers=[23], num of layers to generate = 2}
\end{subfigure}
\begin{subfigure}[t]{.32\textwidth}
\centering
\includegraphics[width=\textwidth]{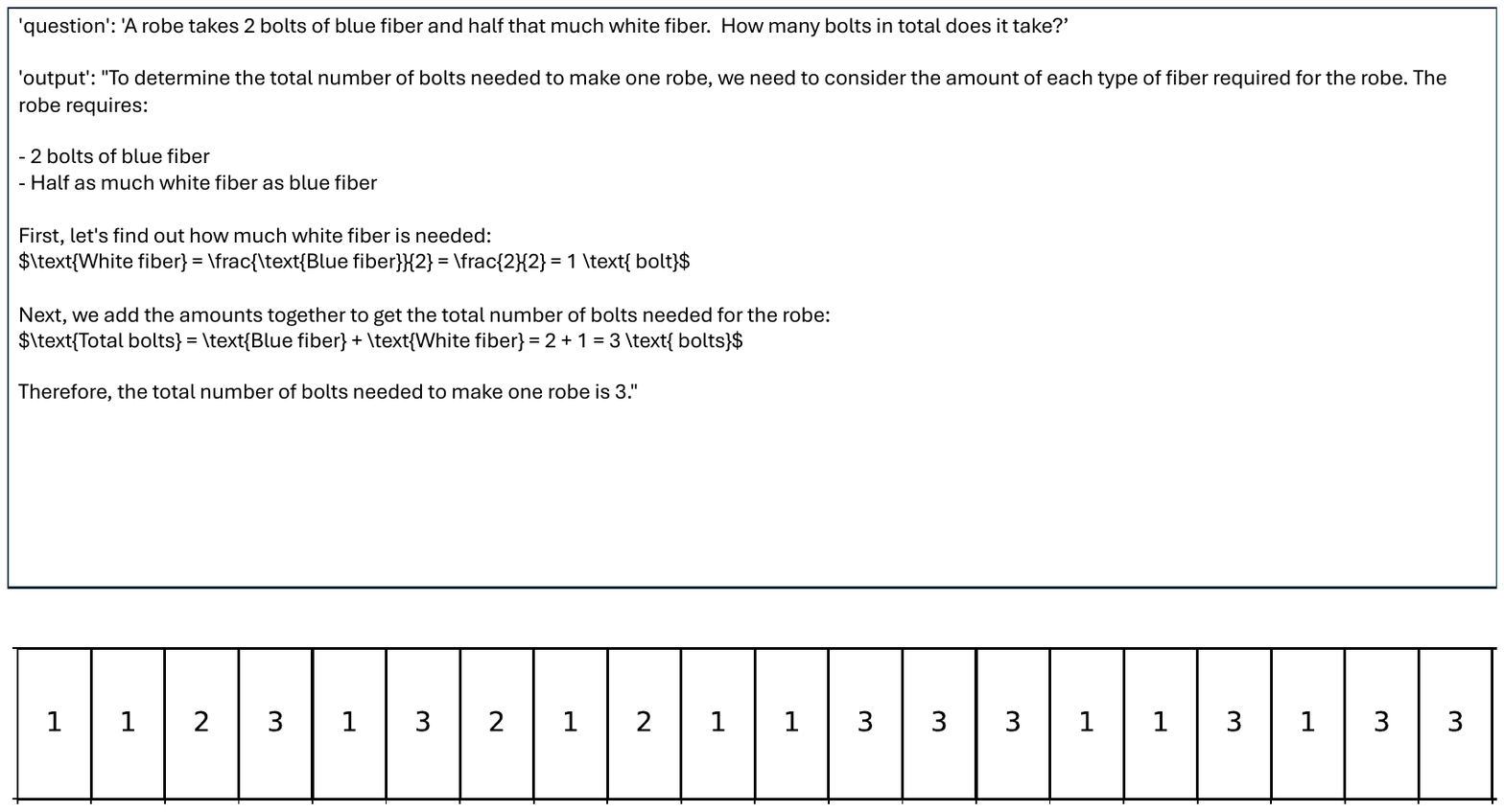}
\caption{baselayers=[23], num of layers to generate = 3}
\end{subfigure}
\begin{subfigure}[t]{.32\textwidth}
\centering
\includegraphics[width=\textwidth]{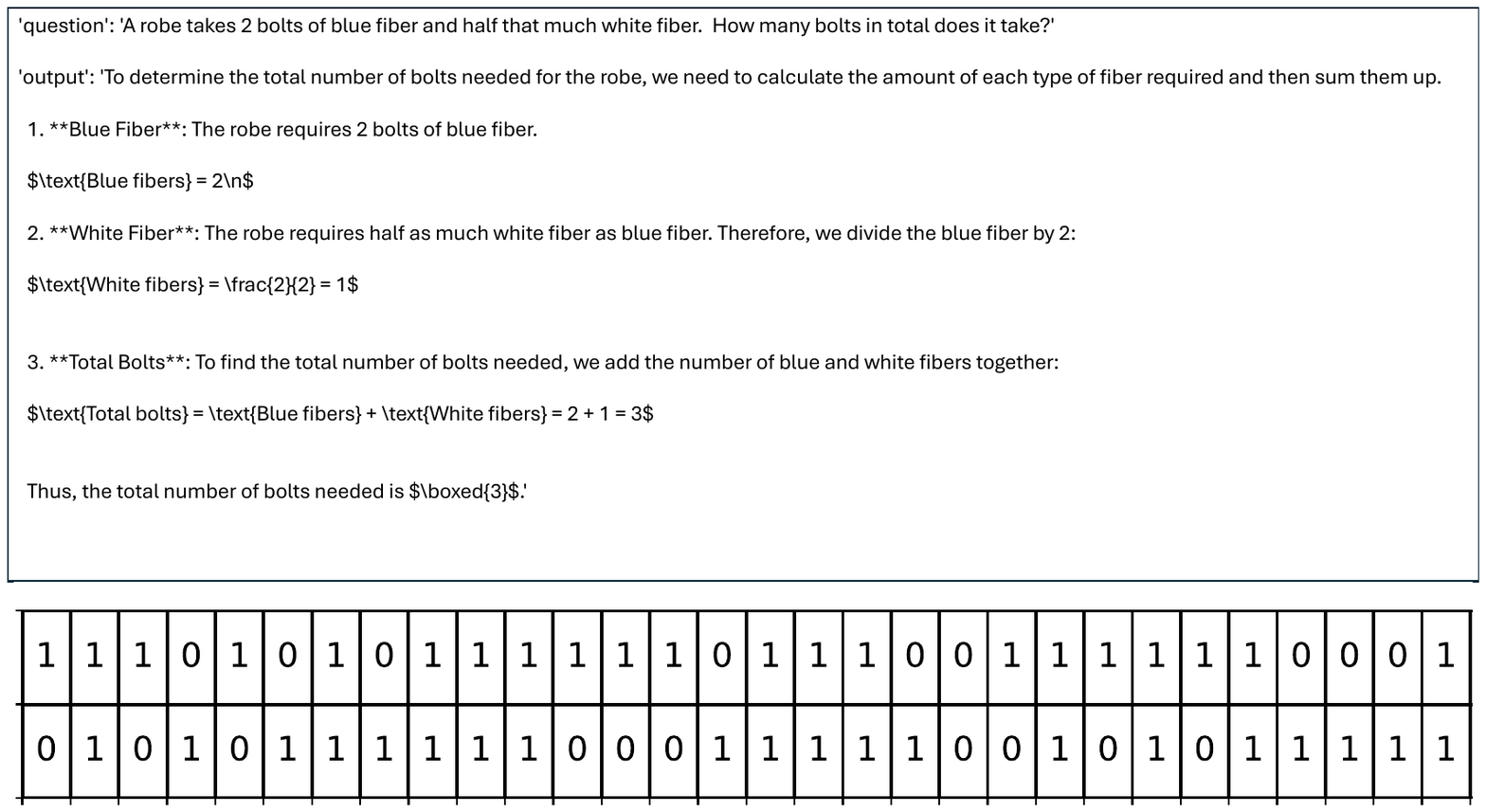}
\caption{baselayers=[23,22], num of layers to generate = 1}
\end{subfigure}
\begin{subfigure}[t]{.32\textwidth}
\centering
\includegraphics[width=\textwidth]{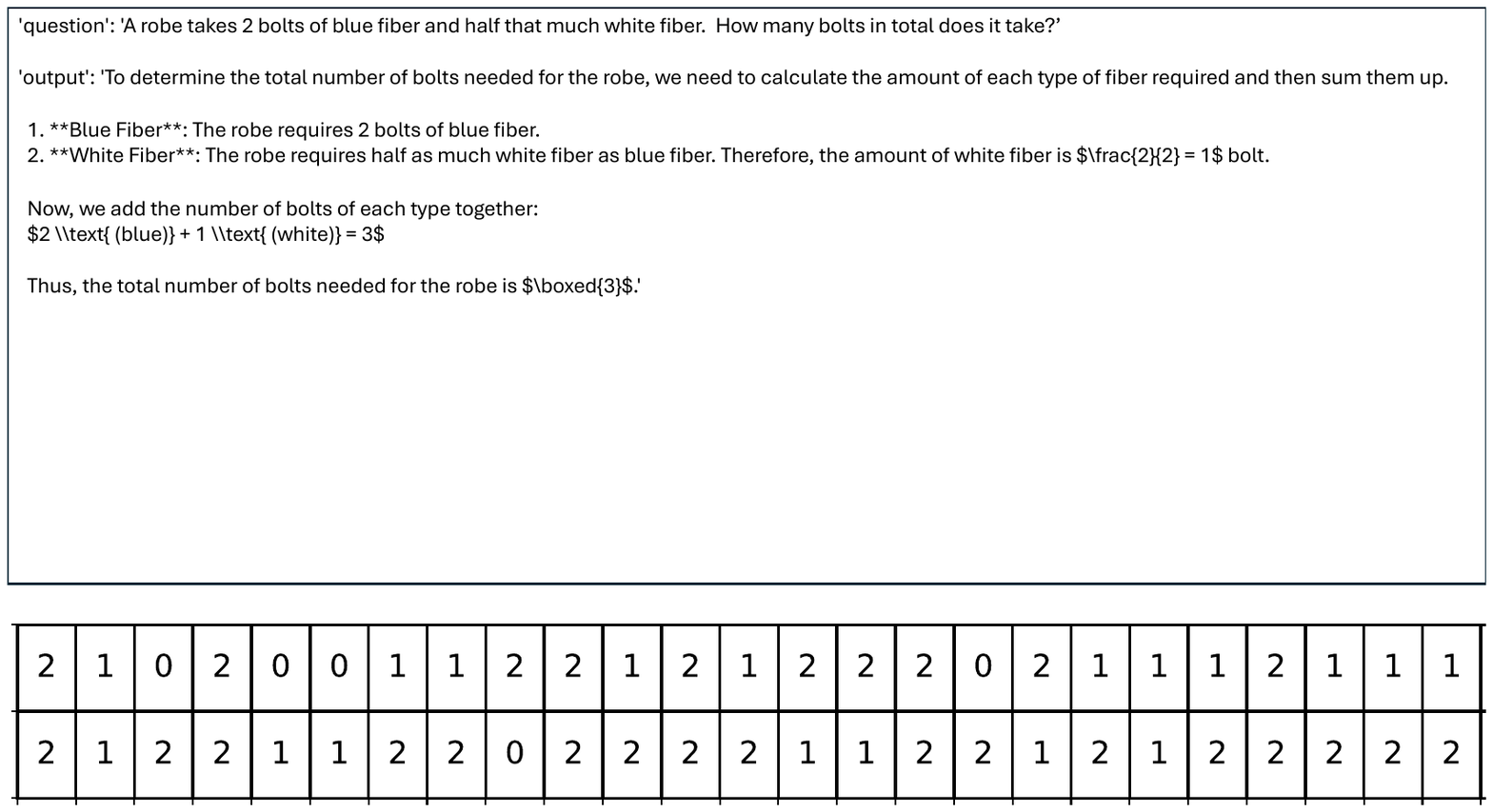}
\caption{baselayers=[23,22], num of layers to generate = 2}
\end{subfigure}
\begin{subfigure}[t]{.32\textwidth}
\centering
\includegraphics[width=\textwidth]{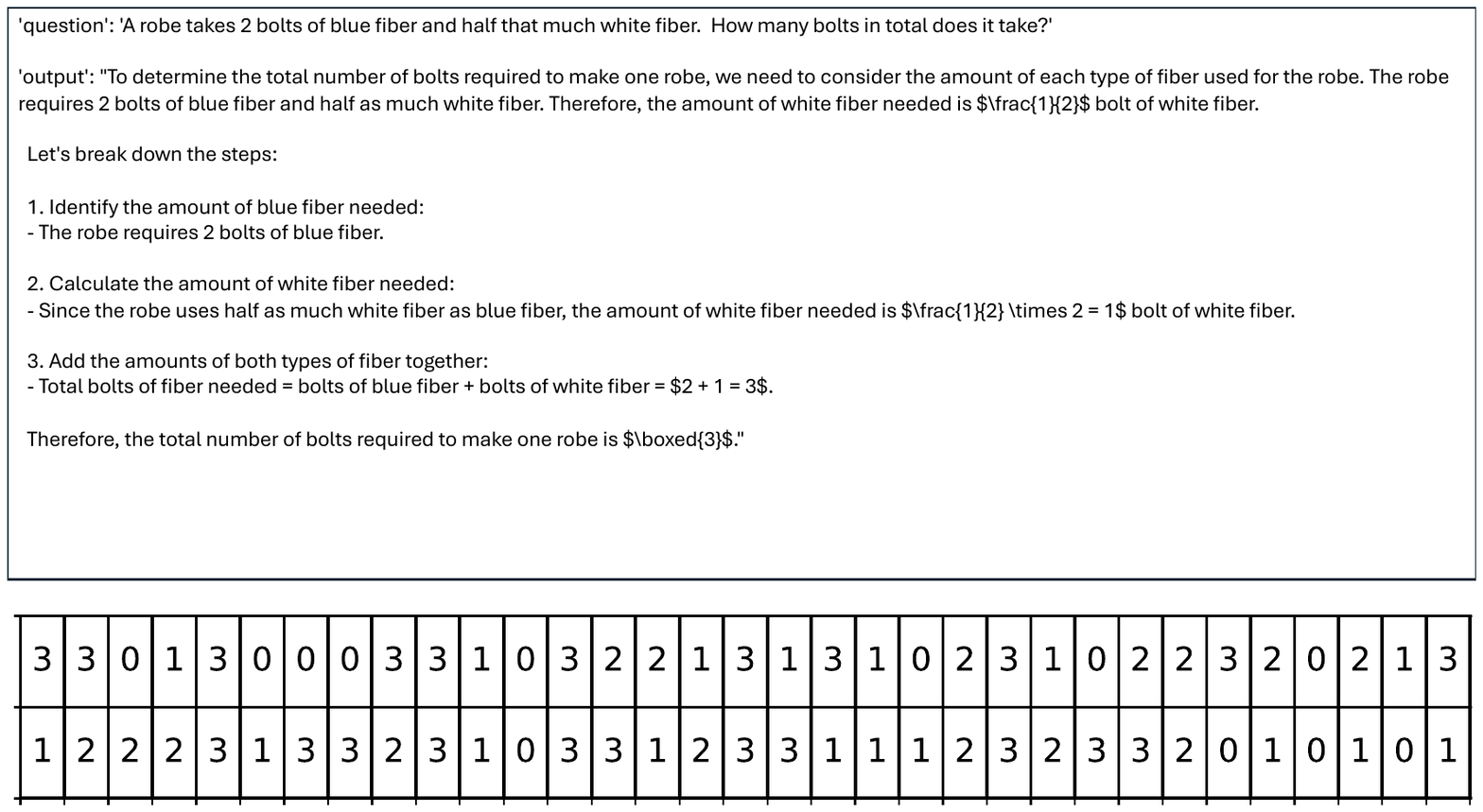}
\caption{baselayers=[23,22], num of layers to generate = 3}
\end{subfigure}
\begin{subfigure}[t]{.32\textwidth}
\centering
\includegraphics[width=\textwidth]{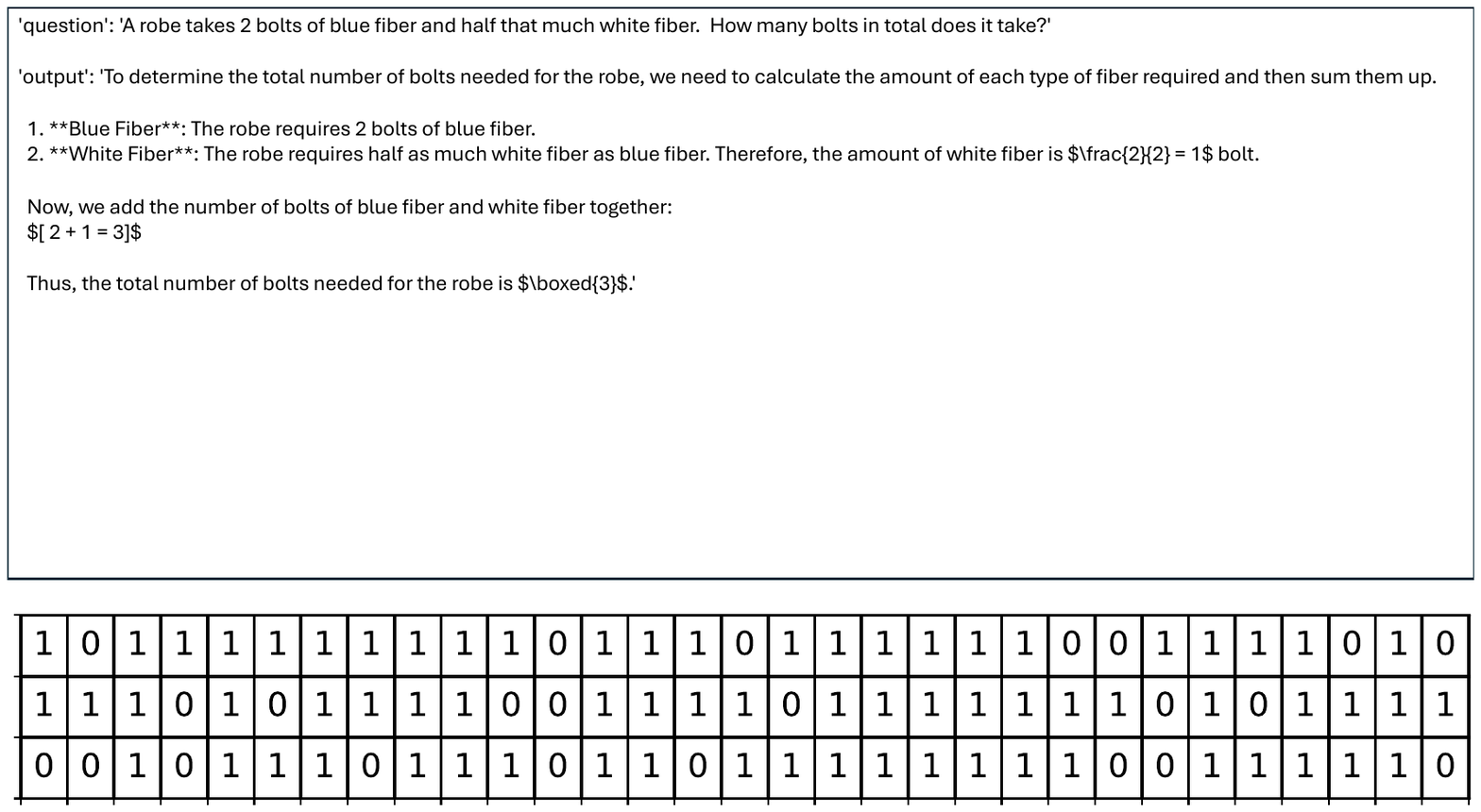}
\caption{baselayers=[23,22,21], num of layers to generate = 1}
\end{subfigure}
\begin{subfigure}[t]{.32\textwidth}
\centering
\includegraphics[width=\textwidth]{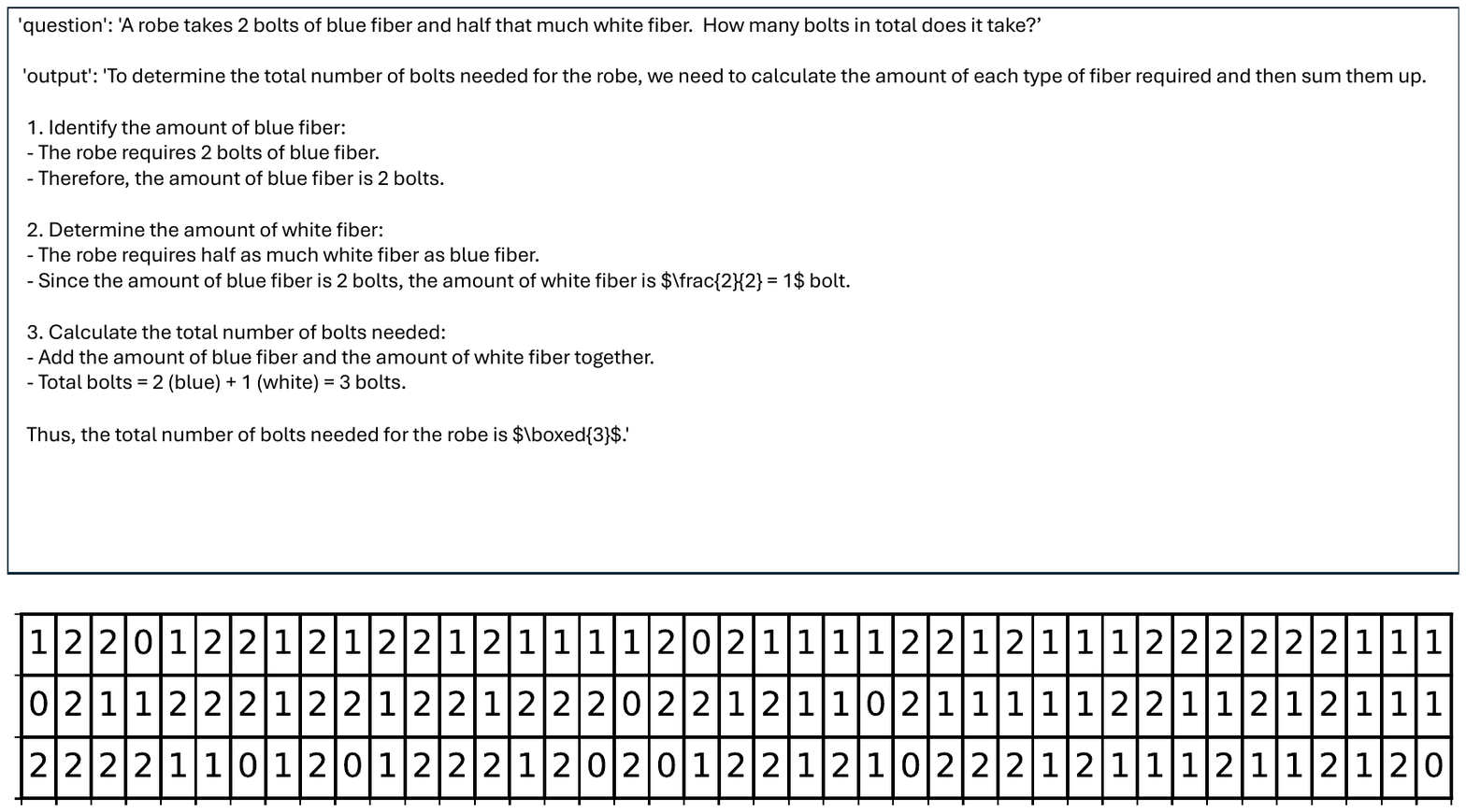}
\caption{baselayers=[23,22,21], num of layers to generate = 2}
\end{subfigure}
\begin{subfigure}[t]{.32\textwidth}
\centering
\includegraphics[width=\textwidth]{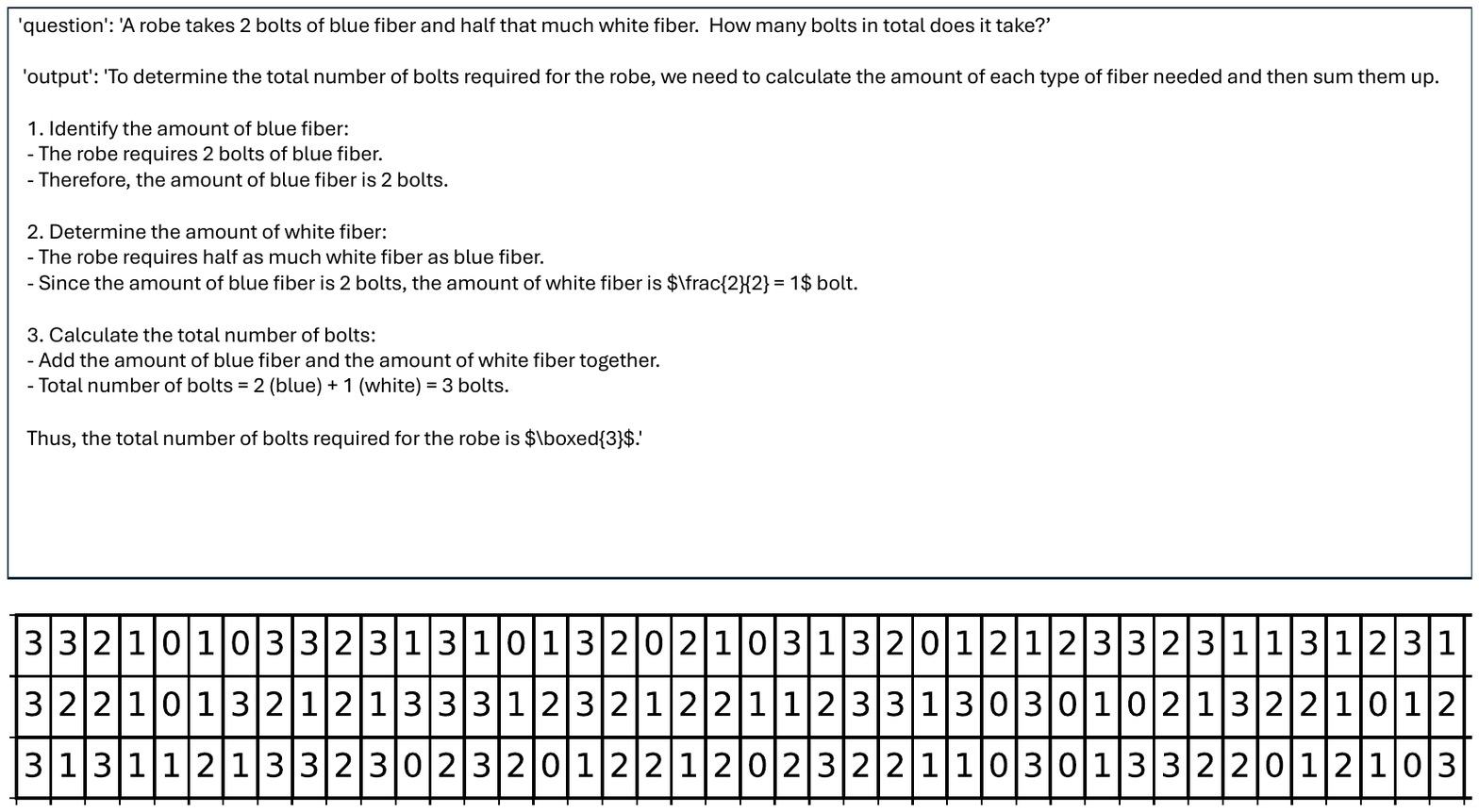}
\caption{baselayers=[23,22,21], num of layers to generate = 3}
\end{subfigure}
\begin{subfigure}[t]{.32\textwidth}
\centering
\includegraphics[width=\textwidth]{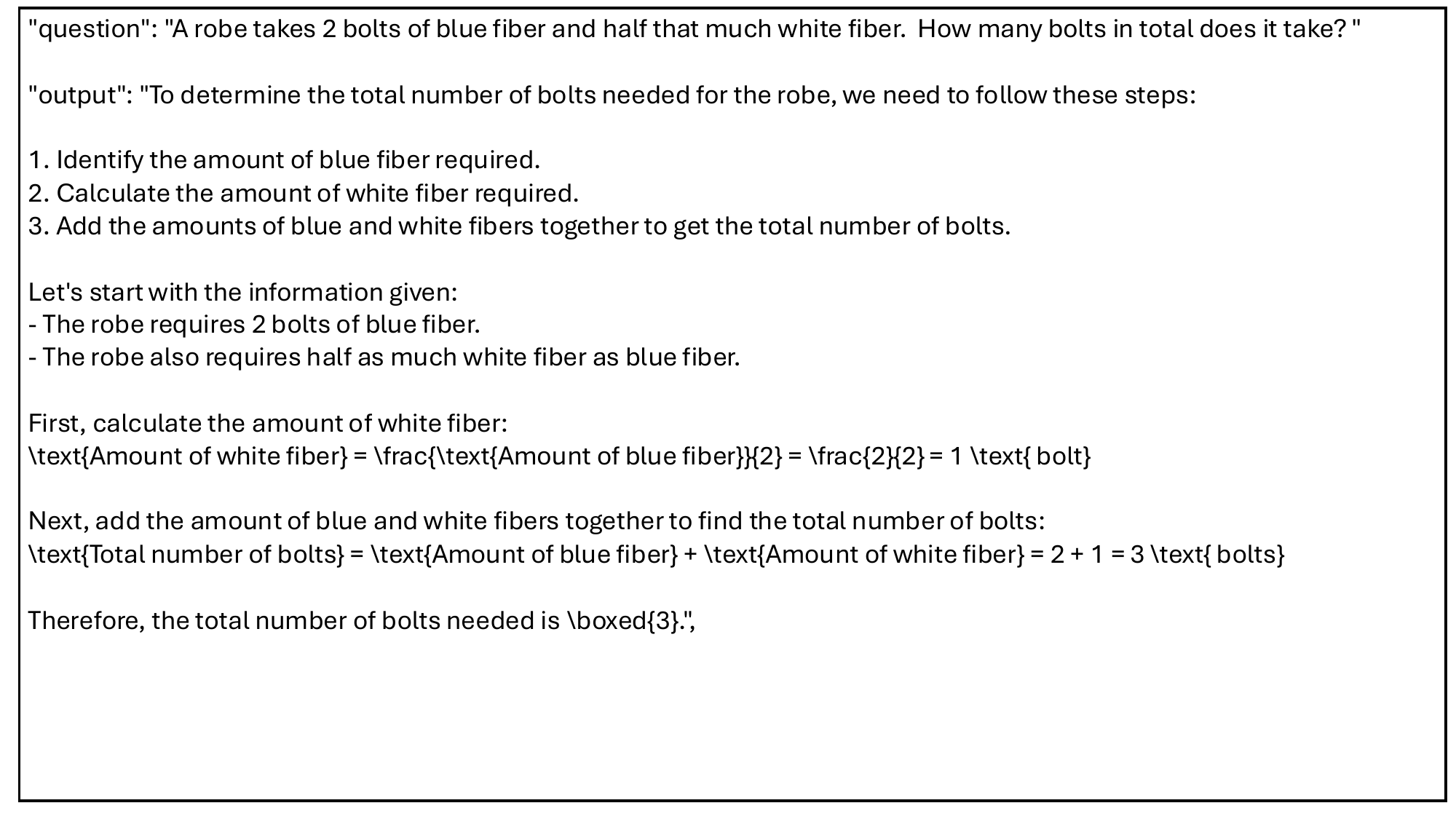}
\caption{Frozen Qwen2.5-0.5B-Instruct}
\end{subfigure}
\begin{subfigure}[t]{.32\textwidth}
\centering
\includegraphics[width=\textwidth]{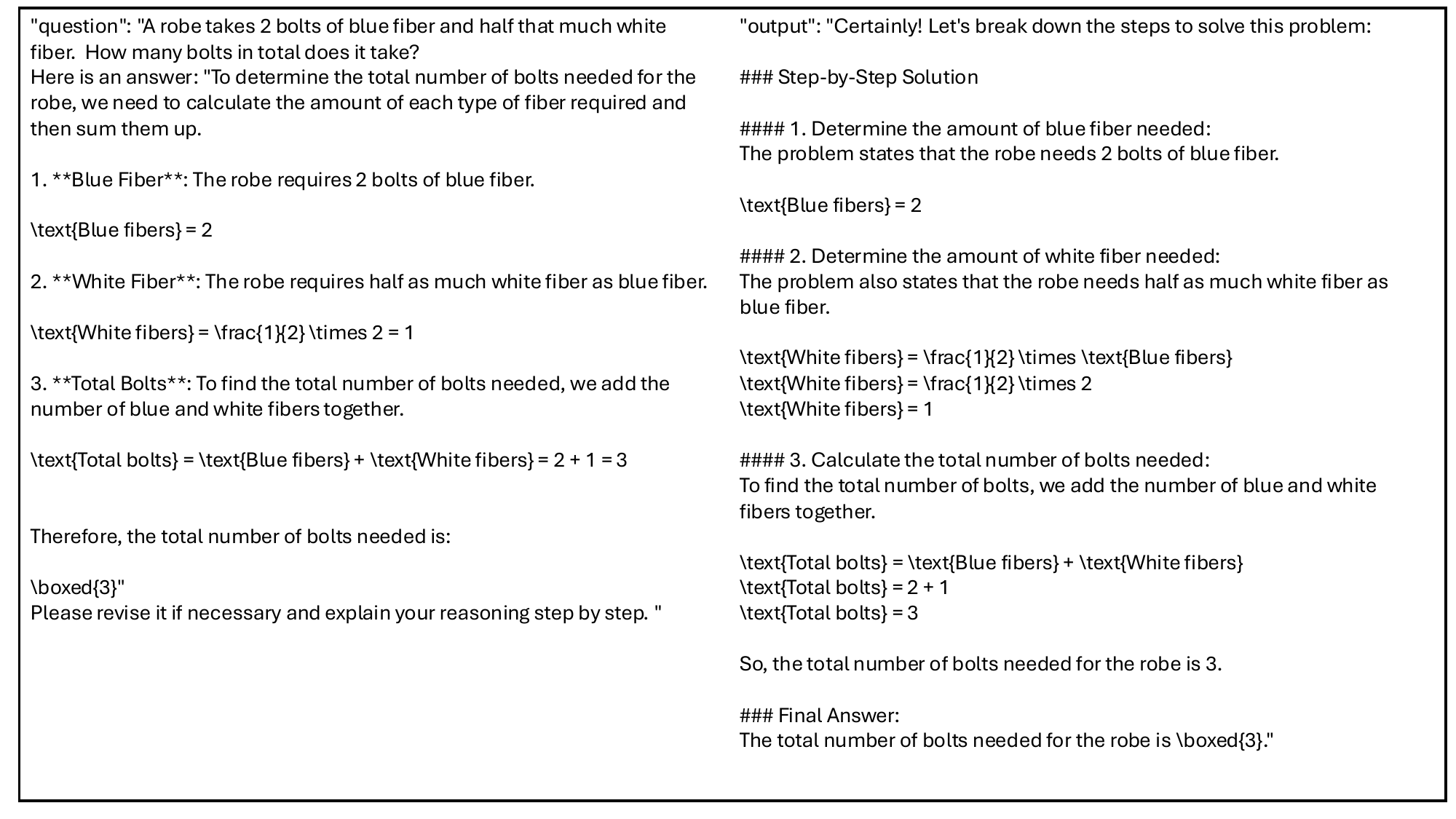}
\caption{Revision model (Frozen Qwen2.5-0.5B-Instruct)}
\end{subfigure}
\begin{subfigure}[t]{.32\textwidth}
\centering
\includegraphics[width=\textwidth]{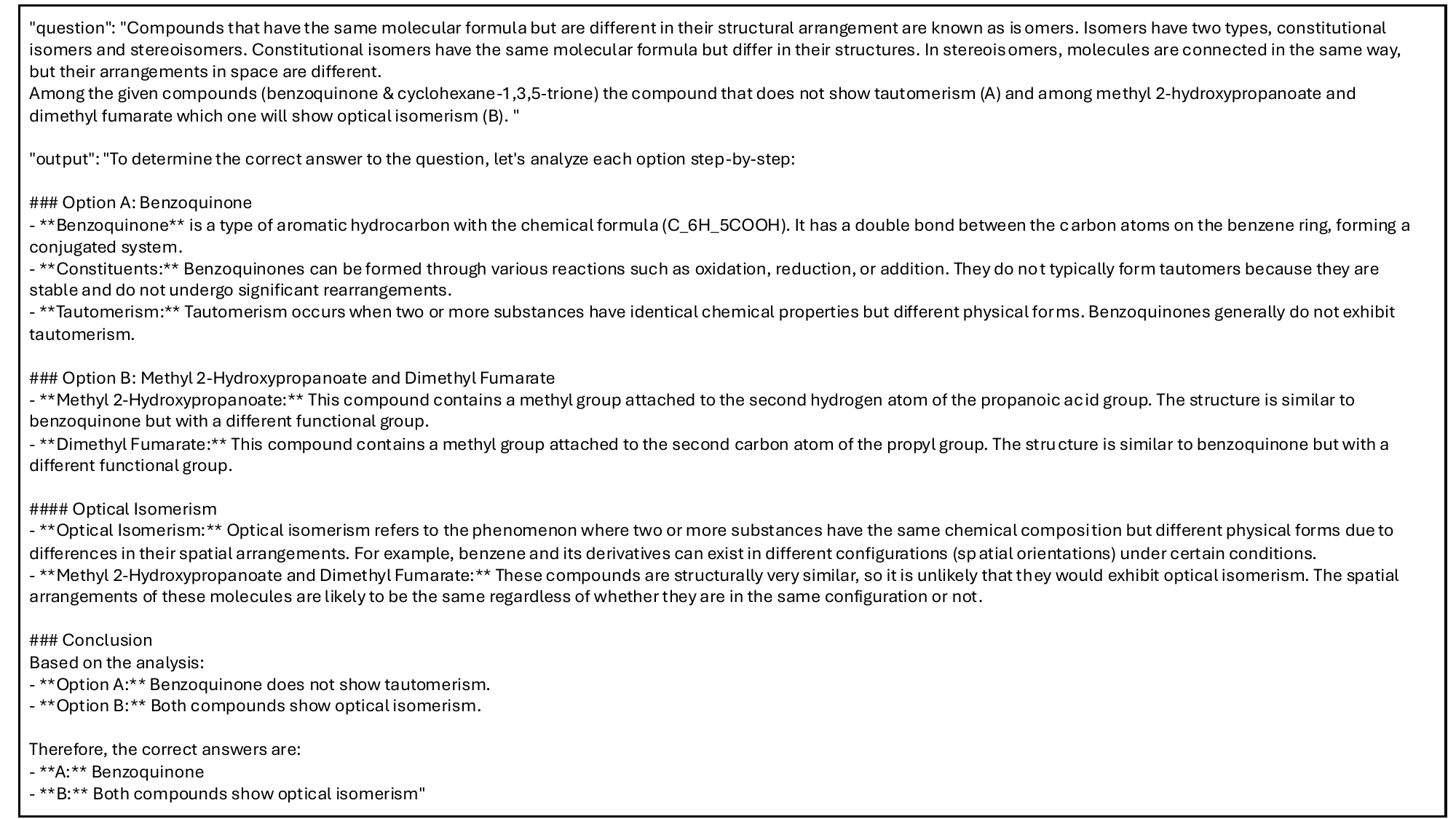}
\caption{baselayers=[23], num of layers to generate = 3 (GPQA)}
\end{subfigure}
\caption{
Qualitative examples of each question (from GSM8K, and 1 GPQA sample), their decoded response with ELM (or frozen model or revision model), with token-layer assignments for the first 20 decoded tokens.
This shows us how decoded responses change before vs after ELM. 
For the baselayers=[23] and number of layers to generate = 1, this more concretely shows us how decoding changes with the insertion of only 1 additional layer at the end of the base model.
}
\label{fig:qualexamples}
\end{figure*}

\newpage
\section{Trigger conditions for generating layers}

Under what conditions do we generate a layer? How do we set the trigger condition?
Early exit architectures place an exit classifier at the end of the layer (to decide whether to exit the network), while adaptive computation architectures (e.g. \citet{raposo2024mixtureofdepthsdynamicallyallocatingcompute}) place a router at the start of the layer (to decide whether to pass hidden states through the current layer). 
If there are no processing steps between the end of one layer and the start of the next layer, then these two approaches are identical. 

When do we decide to ignore a computation that took place? 
In some adaptive computation architectures, after the hidden states have been processed by a layer, there is a mechanism to backtrack or undo the computation if it is determined that the computation has adversely impacted the output quality. This backtracking means the compute spent is wasted. 
This is an example of halting computation after computation took place, as opposed to halting computation before computation takes place.
While halting computation afterwards may be more accurate as we can evaluate the hidden states quality, halting computation beforehand is more compute-efficient.

How to use compute budget as an input in the computation process, as opposed to compute budget as an output from the computation process?
ELM uses compute budget as a masking constraint, and budget is changed according to how much compute is determined to be spent.
However, we tested an alternative implementation where we passed in FLOPs and planned number of generated layers (and current layer index out of total to be generated) as input to the w2w module. This allows the weights generated to be conditioned on which layer position it currently is.

\end{document}